\pdfoutput=1
\documentclass[11pt,letterpaper]{article}

\usepackage[T1]{fontenc}
\usepackage[utf8]{inputenc}
\usepackage{mathpazo}
\usepackage[scaled=0.92]{helvet}
\usepackage{courier}
\usepackage[letterpaper,margin=1in]{geometry}
\usepackage{microtype}

\usepackage{amsmath,amssymb,amsthm,mathtools,cancel}
\usepackage{bm}
\usepackage{graphicx}
\usepackage{booktabs,tabularx,array}
\usepackage[dvipsnames,table]{xcolor}
\usepackage[font=small,labelfont=bf]{caption}
\usepackage{enumitem}
\usepackage[colorlinks=true,linkcolor=RoyalBlue,citecolor=RoyalBlue,urlcolor=RoyalBlue]{hyperref}

\newtheorem{proposition}{Proposition}
\theoremstyle{definition}
\newtheorem{remark}{Remark}

\newcommand{\R}{\mathbb{R}}
\newcommand{\E}{\mathbb{E}}
\newcommand{\snr}{\operatorname{snr}}
\newcommand{\MSE}{\operatorname{MSE}}
\newcommand{\tr}{\operatorname{tr}}
\newcommand{\diag}{\operatorname{diag}}
\newcommand{\Cov}{\operatorname{Cov}}

\title{\vspace*{-2.2em}\textbf{From Adaptive Filtering to Diffusion Models \\on Natural Image Manifolds: A Primer}}
\author{Peyman Milanfar \;\;\; Mauricio Delbracio \\Google\\ \texttt{(milanfar,mdelbra)@google.com}}
\date{December 21, 2026}

\begin{document}

\maketitle
\vspace{-1.2em}

\begin{abstract}
\noindent
We show that modern diffusion and flow-matching models can be understood as multi-scale generalizations of classical data-adaptive pseudo-linear filters operating on curved image manifolds. Applying an optimal denoiser in one shot blurs fine details, and naively cascading denoisers either collapses the spectrum or distorts coarse and fine scales; embedding the clean-signal predictor inside a discretized reverse-ODE step avoids both failures by blending an identity term with the denoiser across a shrinking noise aperture. For bias-free Diffusion Transformers (DiTs), including conditional classifier-free guidance (CFG), this locally linear operator is exact across all noise scales via the scale-invariant network Jacobian. Meanwhile, by Tweedie's covariance identity, the Bayes-optimal (MMSE) denoiser Jacobian is proportional to the symmetric positive semi-definite local posterior covariance. Tracking its eigen-structure reveals how denoising becomes generation through two coupled spectral tasks: \textit{Basis Locking}, where eigenvectors lock onto global training-corpus principal axes at high noise and rotate onto an image's local tangent space while nulling normal directions; and \textit{Eigenvalue Telescoping}, where consecutive ODE steps lift single-step variance shrinkage into the exact standard-deviation scaling needed to synthesize sharp images from white noise. This spectral view offers a compact and intuitive perspective on feature caching, classifier-free guidance, high-order ODE solvers, looped diffusion transformers, prediction correctors, and one-step generators, supported by experiments on exact-ground-truth Gaussian and manifold benchmarks as well as ImageNet-256 \texttt{SiT-B/2} and \texttt{SiT-XL/2}.
\end{abstract}

\vspace{0.4em}
\begin{center}
  \captionsetup{type=figure}
  \includegraphics[width=0.97\textwidth]{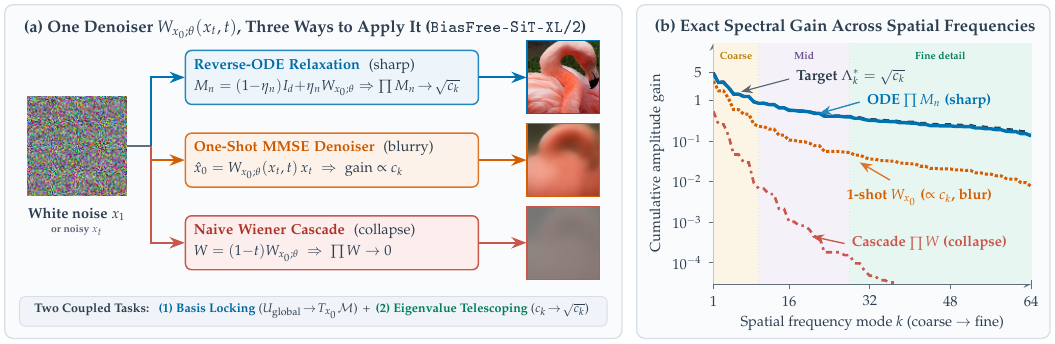}
  \vspace{-0.3em}
  \caption{How denoising becomes generation. \textbf{(a)}~On one latent-space ImageNet-256 trajectory, reverse-ODE steps recover a sharp sample (top), one-shot denoising blurs detail (middle), and cascading Wiener filters collapses the image (bottom; noise input and bottom schematic). \textbf{(b)}~Exact 2D DCT Gaussian gains: only ODE relaxation lifts variance shrinkage ($\propto c_k$) to $\sqrt{c_k}$ (exact settings in Appendix, Section~\ref{sec:supp_experiments}).}
  \label{fig:teaser}
\end{center}

\section{Overview: Diffusion Through Pseudo-Linear Filter Spectra}
\label{sec:intro}

Modern generative models, including score-based diffusion \cite{song2021,peebles2023}, flow-matching \cite{lipman2023,liu2023}, and recent iterative extensions such as looped transformers, prediction correctors, and one-step generators \cite{chng2026,ahn2026,lin2026,park2026,movahedi2026,li2026}, use very different schedules, training objectives, and inference schemes. In every case, however, the sampler constructs a composite operator that transports isotropic white noise (or an initial state) onto a low-dimensional data manifold $\mathcal{M} \subset \R^d$. Analyzing this operator spectrally provides a common framework for understanding how these methods work and how they relate (Figure~\ref{fig:teaser}).

To begin, we present a two-part foundation that describes the principles behind modern data-adaptive denoising and its relation to diffusion models. First, Milanfar \cite{milanfar2013} showed that nonlinear, spatially adaptive denoisers, including the Bilateral Filter, Non-Local Means (NLM), and patch-collaborative filters such as BM3D, all take the \textit{pseudo-linear} matrix form $\hat{x}_0 = W(x)x$, where $W(x) \in \R^{d \times d}$ is a data-dependent affinity matrix whose eigenvectors capture local image geometry and whose eigenvalues govern Wiener shrinkage and iterative spectral shaping.

Second, building on direct iterative restoration via adaptive denoisers (InDI \cite{delbracio2023}), Milanfar and Delbracio \cite{milanfar2025} highlighted two structural properties of \textit{ideal denoisers} $f(x, t)$ across noise scales $t \ge 0$:
\begin{enumerate}[leftmargin=1.5em,itemsep=2pt,topsep=2pt]
  \item \textbf{Property 1 (Identity at Zero Noise):} $f(x, 0) = x$ for all $x$, sharpening on a low-dimensional manifold $\mathcal{M} \subset \R^d$ into local orthogonal projection onto the tangent space $T_{x_0}\mathcal{M}$ (\cite{milanfar2025}, Eq.\ 1.3, \S 3(d)).
  \item \textbf{Property 2 (Conservation / Symmetric Jacobian):} $\nabla_x f(x, t) = [\nabla_x f(x, t)]^\top$, equivalently $f(x, t) = \nabla_x \mathcal{E}_0(x, t)$ for a scalar potential $\mathcal{E}_0(x, t)$ (\cite{milanfar2025}, Eqs.\ 1.4--1.5, 3.12--3.14). Thus $\nabla_x f(x, t) = \mathcal{H}[\mathcal{E}_0(x, t)]$ is a symmetric Hessian with guaranteed real eigenvalues.
\end{enumerate}

In this primer, we lift this matrix-filtering perspective to bias-free Diffusion Transformers $f_\theta$ trained to predict $x_0$ on arbitrary curved manifolds $\mathcal{M}$ under the linear schedule $x_t = (1-t)x_0 + t\varepsilon$, $t \in [0, 1]$, where $\theta$ denotes the learned network weights. Throughout, the primary subscript on $W$ identifies the prediction target ($x_0$ for clean signal, $\varepsilon$ for noise, $v$ for velocity), while the semicolon-separated $\theta$ in $W_{x_0;\theta} := \nabla_{x_t} f_\theta$ distinguishes the trained network's Jacobian from the ideal Bayes-optimal operator $W_{x_0}$. Combining 1-homogeneity of $f_\theta$ \cite{mohan2020,kadkhodaie2024} with Tweedie's covariance identity \cite{efron2011,miyasawa1961,raphan2011} for the Bayes-optimal MMSE denoiser $\hat{x}_0(x_t, t) = \E[x_0 \mid x_t]$---the canonical positive semi-definite ideal denoiser---yields three linked relations (Remark~\ref{rem:homog_symmetry} discusses their interplay beyond single Gaussians):
\begin{equation}
  \begin{aligned}
    f_\theta(x_t, t) &\;\overset{\text{Euler}}{=}\; \underbrace{\big(\nabla_{x_t} f_\theta(x_t, t)\big)}_{W_{x_0;\theta}(x_t, t)}\,x_t, \\
    W_{x_0}(x_t, t) := \nabla_{x_t}\E[x_0 \mid x_t] &\;\overset{\text{Tweedie}}{=}\; \frac{1-t}{t^2}\Cov(x_0 \mid x_t) \\
    &\;\overset{\text{local }\Sigma_0(x_t)}{\approx}\; U(x_t)\diag\!\left(\frac{(1-t)\,c_k(x_t)}{(1-t)^2 c_k(x_t) + t^2}\right)U(x_t)^\top.
  \end{aligned}
  \label{eq:three_line_intro}
\end{equation}

Building on earlier work on bias-free CNNs \cite{mohan2020}, implicit denoiser priors \cite{kadkhodaie2021}, geometry-adaptive harmonic analysis of U-Net denoisers \cite{kadkhodaie2024}, and score-based manifold detection and dimension estimation \cite{pidstrigach2022,stanczuk2024}, single-step denoiser Jacobians already explain why neural denoisers generalize rather than memorize. Yet a single-step view does not explain how chaining denoisers produces a generative model. Why does repeated Wiener shrinkage collapse an image to zero while reverse-ODE steps recover crisp details? How do transformer attention gates rotate their eigenbasis across noise scales, and how do looped blocks, correctors, and one-step generators reshape the resulting spectrum? We build the answer in four intuitive steps:
\begin{itemize}[leftmargin=1.5em,itemsep=2pt,topsep=2pt]
  \item \textbf{Section~\ref{sec:background} (Classical Foundation):} Establishes the core mental model on a single noisy image---how nonlinear filters act as pseudo-linear matrices $W(x)$ whose eigenvectors capture local geometry and whose eigenvalues govern Wiener shrinkage and iterative spectral shaping.
  \item \textbf{Section~\ref{sec:dit_operators} (From Single Images to Manifolds in DiTs):} Lifts this matrix picture across all noise scales on a curved manifold $\mathcal{M}$. We show that a bias-free DiT acts as an exact pseudo-linear operator whose eigenvectors rotate from global training-corpus axes onto the local tangent space $T_{x_0}\mathcal{M}$, and we clarify the key spectral differences between contractive Wiener shrinkage $W$ and the non-contractive operators $W_{x_0}$ and $W_v$.
  \item \textbf{Section~\ref{sec:spectral_gap} (How Iteration Becomes Generation):} Resolves why a single MMSE denoiser blurs fine texture (shrinking modes by variance $c_k$) whereas embedding $W_{x_0}$ inside reverse-ODE affine relaxation steps telescopes those stepwise filters into the exact generative amplitude $\sqrt{c_k(x_0)}$.
  \item \textbf{Section~\ref{sec:literature} (A Spectral Perspective on Modern Techniques):} Uses this two-part lens---locking the tangent basis $U(x_t)$ and lifting mode gains from $c_k$ to $\sqrt{c_k}$---to interpret how feature caching, guidance intervals, looped diffusion transformers \cite{chng2026}, prediction correctors \cite{ahn2026}, data-space iteration \cite{lin2026}, and one-step generators \cite{park2026} relate to classical adaptive filtering.
\end{itemize}
Table~\ref{tab:notation} summarizes our core unified notation.\footnote{Full proofs, non-stationary trajectory bounds, looped-transformer stability proofs (Proposition~\ref{prop:supp_looped_stability}), one-step comparisons, complete experimental protocols, additional figures (Figures~\ref{fig:supp_spectrum_snapshots}--\ref{fig:supp_same_seed_xl}), and supplementary tables (Tables~\ref{tab:supp_notation}--\ref{tab:supp_cifar10_edm}) appear in the Appendix (Sections~\ref{sec:supp_notation}--\ref{sec:supp_experiments}).}

\begin{table}[!ht]
  \centering
  \caption{Core unified notation used throughout this primer. On a curved manifold $\mathcal{M}$, spectral quantities depend on $(x_t, t)$ via $\Sigma_0(x_t)$; within a locally stationary basin where $c_k(x_t) \approx c_k$ and $U(x_t) \approx U$, we write the concise shorthand $\lambda_k^{(x_0)}(t), \snr_k(t), \sigma_k^2(t)$.}
  \label{tab:notation}
  \small
  \begin{tabularx}{\textwidth}{@{}l >{\raggedright\arraybackslash}X@{}}
    \toprule
    \textbf{Symbol} & \textbf{Meaning} \\
    \midrule
    $d$; $k \in \{1, \dots, d\}$; $L$; $n \in \{1, \dots, N\}$ & Ambient signal dimension ($N_p$ patch tokens of width $d_m$); eigenmode index ($k \le r$ tangent, $k > r$ normal); DiT block count; discrete step / loop index \\
    $\mathcal{M} \subset \R^d$; $T_{x_0}\mathcal{M}, N_{x_0}\mathcal{M}$ & Natural image manifold $\mathcal{M}$ (intrinsic dimension $r \ll d$), local tangent space $T_{x_0}\mathcal{M}$, and normal space $N_{x_0}\mathcal{M}$ \\
    $x_0, \varepsilon \in \R^d$; $x_t = (1-t)x_0 + t\varepsilon$ & Clean image $x_0 \sim p_{\text{data}}$ on $\mathcal{M}$, white noise $\varepsilon \sim \mathcal{N}(0, I_d)$, and linear-schedule state $x_t$ at clock $t \in [0, 1]$ (classical fixed noise: $x = x_0 + t\varepsilon$) \\
    $r_{\text{eff}}(t) = \frac{t}{1-t}$ & Effective scale-space noise aperture radius in rescaled coordinates $\frac{x_t}{1-t} = x_0 + r_{\text{eff}}(t)\varepsilon$ \\
    $\Sigma_0(x_t), U(x_t), c_k(x_t)$ & Local clean covariance $\Sigma_0(x_t) = U(x_t)\diag(c_1(x_t), \dots, c_d(x_t))U(x_t)^\top$, orthonormal eigenbasis $U(x_t) = [u_1(x_t), \dots, u_d(x_t)]$, and mode-$k$ clean variance $c_k(x_t) \ge 0$ \\
    $\snr_k(x_t, t), \sigma_k^2(x_t, t)$ & Mode-$k$ local SNR $\frac{(1-t)^2 c_k(x_t)}{t^2}$ and local marginal variance $\sigma_k^2(x_t, t) = (1-t)^2 c_k(x_t) + t^2$ \\
    $W(x_t, t) = (1-t)W_{x_0}(x_t, t)$ & Wiener shrinkage operator ($\lambda_k(W) = \frac{1}{1 + \snr_k^{-1}} \in [0, 1)$) \\
    $\theta$; $f_\theta = W_{x_0;\theta} x_t$; $W_{x_0}, W_\varepsilon, W_v$ & Learned DiT weights $\theta$; trained clean-signal Jacobian $W_{x_0;\theta} = \nabla_{x_t} f_\theta$; ideal clean-signal ($x_0$), noise ($\varepsilon$), and velocity ($v = \varepsilon - x_0$) operators with eigenvalues $\lambda_k^{(x_0)}, \lambda_k^{(\varepsilon)}, \lambda_k^{(v)}$ \\
    $h \in \{1, \dots, H\}$; $A_h, \nu_k$; $\mathcal{B}, W_{\mathcal{B}}$ & Attention head index ($H$ heads, dim.\ $d_h$), row-stochastic attention matrix $A_h$ (eigenvalues $\nu_k$), and weight-tied looped block $\mathcal{B}$ with Jacobian $W_{\mathcal{B}}$ (eigenvalues $\lambda_k^{(\mathcal{B})}$) \\
    $M_n, \mu_{n,k}, \eta_n$ & Step-$n$ affine relaxation matrix $M_n = (1-\eta_n)I_d + \eta_n W_{x_0}$ ($\eta_n = \Delta t_n / t_n$ for reverse ODE; $W_{\mathcal{B}}$ for fixed-clock loops) with mode-$k$ gain $\mu_{n,k}$ \\
    $\Lambda_k^{(N)}, \Lambda_k^* = \sqrt{c_k}$ & $N$-step cumulative amplitude gain $\prod_{n=1}^N \mu_{n,k}$ and local generative transport target $\Lambda_k^* = \sqrt{c_k(x_0)}$ \\
    \bottomrule
  \end{tabularx}
\end{table}

\section{Background: Classical Local Matrix Filtering on a Single Image}
\label{sec:background}

Classical denoising tries to recover a clean signal $x_0 \in \R^d$ from one noisy observation $x = x_0 + t\varepsilon \in \R^d$, where $\varepsilon \sim \mathcal{N}(0, I_d)$ and $t > 0$ is a fixed noise standard deviation. Rather than modeling a dataset prior, nonparametric local regression (\cite{milanfar2013}, Eqs.\ 3--11) constructs a symmetric positive definite (SPD) similarity kernel $K_{ij} > 0$ (or positive semi-definite, PSD, $K_{ij} \ge 0$, when tapered by a PSD window) directly between pixels or patches of $x$ (recovering Gaussian, Bilateral, NLM, and related filters). Stacking all $d$ pixels yields the pseudo-linear matrix form (\cite{milanfar2013}, Eqs.\ 12--13)
\begin{equation}
  \hat{x}_0 = W(x)x, \qquad W(x) = D^{-1}K = D^{-1/2}\widetilde{W}D^{1/2},
  \label{eq:w_dk}
\end{equation}
where $\mathbf{1}_d = (1, \dots, 1)^\top \in \R^d$, $D = \diag(K\mathbf{1}_d)$ normalizes every row to sum to one ($W\mathbf{1}_d = \mathbf{1}_d$), and diagonal similarity relates the asymmetric matrix $W$ to the symmetric PSD matrix $\widetilde{W} = D^{-1/2}KD^{-1/2}$ (\cite{milanfar2013}, Eq.\ 15). Because $\widetilde{W}$ is PSD and $W$ defines an ergodic Markov chain on the image graph, Perron--Frobenius theory guarantees real, non-negative eigenvalues
\begin{equation}
  0 \le \lambda_d \le \dots \le \lambda_2 < \lambda_1 = 1,
  \label{eq:pf_bounds}
\end{equation}
with top constant right eigenvector $u_1 = \frac{1}{\sqrt{d}}\mathbf{1}_d$ and stationary left vector $u_{\text{stat}}^\top W = u_{\text{stat}}^\top$. Iterative Sinkhorn scaling (\cite{milanfar2013}, Alg.\ 1) closely approximates $W$ by a symmetric, doubly stochastic filter $W \approx U\Lambda U^\top$ with orthonormal eigenbasis $U = [u_1, \dots, u_d]$ ($U^\top U = I_d$) and eigenvalues $\Lambda = \diag(\lambda_1, \dots, \lambda_d)$ in $[0, 1]$.

In classical data-adaptive filtering, $W$ is frozen as $W = W(\hat{x}_0^{(0)})$ at a prefiltered pilot estimate $\hat{x}_0^{(0)}$, defining an orthonormal, image-adaptive basis $U = [u_1, \dots, u_d]$ aligned with local edges and textures. Expanding $x_0 = Ub$ with mode projections $b_k = u_k^\top x_0$, the conditional mean-squared error decouples mode by mode into squared bias plus variance (\cite{milanfar2013}, Eqs.\ 18--19):
\begin{equation}
  \MSE = \E_\varepsilon\|Wx - x_0\|_2^2 = \sum_{k=1}^d \Big[(\lambda_k - 1)^2 b_k^2 + t^2 \lambda_k^2\Big], \qquad b_k = u_k^\top x_0.
  \label{eq:mse_decomp}
\end{equation}
Minimizing \eqref{eq:mse_decomp} over each $\lambda_k$ yields the single-image Wiener shrinkage $\lambda_k^* = \frac{b_k^2}{b_k^2 + t^2}$ (\cite{milanfar2013}, Eq.\ 20); averaging over a zero-mean local clean prior ($\Sigma_0 = U\diag(c_1, \dots, c_d)U^\top$) replaces $b_k^2$ with the local prior variance $c_k = \E[b_k^2]$, giving the optimal local Wiener shrinkage:
\begin{equation}
  \lambda_k^* = \frac{c_k}{c_k + t^2} = \frac{1}{1 + \snr_k^{-1}} \in [0, 1), \qquad \snr_k = \frac{c_k}{t^2}.
  \label{eq:wiener_classical}
\end{equation}
Notice that Wiener shrinkage is strictly contractive ($\lambda_k^* < 1$ for every $t > 0$): applying a Wiener-optimal $W$ repeatedly drives every mode monotonically to zero, in contrast to a row-stochastic affinity filter $W = D^{-1}K$ ($\lambda_1 = 1$), whose repeated application preserves the constant mode and flattens the image toward $\mathbf{1}_d u_{\text{stat}}^\top x$.

Classical restoration already reshapes a non-Wiener spectrum $\lambda_k$ across $n = 1, \dots, N$ iterations in two contrasting ways \cite{milanfar2013}. In \textit{anisotropic diffusion} ($\hat{x}_0^{(n)} = W\hat{x}_0^{(n-1)}$), writing $\hat{x}_0^{(n)} - \hat{x}_0^{(n-1)} = -(I_d - W)\hat{x}_0^{(n-1)}$ exposes the graph Laplacian $\mathcal{L} = I_d - W$; iterating applies $W^n$ (eigenvalues $\lambda_k^n$), collapsing a row-stochastic affinity filter toward the constant vector $\mathbf{1}_d u_{\text{stat}}^\top x$ (or driving a Wiener-optimal filter to zero, raising MSE; \cite{milanfar2013}, Eq.\ 41). In \textit{Tukey's twicing} ($n = 2$) and \textit{$\ell_2$-boosting} ($n \ge 2$, $\hat{x}_0^{(n)} = \hat{x}_0^{(n-1)} + W(x - \hat{x}_0^{(n-1)})$), adding back the filtered residual applies $I_d - (I_d - W)^n$ (eigenvalues $1 - (1 - \lambda_k)^n$), restoring damped signal modes before eventually returning to the noisy input $x$ as $n \to \infty$.

\section{Diffusion Transformers as Scale-Space Manifold Operators}
\label{sec:dit_operators}

Whereas classical filtering constructs a single matrix $W(x)$ on the fly at one fixed noise level $t$ (where pilot estimation fails as $\snr \to 0$), a diffusion model trains a network $f_\theta$ (with learned weights $\theta$ and clean-signal Jacobian $W_{x_0;\theta}(x_t, t)$) offline over a training corpus of clean images $x_0 \sim p_{\text{data}}$ on the manifold $\mathcal{M} \subset \R^d$ across all noise clocks $t \in [0, 1]$. Replacing a fixed noise scale with a continuous scale-space aperture $r_{\text{eff}}(t) = \frac{t}{1-t}$ lets the operator rotate its eigenbasis from global training-corpus axes ($t \to 1$) onto local manifold tangents $T_{x_0}\mathcal{M}$ ($t \to 0$), while replacing contractive powers $W^N$ with reverse-ODE affine relaxation steps lifts mode gains to $\sqrt{c_k(x_0)}$.

To make the scale-space aperture $r_{\text{eff}}(t) = \frac{t}{1-t}$ concrete before introducing transformers, consider an empirical kernel denoiser on $M$ clean training samples $\hat{p}_{\text{data}}(x_0) = \frac{1}{M}\sum_{m=1}^M \delta(x_0 - x_0^{(m)})$. Under $x_t = (1-t)x_0 + t\varepsilon$, Tweedie's formula yields the Nadaraya--Watson average
\begin{equation}
  \hat{x}_0(x_t, t) = \frac{1}{1-t}\Big(x_t + t^2\nabla_{x_t}\log \hat{p}_t(x_t)\Big) = \sum_{m=1}^M w_m(x_t, t)\, x_0^{(m)},
  \label{eq:empirical_kernel_aperture}
\end{equation}
where $w_m(x_t, t) \propto \exp\!\Big(-\frac{\|x_0^{(m)} - x_t/(1-t)\|_2^2}{2\,r_{\text{eff}}(t)^2}\Big)$. The Gaussian window of radius $r_{\text{eff}}(t) = \frac{t}{1-t}$ around $\frac{x_t}{1-t}$ governs which neighborhood of $\mathcal{M}$ is visible at clock $t$: as $t \to 1$ ($r_{\text{eff}} \to \infty$), weights average across the full training corpus so the operator locks onto global principal axes even at zero spatial SNR; as $t \to 0$ ($r_{\text{eff}} \to 0$), weights localize onto a single tangent neighborhood on $T_{x_0}\mathcal{M}$.

\textbf{Controlled Experimental Sandbox.} Throughout Sections~\ref{sec:dit_operators}--\ref{sec:literature}, we overlay every theoretical prediction directly against trained bias-free DiTs on $8 \times 8$ single-channel patches ($d = 64$) using two exact-ground-truth benchmarks:\footnote{Full model architectures, patch sizes, power-law covariance specifications, training hyperparameters, and diagnostics are provided in the Appendix, Section~\ref{sec:supp_experiments}.}
\begin{itemize}[leftmargin=1.5em,itemsep=2pt,topsep=2pt]
  \item \textbf{Benchmark~A (Full-Rank 2D DCT Gaussian):} An isotropic power-law Gaussian ($r = d = 64$, $c_k \propto (1 + \omega_k^2)^{-1.5}$) used to test multi-step ODE telescoping, looped-DiT extrapolation, and standard-vs.-bias-free ablations.
  \item \textbf{Benchmark~B (Low-Rank Oriented Subspace Mixture):} A union of $B = 4$ zero-mean edge-orientation linear subspaces of dimension $r = 12 \ll d = 64$ with $52$ exact normal modes ($c_\perp = 0$). Acting as a piecewise-flat proxy for a curved manifold with a closed-form multimodal Tweedie Jacobian,\footnote{See Appendix, Eq.~\eqref{eq:supp_multimodal_jacobian}, for the closed-form multimodal Tweedie Jacobian.} it tests basis rotation, normal-mode poles, secant-chord rank inflation, and gate freezing.
\end{itemize}

\subsection{Exact Pseudo-Linearity and the Jacobian Identity on Arbitrary Manifolds}
\label{sec:exact_pseudolinearity}

The pseudo-linear representation $f_\theta(x_t, t) = W_{x_0;\theta}(x_t, t)x_t$ requires no distributional or linearity assumption on $\mathcal{M}$. In \cite{milanfar2025} (\S 3(b)(i)), Taylor-expanding the Gibbs energy $\mathcal{E}(x, t)$ around $x = 0$ (assuming $f(0, t) = 0$) and differentiating yields a pseudo-linear identity evaluated at an intermediate point $a \in [0, x]$. In a bias-free DiT, this structure holds pointwise at $a = x_t$ by \textit{1-homogeneity} ($f_\theta(\kappa x_t, t) = \kappa f_\theta(x_t, t)$ for all $\kappa > 0$) via Euler's Homogeneous Function Theorem:

\begin{proposition}[Exact Pseudo-Linearity and Jacobian Identity of Bias-Free DiTs]
\label{prop:pseudolinear}
Let $f_\theta(x_t, t)$ be an $L$-block, $H$-head bias-free Diffusion Transformer \cite{peebles2023} with learned weights $\theta$, 0-homogeneous routing gates, and 1-homogeneous linear value trunks.\footnote{Specifically: zero additive biases (using linear, homogeneity-preserving RoPE rather than additive positional embeddings), zero-epsilon 0-homogeneous normalization (centered LayerNorm or RMSNorm) applied exclusively to attention queries/keys and gated-MLP gate branches (or positively 1-homogeneous pointwise MLP activations such as LeakyReLU), unnormalized linear attention/MLP value trunks and output projection, and multiplicative time conditioning (\texttt{adaLN-Zero}).} Then for every clock $t \in [0, 1]$ and every non-degenerate state,\footnote{That is, for generic weights $\theta$, any $x_t \in \R^d \setminus \mathcal{S}(t)$ outside the measure-zero set where a normalized intermediate activation vanishes in variance or norm, plus piecewise-linear switching hyperplanes. In practice we use $\epsilon = 10^{-12}$, adding only $\mathcal{O}(\epsilon)$ error away from degeneracy.}
\begin{equation}
  \begin{aligned}
    f_\theta(x_t, t) &= W_{x_0;\theta}(x_t, t)x_t, \qquad W_{x_0;\theta}(x_t, t) = \nabla_{x_t} f_\theta(x_t, t), \\
    W_{x_0;\theta}(\kappa x_t, t) &= W_{x_0;\theta}(x_t, t) \qquad (\forall \kappa > 0).
  \end{aligned}
  \label{eq:prop_pseudolinear}
\end{equation}
\end{proposition}

\begin{proof}[Proof Sketch]
Every bias-free DiT block splits into: (1) \textit{0-Homogeneous Routing Gates}---queries $Q_h$, keys $K_h$, and MLP gate inputs pass through bias-free LayerNorm or global RMSNorm, so scaling $x_t \mapsto \kappa x_t$ ($\kappa > 0$) leaves every row-stochastic attention matrix $A_h(x_t, t) = \operatorname{softmax}(Q_h K_h^\top / \sqrt{d_h})$ and gated-MLP gate ($\Phi$ or GeGLU's $\operatorname{GELU}$ on the normalized branch) invariant; and (2) \textit{1-Homogeneous Value Trunks}---linear patch embeddings, value projections $V_h$ (and optionally positively 1-homogeneous pointwise activations such as LeakyReLU), residual paths, and multiplicative \texttt{adaLN-Zero} scales remain strictly linear in $x_t$. By induction over all $L$ blocks, $f_\theta(\kappa x_t, t) = \kappa f_\theta(x_t, t)$. Differentiating with respect to $\kappa$ at $\kappa = 1$ yields $(\nabla_{x_t} f_\theta)x_t = f_\theta$, and differentiating with respect to $x_t$ proves $W_{x_0;\theta}(\kappa x_t, t) = W_{x_0;\theta}(x_t, t)$.\footnote{See Appendix, Section~\ref{sec:supp_prop1}, for the full inductive proof and comparison with the gate-frozen operator $W_{\text{gate}}$.}
\end{proof}

On both trained bias-free DiT benchmarks, Euler's identity holds numerically to float32 precision ($< 10^{-6}$ relative error), each head $A_h$ is a row-stochastic Markov kernel ($\nu_1 = 1$), and $W_{x_0;\theta}$ converges to a nearly real spectrum (imaginary-to-real ratio under $3\%$; exact values in Appendix, Section~\ref{sec:supp_experiments}). A multi-layer transformer acquires nearly real eigenvalues without an explicit $D^{-1}K$ factorization because training against the conservative MMSE target $\hat{x}_0 = \nabla_{x_t}\mathcal{E}_0$ (Property~2 \cite{milanfar2025}) drives $W_{x_0;\theta} = \nabla_{x_t} f_\theta$ toward the symmetric PSD Hessian derived next.

\begin{remark}[Standard Off-the-Shelf DiTs]
\label{rem:standard_dit}
Modern diffusion architectures adopt these ingredients selectively. The convolutional EDM2 U-Net \cite{karras2024} removes explicit additive biases, though a constant-ones input channel restores offset capacity and breaks strict 1-homogeneity. Among transformers, FLUX.1 \cite{bfl2024flux} adopts RoPE whereas SD3 \cite{esser2024sd3} uses additive 2D sinusoidal positional embeddings; both employ standard GELU MLPs and retain linear-layer biases, additive \texttt{adaLN-Zero} shifts $+\beta(t, c)$, and Pre-Norm on the value branch $V_h$. Propositions~\ref{prop:wiener_spectrum}--\ref{prop:log_variance} still govern their local Jacobian spectrum identically; local linearization simply acquires an affine intercept,
\begin{equation}
  f_\theta(x_t, t) = W_{x_0;\theta}(x_t, t)x_t + b_\theta(x_t, t), \qquad W_{x_0;\theta}(x_t, t) := \nabla_{x_t} f_\theta(x_t, t),
  \label{eq:affine_dit_remark}
\end{equation}
where $b_\theta(x_t, t)$ absorbs the local clean mean offset $(I_d - (1-t)W_{x_0})\mu_0(x_t)$. We verify this directly on a standard off-the-shelf DiT with shifts, biases, and Value-branch LayerNorm trained on a non-zero mean distribution ($\mu_0 \neq 0$): its Jacobian matches Proposition~\ref{prop:wiener_spectrum} closely (MAE $\approx 0.02$, ${\sim}2\%$ imaginary ratio) while $\|b_\theta(x_t, t)\|_2$ tracks $\|(I_d - (1-t)W_{x_0})\mu_0\|_2$ (Appendix, Section~\ref{sec:supp_experiments}, Figure~\ref{fig:supp_std_vs_bf}).
\end{remark}

\begin{remark}[Conditioning and Classifier-Free Guidance]
\label{rem:cfg}
Proposition~\ref{prop:pseudolinear} carries over directly to conditional generation. When class conditioning $c$ enters a bias-free DiT only through multiplicative scales $\gamma(t, c)$ (with a null token $\emptyset$ for unconditional dropout), any linear combination of 1-homogeneous maps remains 1-homogeneous, so classifier-free guidance \cite{ho2022cfg} preserves exact pseudo-linearity:
\begin{equation}
  f_\theta^{\text{CFG}}(x_t, t, c)
  = (1 - w)f_\theta(x_t, t, \emptyset) + w f_\theta(x_t, t, c)
  = \Big[(1 - w)W_{x_0;\theta}(x_t, t, \emptyset) + w W_{x_0;\theta}(x_t, t, c)\Big]x_t.
  \label{eq:cfg_homog}
\end{equation}
\end{remark}

\begin{remark}[1-Homogeneity vs.\ Bayes Optimality and Symmetry]
\label{rem:homog_symmetry}
Outside a single zero-mean Gaussian, the exact Bayes MMSE denoiser is \emph{not} 1-homogeneous, because scaling $x_t$ shifts the posterior weights nonlinearly for multimodal, non-zero-mean, or bounded data. Even on zero-mean Benchmark~B, the secant-chord term leaves a $24\%$--$32\%$ Euler residual at $t \in [0.5, 0.7]$ (Appendix, Eq.~\eqref{eq:supp_multimodal_jacobian} and Section~\ref{sec:supp_experiments}). Why, then, can a strictly 1-homogeneous DiT still match an unconstrained denoiser on ImageNet-256 (Section~\ref{sec:natural_images})? In high dimension $d$, $x_t$ concentrates on a thin radial shell $\|x_t\|_2 \approx R(t)$ of relative width $\mathcal{O}(1/\sqrt{d})$, where \emph{any} continuous denoiser $g$ is matched by its radial extension $f_{\text{hom}}(x) = \frac{\|x\|_2}{R}\,g(R x / \|x\|_2)$. Differentiating at $\|x\|_2 = R$ gives
\begin{equation}
  \nabla_x f_{\text{hom}}(x) = \nabla_x g(x) + \frac{g(x) - (\nabla_x g(x))x}{\|x\|_2^2}\,x^\top.
  \label{eq:radial_extension_jac}
\end{equation}
Enforcing strict 1-homogeneity thus trades exact Jacobian symmetry (Property~2) for an asymmetric rank-1 radial term whenever $g(x) - (\nabla_x g(x))x$ is not parallel to $x$ (Appendix, Section~\ref{sec:supp_prop1})---a distinction we revisit for both pixel-space shifts (Table~\ref{tab:supp_cifar10_edm}) and ImageNet-256 symmetry below.
\end{remark}

\subsection{Local Manifold Wiener Filtering: Contractive \texorpdfstring{$W$}{W} vs.\ Non-Contractive \texorpdfstring{$W_{x_0}$}{W\_x0}}
\label{sec:wiener_eigenvalues}

By Tweedie's first-order empirical-Bayes identity \cite{miyasawa1961,efron2011,raphan2011} (\cite{milanfar2025}, Eqs.\ 3.9, 4.3), the Bayes MMSE clean-signal denoiser under $x_t = (1-t)x_0 + t\varepsilon$ is the gradient of a scalar potential:
\begin{align}
  \hat{x}_0(x_t, t) = \E[x_0 \mid x_t]
  &= \frac{1}{1-t}\Big(x_t + t^2\nabla_{x_t}\log p_t(x_t)\Big) = \nabla_{x_t}\mathcal{E}_0(x_t, t).
  \label{eq:tweedie_potential}
\end{align}
Differentiating \eqref{eq:tweedie_potential} with respect to $x_t$ for \emph{any} distribution $p_{\text{data}}$ on $\mathcal{M}$ ($t \in (0, 1)$) yields Tweedie's second-order covariance identity \cite{efron2011,raphan2011} (cf.\ \cite{meng2021,boys2024} in diffusion):
\begin{align}
  W_{x_0}(x_t, t) := \nabla_{x_t}\E[x_0 \mid x_t]
  &= \mathcal{H}[\mathcal{E}_0(x_t, t)] = \frac{1}{1-t}\Big(I_d + t^2\nabla_{x_t}^2\log p_t(x_t)\Big) \nonumber \\
  &= \frac{1-t}{t^2}\Cov(x_0 \mid x_t) \succeq 0.
  \label{eq:tweedie_cov}
\end{align}
Equation~\eqref{eq:tweedie_cov} proves without distributional assumptions that $W_{x_0}(x_t, t)$ is automatically symmetric PSD with real, non-negative eigenvalues and eigenvectors $U(x_t)$ aligned with the principal axes of the local posterior $p(x_0 \mid x_t)$. Approximating the localized prior inside the aperture $r_{\text{eff}}(t)$ by a unimodal Gaussian $\mathcal{N}(\mu_0(x_t), \Sigma_0(x_t))$ with local covariance $\Sigma_0(x_t) = U(x_t)\diag(c_1(x_t),\allowbreak \dots, c_d(x_t))U(x_t)^\top$ ($c_k(x_t) \ge 0$) diagonalizes \eqref{eq:tweedie_cov} explicitly:

\begin{proposition}[Local Manifold Wiener Shrinkage Spectrum]
\label{prop:wiener_spectrum}
Under \eqref{eq:tweedie_cov} and the local Gaussian prior approximation $\mathcal{N}(\mu_0(x_t), \Sigma_0(x_t))$, the clean-signal Jacobian admits the eigendecomposition
\[
  W_{x_0}(x_t, t) = U(x_t)\diag\!\big(\lambda_1^{(x_0)}(x_t, t), \dots, \lambda_d^{(x_0)}(x_t, t)\big)U(x_t)^\top,
\]
with mode-$k$ eigenvalues
\begin{equation}
  \lambda_k^{(x_0)}(x_t, t) = \frac{(1 - t)\,c_k(x_t)}{(1 - t)^2 c_k(x_t) + t^2} = \frac{1}{1 - t} \cdot \underbrace{\frac{1}{1 + \snr_k(x_t, t)^{-1}}}_{\lambda_k(W) \in [0, 1)},
  \label{eq:lambda_x0}
\end{equation}
where $\snr_k(x_t, t) = \frac{(1-t)^2 c_k(x_t)}{t^2}$. When $p_{\text{data}} = \mathcal{N}(\mu_0, \Sigma_0)$ is globally Gaussian, \eqref{eq:lambda_x0} holds identically for all $x_t \in \R^d$.
\end{proposition}

\begin{proof}[Proof Sketch]
Differentiating $\E[x_0 \mid x_t]$ under $p(x_t \mid x_0) = \mathcal{N}(x_t; (1-t)x_0, t^2 I_d)$ yields \eqref{eq:tweedie_cov} for any $p_{\text{data}}$. Applying the Schur-complement conditional covariance formula gives $\Cov(x_0 \mid x_t) = t^2\Sigma_0(x_t)((1-t)^2\Sigma_0(x_t) + t^2 I_d)^{-1}$ (valid even when $c_k(x_t) = 0$); multiplying by $\frac{1-t}{t^2}$ gives \eqref{eq:lambda_x0}.\footnote{See Appendix, Section~\ref{sec:supp_prop2}, for the full derivation and multimodal mixture generalization.}
\end{proof}

\textbf{Contractive Wiener Shrinkage $W$ vs.\ Non-Contractive $W_{x_0}$ and $W_v$.} Equation~\eqref{eq:lambda_x0} highlights an important distinction when linking classical filtering to flow-matching ODEs:
\begin{itemize}[leftmargin=1.5em,itemsep=2pt,topsep=2pt]
  \item \emph{Pure Wiener shrinkage $W(x_t, t) := (1-t)W_{x_0}(x_t, t)$ is locally contractive:} under a local Gaussian prior, its eigenvalues $\lambda_k(W) = \frac{(1-t)^2 c_k}{(1-t)^2 c_k + t^2} = \frac{1}{1 + \snr_k^{-1}}$ lie strictly in $[0, 1)$ for every $t > 0$, driving $W^N \to 0$. Between competing multimodal basins, the secant-chord term $\Sigma_{\text{chord}}$ in Eq.~\eqref{eq:supp_multimodal_jacobian} can briefly push $\lambda_k(W) > 1$ (more generally, whenever the noisy marginal $p_t$ is locally non-log-concave).
  \item \emph{Clean-signal prediction $W_{x_0} = \frac{1}{1-t}W$ is NOT contractive:} dividing by $1-t$ compensates for the forward signal attenuation in $x_t = (1-t)x_0 + t\varepsilon$. Whenever $c_k(x_t) > \frac{t}{1-t}$, $\lambda_k^{(x_0)}(x_t, t) > 1$ (peaking at $\frac{\sqrt{c_k + 1} + 1}{2} > 1$ before settling to $1$ at $t = 0$). It is this rescaled, non-contractive operator $W_{x_0}$ that enters the reverse-ODE relaxation step $M_n = (1-\eta_n)I_d + \eta_n W_{x_0}$ in Section~\ref{sec:spectral_gap}.
  \item \emph{Velocity prediction $W_v = \frac{I_d - W_{x_0}}{t} = \frac{I_d - \frac{1}{1-t}W}{t}$ is also NOT contractive:} as shown in Section~\ref{sec:parameterizations}, its eigenvalues overshoot $[-1, 1]$ at intermediate clocks (and diverge as $1/t$ on off-manifold normal modes).
\end{itemize}

\begin{figure}[t]
  \centering
  \includegraphics[width=0.99\textwidth]{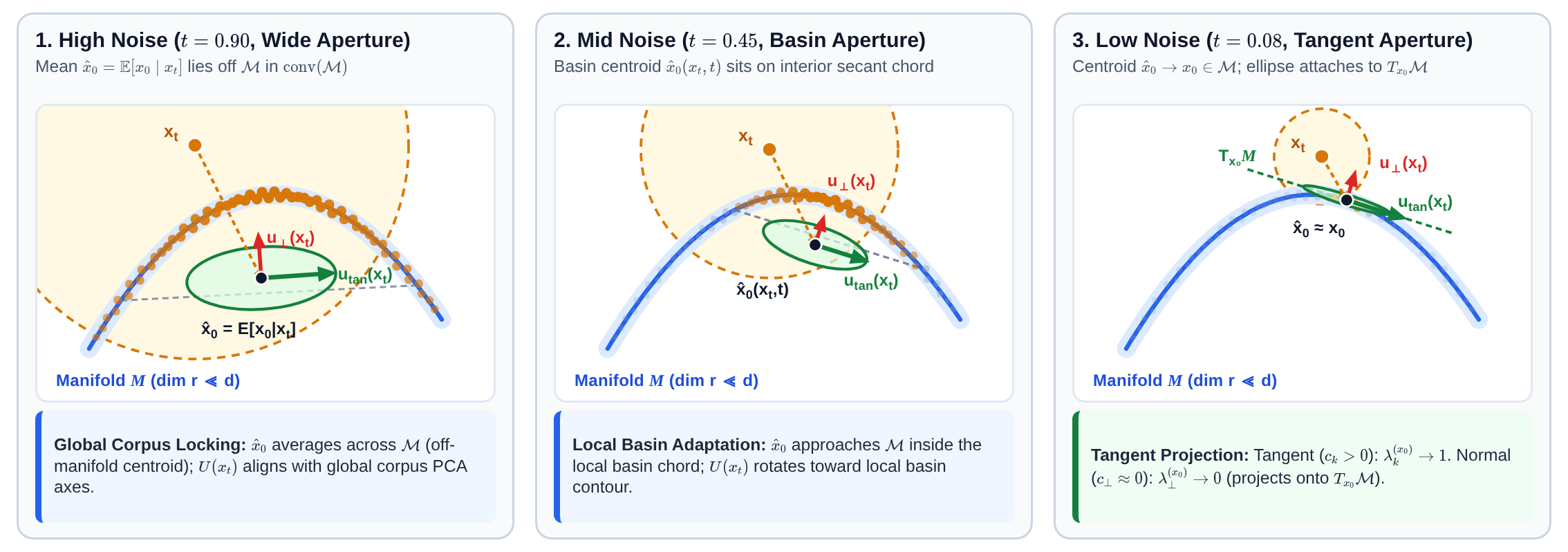}
  \caption{Geometric interpretation of Proposition~\ref{prop:wiener_spectrum}. As the reverse clock sweeps from $t = 0.90 \to 0.45 \to 0.08$, the scale-space aperture of radius $r_{\text{eff}}(t) = \frac{t}{1-t}$ shrinks onto the curved manifold $\mathcal{M}$ ($\dim r \ll d$). At finite noise ($t = 0.90, 0.45$), the posterior mean $\hat{x}_0 = \E[x_0 \mid x_t]$ and covariance ellipse $\Cov(x_0 \mid x_t)$ lie off $\mathcal{M}$ inside $\operatorname{conv}(\mathcal{M})$ along secant chords; as $t \to 0$ ($t = 0.08$), $\hat{x}_0 \to x_0 \in \mathcal{M}$ and the eigenvectors $U(x_t) = [u_{\text{tan}}(x_t), u_\perp(x_t)]$ attach to $T_{x_0}\mathcal{M}$, passing tangent modes ($\lambda_k^{(x_0)} \to 1$) while nulling normal modes ($\lambda_\perp^{(x_0)} \to 0$).}
  \label{fig:prop2_manifold}
\end{figure}

\textbf{Geometric Evolution and Multimodal Secant Chords.} Across $t: 1 \to 0$ (Figure~\ref{fig:prop2_manifold}), $\Sigma_0(x_t)$ evolves from the global training-corpus covariance $\Sigma_{\text{global}}$ ($t \to 1$), through a regional basin covariance ($t \approx 0.45$), down to the local tangent covariance on $T_{x_0}\mathcal{M}$ ($t \to 0$; cf.\ \cite{biroli2024,raya2023,guth2022}):
\begin{enumerate}[leftmargin=1.5em,itemsep=2pt,topsep=2pt,label=(\roman*)]
  \item \textbf{Energy Steepest Descent \& Tangent Projection:} Writing $\hat{x}_0 = \frac{1}{1-t}(x_t - t^2\nabla_{x_t}\mathcal{E})$ shows that each denoiser call descends the log-marginal energy $\mathcal{E}(x_t, t) = -\log p_t(x_t)$ (\cite{milanfar2025}, \S 3(d)). As $t \to 0$, tangent modes ($c_k(x_0) > 0$) satisfy $\lambda_k^{(x_0)} \to 1$ while off-manifold normal modes ($c_\perp = 0$) satisfy $\lambda_\perp^{(x_0)} \to 0$, so $W_{x_0}(x_t, t) \to P_{T_{x_0}\mathcal{M}}$ projects normal noise orthogonally onto $T_{x_0}\mathcal{M}$ \cite{kadkhodaie2024,pidstrigach2022,stanczuk2024,milanfar2025}.
  \item \textbf{Secant-Chord Rank Inflation ($t \approx 0.5$):} When $r_{\text{eff}}(t)$ straddles multiple basins before symmetry breaking \cite{biroli2024,raya2023}, the Law of Total Covariance splits $\Cov(x_0 \mid x_t) = \Sigma_{\text{within}}(x_t, t) + \Sigma_{\text{chord}}(x_t, t)$ into within-basin tangent variance plus between-basin secant-chord covariance.\footnote{See Appendix, Section~\ref{sec:supp_prop2} (Eq.~\eqref{eq:supp_multimodal_jacobian} and Figure~\ref{fig:supp_spectrum_snapshots}), for the exact Law-of-Total-Covariance decomposition and sorted-spectrum snapshots across clocks.} Together, misaligned within-basin subspaces and the between-basin secant-chord term $\Sigma_{\text{chord}}$ temporarily lift eigenvalues beyond $k = r$ at $t \approx 0.5$ before vanishing once a single basin dominates as $t \to 0$ (verified in Figure~\ref{fig:manifold_rotation_rank} and Appendix, Figure~\ref{fig:supp_spectrum_snapshots}).
\end{enumerate}

\subsection{Signal, Noise, and Velocity Parameterizations: Tangent vs.\ Normal Conditioning}
\label{sec:parameterizations}

Under $x_t = (1-t)x_0 + t\varepsilon$, predicting clean signal $\hat{x}_0$, noise $\hat{\varepsilon}$, or flow-matching velocity $\hat{v} = \hat{\varepsilon} - \hat{x}_0$ (the linear-schedule analogue of angular $v$-prediction \cite{salimans2022}) defines three operators sharing the exact same eigenvectors $U(x_t)$ and obeying
\begin{equation}
  (1 - t)W_{x_0}(x_t, t) + t W_\varepsilon(x_t, t) = I_d, \qquad W_v(x_t, t) = W_\varepsilon(x_t, t) - W_{x_0}(x_t, t) = \frac{I_d - W_{x_0}(x_t, t)}{t}.
  \label{eq:param_identities}
\end{equation}

\begin{table}[!htbp]
  \centering
  \caption{Spectral comparison of signal, noise, and velocity operators under $x_t = (1-t)x_0 + t\varepsilon$ ($c_k = c_k(x_t)$).}
  \label{tab:parameterizations}
  \small
  \begin{tabularx}{\textwidth}{@{}l l l l >{\raggedright\arraybackslash}X@{}}
    \toprule
    \textbf{Target} & \textbf{Operator} & \textbf{Eigenvalue $\lambda_k(x_t, t)$} & \textbf{Tangent ($c_k > 0$)} & \textbf{Off-Manifold Normal ($c_\perp = 0$) \& Poles} \\
    \midrule
    Signal $\hat{x}_0$ & $W_{x_0} = \frac{1}{1-t}W$ & $\frac{(1-t)c_k}{(1-t)^2 c_k + t^2}$ & $0 \to 1$ (peaks $> 1$) & Completely pole-free on $[0, 1]$: $\lambda_\perp^{(x_0)} \equiv 0$ identically \\
    Noise $\hat{\varepsilon}$ & $\frac{I_d - (1-t)W_{x_0}}{t}$ & $\frac{t}{(1-t)^2 c_k + t^2}$ & $1 \to 0$ & $1/t$ pole on normal modes ($t \to 0$); $\frac{1}{1-t}$ pole recovering $\hat{x}_0$ at $t \to 1$ \\
    Velocity $\hat{v}$ & $\frac{I_d - W_{x_0}}{t}$ & $\frac{t - (1-t)c_k}{(1-t)^2 c_k + t^2}$ & $+1 \to -1$ (zero at $\frac{c_k}{c_k+1}$) & Eliminates both endpoint poles on all tangent modes; shares $1/t$ pole on exact normal modes ($\lambda_\perp^{(v)} = 1/t$) \\
    \bottomrule
  \end{tabularx}
\end{table}

\begin{figure}[t]
  \centering
  \includegraphics[width=0.98\textwidth]{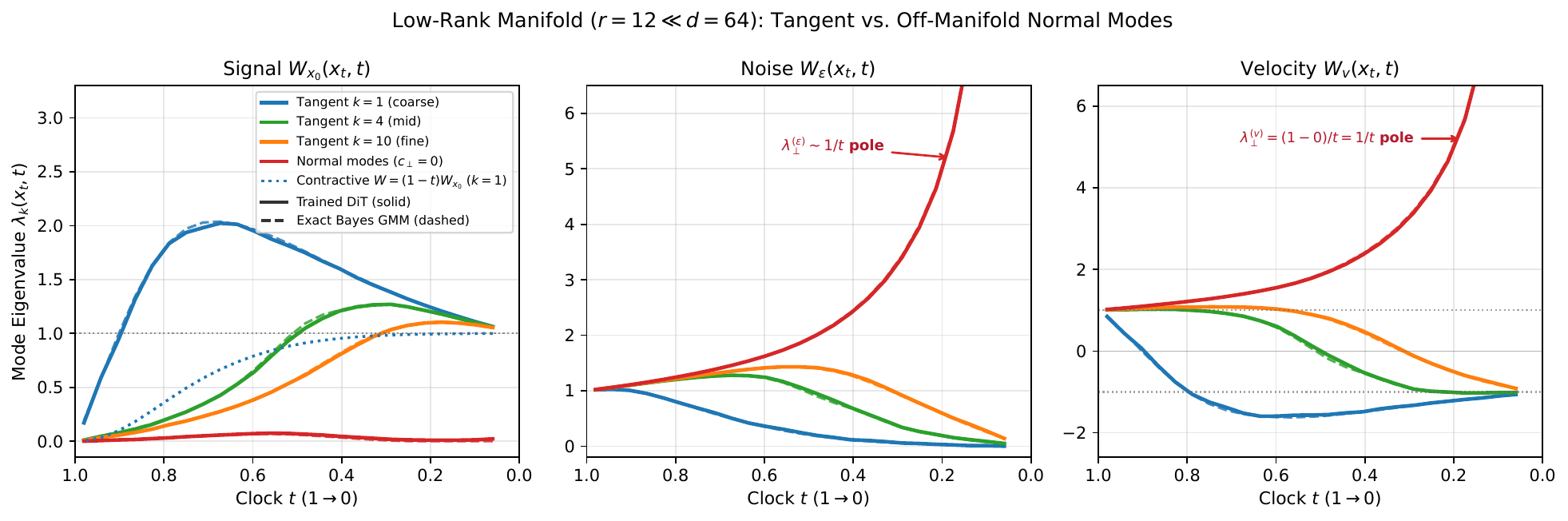}
  \caption{Low-rank oriented manifold ($r = 12 \ll d = 64$) single-step eigenvalues of Signal $W_{x_0}$, Noise $W_\varepsilon$, and Velocity $W_v$ comparing trained bias-free DiT (solid) vs.\ exact Bayes GMM (dashed) for tangent modes ($k = 1, 4, 10$) and off-manifold normal modes ($c_\perp = 0$, red). Left: Averaged across trajectories, $W = (1-t)W_{x_0}$ (dotted blue) stays below $1$, whereas $W_{x_0}$ rises above $1$ on coarse tangent modes and stays bounded near $0$ on normal modes. Center \& Right: Both $W_\varepsilon$ and $W_v$ exhibit the exact $1/t$ pole on normal modes ($c_\perp = 0$), while $W_v$ pins all tangent modes from $+1$ to $-1$.}
  \label{fig:parameterizations}
\end{figure}

Table~\ref{tab:parameterizations} and Figure~\ref{fig:parameterizations} clarify the exact spectral conditioning of all three targets on a low-dimensional manifold ($r \ll d$):
\begin{itemize}[leftmargin=1.5em,itemsep=2pt,topsep=2pt]
  \item \textbf{Tangent Modes ($c_k > 0$):} The velocity operator $W_v = \frac{I_d - W_{x_0}}{t}$ generalizes the classical graph Laplacian $(I_d - W)$ \cite{milanfar2013} to continuous clocks. On every tangent mode, $\lambda_k^{(v)}(x_t, t)$ is pinned to exact finite endpoints $+1$ ($t = 1$) and $-1$ ($t = 0$), crossing zero at $t_k = \frac{c_k}{c_k + 1}$ and eliminating the $\frac{1}{1-t}$ factor required when recovering $\hat{x}_0$ or $W_v = (W_\varepsilon - I_d)/(1-t)$ from $\hat{\varepsilon}$ near $t \to 1$.
  \item \textbf{Off-Manifold Normal Modes ($c_\perp = 0$):} Because $\lambda_\perp^{(x_0)} = 0$, substituting into \eqref{eq:param_identities} yields $\lambda_\perp^{(\varepsilon)}(t) = \frac{1}{t}$ \textit{and} $\lambda_\perp^{(v)}(t) = \frac{1 - 0}{t} = \frac{1}{t}$. Thus \emph{only} clean-signal prediction $W_{x_0}$ is strictly pole-free across both tangent and normal subspaces (Figure~\ref{fig:parameterizations}, left), whereas both $W_\varepsilon$ and $W_v$ exhibit a $1/t$ normal-mode pole as $t \to 0$ (Figure~\ref{fig:parameterizations}, center and right; cf.\ \cite{pidstrigach2022,stanczuk2024}).\footnote{By contrast, in a full-rank Gaussian ($c_k > 0$ for all $k$, Benchmark~A), all three parameterizations remain bounded as $t \to 0$.}
\end{itemize}

\textbf{Operator Conditioning vs.\ Loss Weighting.} While $W_{x_0}$ avoids the $1/t$ pole, training $f_\theta$ to predict $x_0$ with an \emph{unweighted} $L_2$ loss $\|f_\theta(x_t, t) - x_0\|_2^2$ weakens supervision at small $t$: because $x_t = (1-t)x_0 + t\varepsilon$ is already within $\mathcal{O}(t)$ of $x_0$, the trivial identity shortcut $f_\theta(x_t, t) \approx x_t$ ($W_{x_0;\theta} \approx I_d$) incurs only $\mathcal{O}(t^2)$ loss without projecting out off-manifold normal noise. Weighting the clean-signal loss by $1/t^2$ rescales that normal-mode error to $\mathcal{O}(1)$ at every clock $t$, forcing the network to null normal modes ($\lambda_\perp^{(x_0)} \to 0$) down to $t \to 0$. Since $\frac{1}{t^2}\|\hat{x}_0 - x_0\|_2^2 = \|\hat{v} - v\|_2^2$, this is algebraically equivalent to unweighted velocity loss---which is why our synthetic Benchmark~B trains $x_0$-prediction with $1/t^2$ weighting, while our ImageNet-256 \texttt{SiT} runs in Section~\ref{sec:natural_images} use standard velocity prediction directly to match the published recipe \cite{ma2024sit}.

\subsection{Basis Locking: From Global Harmonics to Local Tangent Subspaces}
\label{sec:eigenvector_locking}

The first half of generative transport---aligning the eigenvectors $U(x_t)$ of the filter with the local geometry of $\mathcal{M}$---unfolds in two conceptual phases as the scale-space aperture $r_{\text{eff}}(t) = \frac{t}{1-t}$ shrinks:
\begin{enumerate}[leftmargin=1.5em,itemsep=3pt,topsep=2pt]
  \item \textbf{High Noise ($t \to 1$) --- Global Training-Corpus Basis Locking:} Near pure noise, the wide aperture spans the entire training corpus, averaging across all manifold basins. The leading eigenvectors of $W_{x_0;\theta}(x_t, t)$ therefore lock onto the global training-corpus principal axes $U_{\text{global}}$ rather than any single image's local geometry.
  \item \textbf{Mid-to-Low Noise ($t \to 0$) --- Basis Rotation, Tangent Projection, and Gate Freezing:} As the aperture narrows onto a single basin, competing cross-basin secant chords briefly peak and then subside while the eigenvectors rotate smoothly from global harmonics onto the instance's local tangent space $T_{x_0}\mathcal{M}$. On a low-rank manifold ($r \ll d$), the spectral gap between tangent eigenvalues ($\lambda_k^{(x_0)} \to 1$) and normal eigenvalues ($\lambda_\perp^{(x_0)} \to 0$) stays open all the way to $t = 0$ (preventing the low-$t$ degeneracy that occurs in a full-rank Gaussian where all eigenvalues collapse to $1$).\footnote{See Appendix, Section~\ref{sec:supp_experiments} (Figure~\ref{fig:supp_gaussian_diag}), for the full-rank Gaussian eigenvector-degeneracy diagnostic.} Once $x_t$ settles inside its tangent basin, both the top-$r$ eigenbasis and the transformer's internal self-attention and MLP routing gates freeze. This \textit{basis locking} ($U(x_{t_{n-1}})^\top U(x_{t_n}) \approx I_d$) decouples consecutive reverse-ODE steps $M_n$ into independent scalar mode channels so step gains multiply without cross-mode mixing.
\end{enumerate}

\begin{figure}[t]
  \centering
  \includegraphics[width=0.82\textwidth]{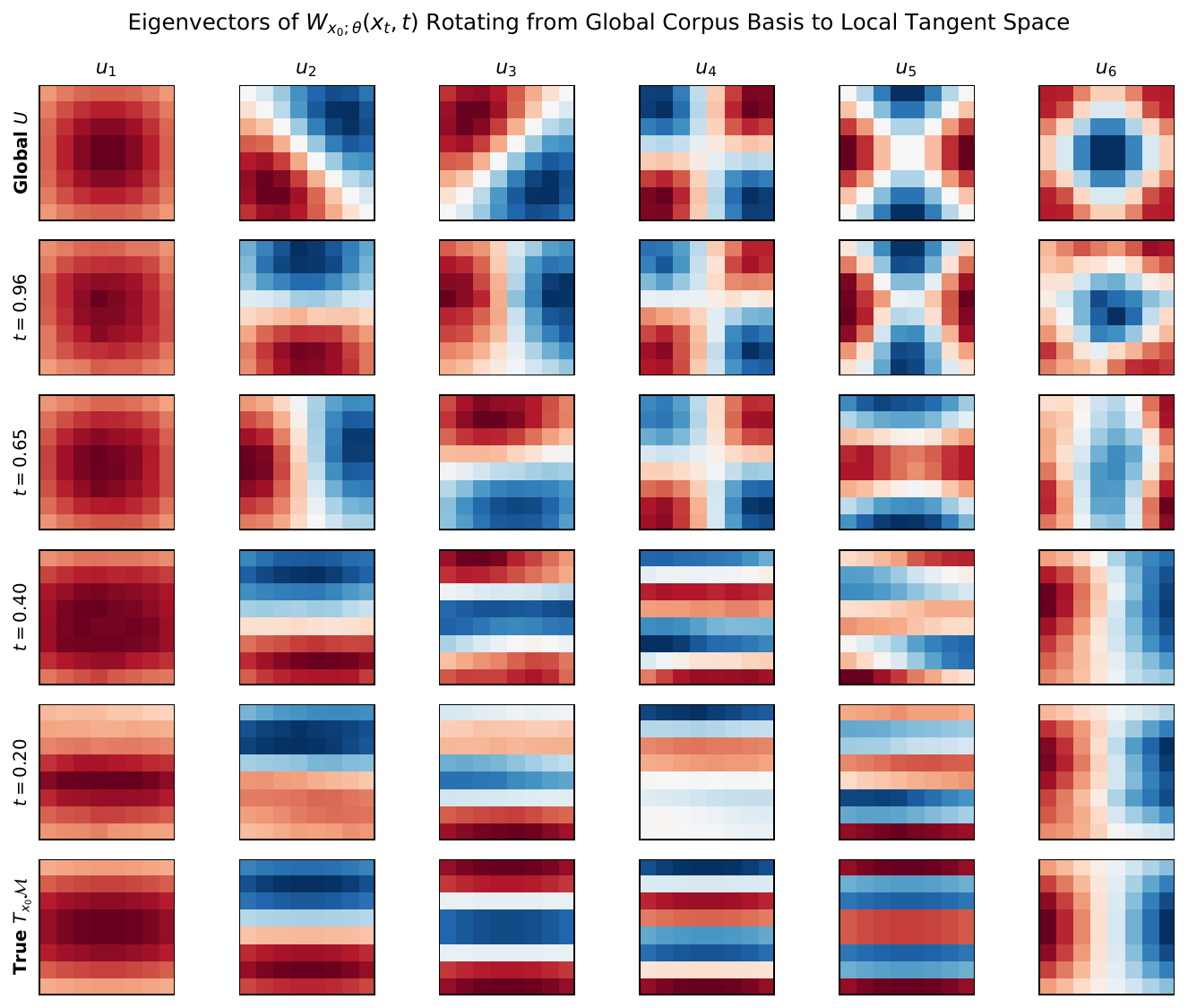}
  \caption{Leading spatial eigenvectors ($u_1, \dots, u_6$) of the symmetrized mean horizontal-basin Jacobian $\frac{1}{2}(\bar{W}_{x_0;\theta} + \bar{W}_{x_0;\theta}^\top)$ near $t \in \{0.96, 0.65, 0.40, 0.20\}$ (column-matched to resolve within-subspace degeneracy; exact grid clocks in Appendix, Section~\ref{sec:supp_experiments}), bracketed by the isotropic global basis $U_{\text{global}}$ (top row) and the true horizontal tangent basis $T_{x_0}\mathcal{M}$ (bottom row). At $t = 0.96$--$0.65$ the operator aligns with global harmonics; by $t = 0.40$--$0.20$ it rotates into horizontal contour modes.}
  \label{fig:eigenvector_visual}
\end{figure}

\begin{figure}[t]
  \centering
  \includegraphics[width=0.99\textwidth]{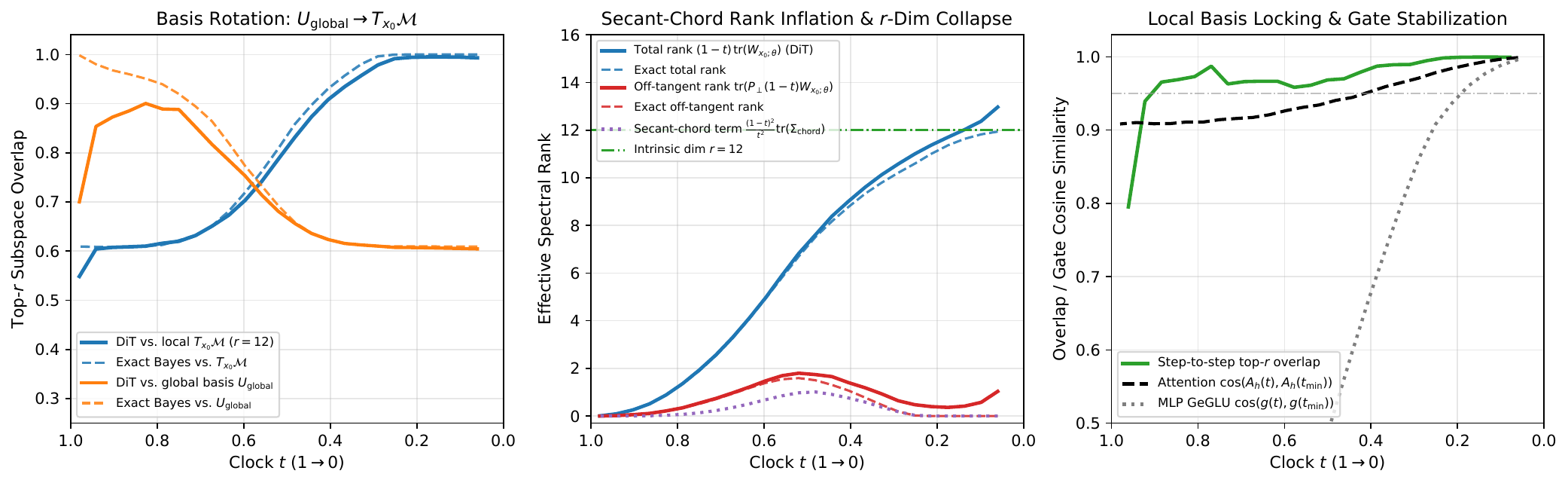}
  \caption{Basis rotation, secant-chord rank dynamics, and gate stabilization on Benchmark~B ($r = 12$; exact values and protocol in Appendix, Section~\ref{sec:supp_experiments}). Left: Top-$12$ subspace overlap tracks exact Bayes from $U_{\text{global}}$ near $t = 1$ onto $T_{x_0}\mathcal{M}$ ($99.3\%$ at $t_{\min} = 0.06$), with no low-$t$ degeneracy collapse. Center: Using $\tr(W) = \tr((1-t)W_{x_0;\theta})$, the off-tangent rank $\tr(P_\perp W)$ peaks near $t = 0.52$ before subsiding as total effective rank locks onto $r = 12$ (DiT solid, Bayes dashed). Right: Step-to-step top-$12$ overlap ($99.9\%$ for $t \le 0.25$) alongside self-attention and MLP GeGLU gate cosine similarity relative to $t_{\min} = 0.06$.}
  \label{fig:manifold_rotation_rank}
\end{figure}

Figures~\ref{fig:eigenvector_visual} and~\ref{fig:manifold_rotation_rank} confirm both phases directly on our low-rank oriented-manifold benchmark ($r = 12 \ll d = 64$, $B = 4$ basins). Visually, the leading spatial eigenvectors of the trained DiT rotate from isotropic global harmonics at high noise directly into horizontal edge contours matching the true tangent basis $T_{x_0}\mathcal{M}$ (Figure~\ref{fig:eigenvector_visual}). Quantitatively (Figure~\ref{fig:manifold_rotation_rank}), the trained DiT tracks exact Bayes across the full global-to-tangent rotation, reproduces the mid-noise secant-chord rank peak and its subsequent collapse onto intrinsic dimension $r = 12$, and locks both its top-$r$ eigenbasis and internal attention/MLP gates in the low-noise regime.

\section{From Stepwise Wiener Filters to the \texorpdfstring{$\sqrt{c_k}$}{sqrt(c\_k)} Generative Spectrum}
\label{sec:spectral_gap}

Once the eigenbasis $U(x_t)$ locks onto the manifold, generating a sharp sample from isotropic white noise $x_1 = \varepsilon \sim \mathcal{N}(0, I_d)$ requires matching the local clean covariance $\Sigma_0(x_0) =\allowbreak U(x_0)\diag(c_1(x_0),\allowbreak \dots, c_d(x_0))U(x_0)^\top$. Consequently, the cumulative $N$-step operator $M_{1:N}$ must act locally as a square root $\Sigma_0(x_0)^{1/2} Q$ for an orthogonal matrix $Q$:
\begin{equation}
  \begin{aligned}
    \Lambda_k^* = \sqrt{c_k(x_0)} \implies \Cov\!\big(M_{1:N}x_1\big)
    &= M_{1:N} I_d M_{1:N}^\top \\
    &= U(x_0)\diag\!\big((\sqrt{c_k(x_0)})^2\big)U(x_0)^\top = \Sigma_0(x_0),
  \end{aligned}
  \label{eq:cov_transport}
\end{equation}
sending off-manifold normal modes ($c_k(x_0) = 0$) to zero while restoring exact tangent variance $c_k(x_0)$. When $U(x_t)$ rotates along the trajectory so that $U_1 \neq U_N$, $M_{1:N}$ is no longer symmetric, and \eqref{eq:cov_transport} is governed by its singular values $\sqrt{c_k(x_0)}$ and left singular vectors rather than its eigenvalues. A single $L_2$-optimal denoiser $\hat{x}_0 = W_{x_0}(x_t, t)x_t$ cannot do this: by Proposition~\ref{prop:wiener_spectrum}, at high noise ($t \to 1$) its gain scales as $\lambda_k^{(x_0)}(x_t, t) \approx (1 - t)c_k \propto c_k$. Scaling a fine detail mode ($c_k \ll 1$) by its \textit{variance} $c_k$ rather than its \textit{standard deviation} $\sqrt{c_k}$ squares the attenuation and blurs fine texture into a conditional mean.

\textbf{How Residual-Flow ODE Relaxation Steps Telescope to $\sqrt{c_k}$.} Substituting Tweedie's formula \cite{efron2011} into the probability-flow ODE \cite{song2021,lipman2023,liu2023} (and the related iterative restoration ODE \cite{delbracio2023}) yields the \textit{residual flow} (cf.\ \cite{milanfar2025}, \S 4(a), Eq.\ 4.10, with prefactor $\frac{1}{2}\dot{\tau}_t/\tau_t = 1/t$ for $\tau_t = t^2$):\footnote{The last two equalities use $\hat{x}_0 = W_{x_0} x_t$ (exact for a bias-free DiT or zero-mean Gaussian). For general shifted or multimodal Bayes denoisers, Remark~\ref{rem:homog_symmetry} adds $-b/t$, while the variational ODE $\frac{d(\delta x_t)}{dt} = W_v(x_t, t)\delta x_t$ still holds identically, so \eqref{eq:euler_relaxation} acts on perturbations $\delta x_{t_n}$.}
\begin{equation}
  \frac{dx_t}{dt} = \frac{x_t - \E[x_0 \mid x_t]}{t} = \frac{x_t - \hat{x}_0(x_t, t)}{t} = \frac{I_d - W_{x_0}(x_t, t)}{t}\,x_t = W_v(x_t, t)x_t.
  \label{eq:residual_flow}
\end{equation}
Discretizing \eqref{eq:residual_flow} across $N$ reverse steps ($1 = t_N > t_{N-1} > \dots > t_0 = 0$, $\Delta t_n = t_n - t_{n-1}$) gives the affine relaxation step
\begin{equation}
  x_{t_{n-1}} = M_n(x_{t_n}, t_n)\,x_{t_n}, \qquad M_n(x_{t_n}, t_n) = I_d - \Delta t_n W_v(x_{t_n}, t_n) = (1 - \eta_n)I_d + \eta_n W_{x_0}(x_{t_n}, t_n),
  \label{eq:euler_relaxation}
\end{equation}
where $\eta_n = \frac{\Delta t_n}{t_n} \in (0, 1]$ and $W_{x_0} = \frac{1}{1-t_n}W$ is the rescaled (non-contractive) clean-signal operator. Blending $(1 - \eta_n)I_d$ with $\eta_n W_{x_0}$ preserves the symmetric PSD structure and exact eigenbasis $U(x_{t_n})$ of $W_{x_0}$ (since $I_d$ commutes with every operator) while retaining $(1 - \eta_n)x_{t_n}$ as a variance reservoir.

\begin{figure}[!htb]
  \centering
  \includegraphics[width=0.96\textwidth]{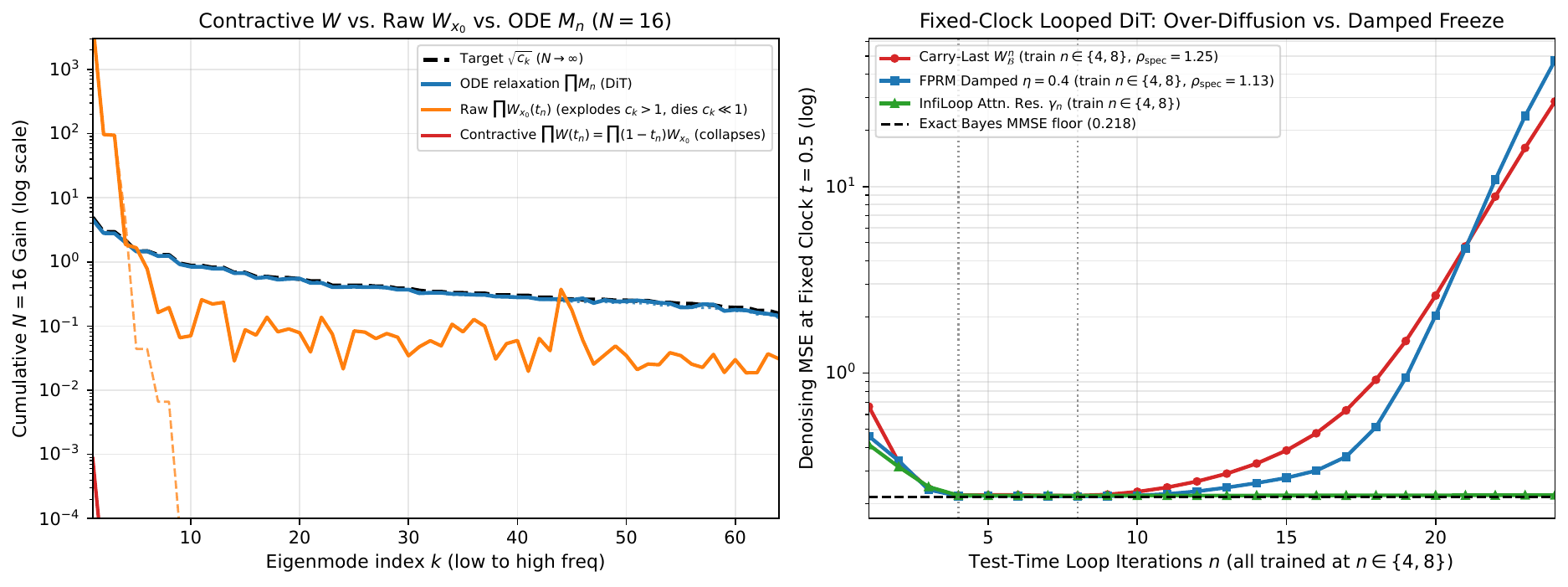}
  \caption{Affine relaxation $M_n = (1-\eta_n)I_d + \eta_n W_{x_0}$ (or $W_{\mathcal{B}}$) across reverse time and fixed-clock looped depth (full values and protocols in Appendix, Section~\ref{sec:supp_experiments}). Left ($N = 16$ midpoint steps, Benchmark~A): Pure Wiener shrinkage $\prod W$ ($W = (1-t)W_{x_0}$, red) collapses to zero; raw $\prod W_{x_0}$ (orange) blows up coarse modes while collapsing on fine modes (flooring near $10^{-2}$ from tiny off-diagonal leakage); ODE relaxation $\prod M_n$ (blue) tracks $\sqrt{c_k}$. Right (weight-tied Looped DiT at $t = 0.50$, matched $n \in \{4, 8\}$ supervision; Section~\ref{sec:looped_dit}): Both carry-last $W_{\mathcal{B}}^n$ (red) and anchored FPRM damping ($\eta = 0.4$, blue) diverge past the supervised window since $\rho_{\text{spec}} > 1$, whereas InfiLoop attention residuals (green) stay at the exact Bayes floor.}
  \label{fig:contraction_vs_looped}
\end{figure}

Figure~\ref{fig:contraction_vs_looped} (left) illustrates on our trained 2D DCT DiT why embedding $W_{x_0}$ inside the relaxation operator $M_n$ is essential: multiplying pure contractive Wiener filters ($\prod W$) drives every mode to zero, and multiplying raw non-contractive clean-signal filters ($\prod W_{x_0}$) blows up coarse modes ($c_k > 1$) while annihilating fine modes, whereas chaining ODE relaxation steps ($\prod M_n$) tracks $\sqrt{c_k}$ across all $64$ modes. Analytically, each step approximates to $\mathcal{O}(\Delta t_n^2)$ the exact step multiplier $\mu_{n,k}^{\text{exact}} = \frac{\sigma_k(t_{n-1})}{\sigma_k(t_n)}$ ($\sigma_k(t) = \sqrt{(1-t)^2 c_k + t^2}$), which \textit{telescopes} across all $N$ steps:
\begin{equation}
  \Lambda_k^{(N)} = \prod_{n=1}^N \mu_{n,k}^{\text{exact}} = \frac{\cancel{\sigma_k(t_{N-1})}}{\sigma_k(t_N)} \cdot \frac{\cancel{\sigma_k(t_{N-2})}}{\cancel{\sigma_k(t_{N-1})}} \cdots \frac{\sigma_k(t_0)}{\cancel{\sigma_k(t_1)}} = \frac{\sigma_k(0)}{\sigma_k(1)} = \frac{\sqrt{c_k}}{1} = \sqrt{c_k}.
  \label{eq:telescoping}
\end{equation}

\begin{proposition}[Local Log-Variance Integration and Spectral Variance Consistency]
\label{prop:log_variance}
In a stationary zero-mean Gaussian regime $p_{\text{data}} = \mathcal{N}(0, \Sigma_0)$ where $U(x_t) \equiv U(x_0)$ and $c_k(x_t) \equiv c_k(x_0)$ for all $t \in [0, 1]$, let $x_{t,k} := u_k^\top x_t$ and $\sigma_k^2(t) = (1-t)^2 c_k + t^2$ be the mode-$k$ marginal variance of $x_t$. Then the velocity eigenvalue satisfies the exact logarithmic derivative identity
\begin{equation}
  \lambda_k^{(v)}(t) = \frac{t - (1 - t)c_k}{(1 - t)^2 c_k + t^2} = \frac{1}{2}\frac{d}{dt}\ln \sigma_k^2(t) = \frac{d}{dt}\ln \sigma_k(t),
  \label{eq:vel_log_deriv}
\end{equation}
and integrating $\frac{dx_{t,k}}{dt} = \lambda_k^{(v)}(t)x_{t,k}$ backward from $t = 1$ ($\sigma_k(1) = 1$) to $t = 0$ ($\sigma_k(0) = \sqrt{c_k}$) yields the exact continuous-time ($N \to \infty$) cumulative gain
\begin{equation}
  \Lambda_k^{(\infty)} = \exp\!\left(-\int_0^1 \lambda_k^{(v)}(t)\,dt\right) = \frac{\sigma_k(0)}{\sigma_k(1)} = \sqrt{c_k(x_0)}.
  \label{eq:ode_sqrt_ck}
\end{equation}
\end{proposition}

\begin{proof}
Differentiating $\sigma_k^2(t) = (1-t)^2 c_k + t^2$ gives $\frac{d}{dt}\sigma_k^2(t) = 2(t - (1-t)c_k)$, so $\frac{d}{dt}\ln\sigma_k(t) = \frac{t - (1-t)c_k}{\sigma_k^2(t)} = \lambda_k^{(v)}(t)$. Substituting into $\frac{dx_{t,k}}{dt} = \lambda_k^{(v)}(t)x_{t,k}$ yields $\frac{d}{dt}(x_{t,k}/\sigma_k(t)) = 0$ on $(0, 1]$, integrating to $x_{0,k} = \frac{\sigma_k(0)}{\sigma_k(1)}x_{1,k} = \sqrt{c_k(x_0)}\,x_{1,k}$ (including $c_k = 0$ via $\lim_{t \to 0^+} \sigma_k(t) = 0$).
\end{proof}

Proposition~\ref{prop:log_variance} is the mode-wise spectral generalization of conditional-variance consistency (\cite{milanfar2025}, \S 4(a), Eqs.\ 4.11--4.17; see also \cite{pierret2025,wang2024gaussian} for analytical Gaussian diffusion ODE dynamics). Above $t_k = \frac{c_k}{c_k + 1}$, $\lambda_k^{(v)}(t) > 0$ damps noise; below $t_k$, $\lambda_k^{(v)}(t) < 0$ flips sign and amplifies mode $k$ like an adaptive unsharp mask. On non-stationary manifolds, $\sqrt{c_k(x_0)}$ serves as a local stationary benchmark, while variance drift $\dot{c}_k$ and basis rotation add finite, $\Delta t$-independent corrections rather than vanishing with step size. These corrections are governed by the total rotation angle and a variance-drift integrand that vanishes both near $t = 1$ and once the basis locks; exact perturbation and mode-crossing bounds appear in Appendix, Section~\ref{sec:supp_prop3}.

Figure~\ref{fig:n_step_convergence} validates Proposition~\ref{prop:log_variance} on Benchmark~A using midpoint-clock Euler steps $M_n = I_d - \Delta t_n W_v(x_{t_n}, t_{n-1/2})$: the cumulative product $M_1 \cdots M_N$ closely tracks exact analytical Midpoint Euler across all step counts, converging onto $\sqrt{c_k}$ while coarse modes emerge early near $t = 0.8$ and fine modes activate only as $t \to 0$ (echoing coarse-to-fine spectral generation \cite{rissanen2023,dieleman2024}).\footnote{See Appendix, Section~\ref{sec:supp_prop3} (Figure~\ref{fig:supp_n_step_cumulative}), for the superimposed $N = 1, 2, 4, 16, 64$ cumulative spectrum curves comparing the trained DiT directly against analytical Midpoint Euler.}

\textbf{ODE vs.\ SDE Variance Preservation.} Deterministic probability-flow ODEs preserve target variance $c_k$ solely by carrying an identity reservoir $(1 - \eta_n)I_d$ alongside the denoiser so amplitudes telescope to $\sqrt{c_k}$. Reverse SDE samplers \cite{song2021,karras2022edm,xu2023restart} take a complementary route: adding fresh isotropic noise $g_t\,d\bar{w}_t$ at every step lets the signal operator contract more strongly than in the ODE while the injected stochastic noise replenishes the remaining variance needed to keep the marginal variance at $\sigma_k^2(t)$ (at the price of needing more steps to average down discretization and fresh-noise fluctuations).

\begin{figure}[!htbp]
  \centering
  \includegraphics[width=0.94\textwidth]{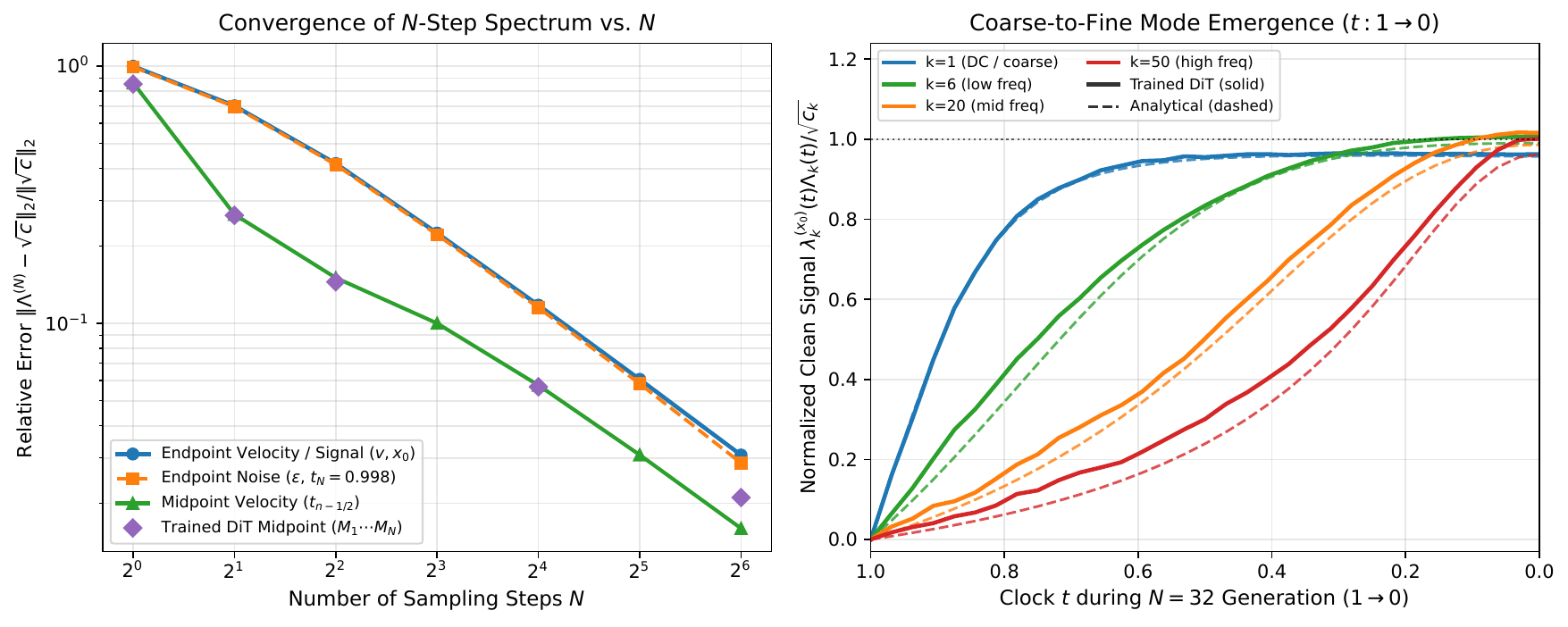}
  \caption{Left: Relative spectral error $\|\Lambda^{(N)} - \sqrt{c}\|_2 / \|\sqrt{c}\|_2$ vs.\ step count $N$; trained DiT Midpoint products (purple diamonds) track analytical Midpoint Velocity (green triangles) from $85.3\%$ ($N = 1$) to $2.10\%$ ($N = 64$, vs.\ $1.60\%$ analytical). Right: Coarse-to-fine emergence $\lambda_k^{(x_0)}(t)\Lambda_k(t)/\sqrt{c_k}$ (with partial cumulative gain $\Lambda_k(t) := \prod_{t_n > t} \mu_{n,k}$) along an $N = 32$ reverse trajectory ($t: 1 \to 0$), comparing trained DiT (solid) against analytical curves (dashed).}
  \label{fig:n_step_convergence}
\end{figure}

\subsection{Validation on Natural Images}
\label{sec:natural_images}

The $8 \times 8$ benchmarks in Sections~\ref{sec:dit_operators}--\ref{sec:spectral_gap} provide exact analytical ground truth. To verify that strict 1-homogeneity scales to real natural images without sacrificing generation quality, we train class-conditional \texttt{SiT-B/2} ($95.0$--$100.2\text{M}$ parameters) and \texttt{SiT-XL/2} ($479.8$--$497.2\text{M}$ parameters) models \cite{ma2024sit} on ImageNet-256 in the standard Stable Diffusion VAE latent space \cite{rombach2022ldm}, comparing a standard affine \texttt{adaLN-Zero} backbone against strictly bias-free counterparts under the same 400k-step Flow Matching recipe.\footnote{Frozen \texttt{sd-vae-ft-mse} latents ($32\times 32\times 4$, patch size 2) on ImageNet-2012. Both \texttt{SiT-B/2} (12 layers, width 768) and \texttt{SiT-XL/2} (28 layers, width 1152) use conditioning embedding width $256$ (vs.\ $768$/$1152$ in canonical $130\text{M}$/$675\text{M}$ SiT \cite{ma2024sit}), giving $100.2\text{M}$/$497.2\text{M}$ (\texttt{adaLN-Zero}) and $95.0\text{M}$/$479.8\text{M}$ (\texttt{BiasFree}) parameters. Full hyperparameters and evaluation protocols appear in Appendix, Section~\ref{sec:supp_experiments}.}

\begin{table}[!htbp]
  \centering
  \caption{ImageNet-256 \texttt{SiT-B/2} and \texttt{SiT-XL/2} (400k steps). FID-50k evaluates $50{,}000$ generated samples (50-step Euler ODE) against all $50{,}000$ ImageNet-2012 validation images at $w=1.0$ and $w=1.5$. Relative Euler residuals $\|b_v\|_2/\|\hat{v}_\theta\|_2$ ($b_v = \hat{v}_\theta - (\nabla_{x_t}\hat{v}_\theta)x_t$) are averaged over $32$ real validation latents via one exact FP32 JVP; additional $w=1.5$ clocks, default \texttt{bfloat16} values, and exact metric settings appear in Appendix, Section~\ref{sec:supp_experiments}. Reference canonical 400k-step baselines \cite{ma2024sit} ($130\text{M}$/$675\text{M}$, no CFG, uniform $t$, 250-NFE SDE, training-set FID): $33.0$ and $17.2$.}
  \label{tab:imagenet1k_sit_b2}
  \footnotesize
  \setlength{\tabcolsep}{4pt}
  \begin{tabular}{@{}lccccccc@{}}
    \toprule
    & & \multicolumn{2}{c}{\textbf{FID-50k} ($\downarrow$)} & \multicolumn{4}{c}{\textbf{$\|b_v\|_2 / \|\hat{v}_\theta\|_2$ (FP32)} ($\downarrow$)} \\
    \cline{3-4} \cline{5-8}
    & & & & \multicolumn{3}{c}{$w{=}1.0$} & $w{=}1.5$ \\
    \textbf{Model (ImageNet-256, 400k)} & \textbf{Params} & $w{=}1.0$ & $w{=}1.5$ & $t{=}0.05$ & $t{=}0.50$ & $t{=}0.80$ & $t{=}0.50$ \\
    \midrule
    \texttt{adaLN-Zero SiT-B/2} & $100.2\text{M}$ & $33.81$ & $12.26$ & $0.776$ & $1.742$ & $0.611$ & $1.750$ \\
    \texttt{BiasFree-SiT-B/2} (GeGLU) & $95.0\text{M}$ & $36.12$ & $13.24$ & $1.72{\times}10^{-7}$ & $1.34{\times}10^{-7}$ & $7.66{\times}10^{-8}$ & $2.12{\times}10^{-7}$ \\
    \texttt{BiasFree-SiT-B/2} (LeakyReLU) & $95.0\text{M}$ & $38.07$ & $14.48$ & $1.69{\times}10^{-7}$ & $1.39{\times}10^{-7}$ & $7.62{\times}10^{-8}$ & $2.23{\times}10^{-7}$ \\
    \midrule
    \texttt{adaLN-Zero SiT-XL/2} & $497.2\text{M}$ & $15.99$ & $4.84$ & $0.857$ & $1.664$ & $0.607$ & $1.734$ \\
    \texttt{BiasFree-SiT-XL/2} (GeGLU) & $479.8\text{M}$ & $17.20$ & $4.88$ & $1.87{\times}10^{-7}$ & $1.34{\times}10^{-7}$ & $8.81{\times}10^{-8}$ & $2.13{\times}10^{-7}$ \\
    \bottomrule
  \end{tabular}
\end{table}

\newpage
In Table~\ref{tab:imagenet1k_sit_b2}, our \texttt{adaLN-Zero} baselines match published 400k-step SiT quality at both scales ($33.81$ vs.\ $33.0$ for \texttt{SiT-B/2} and $15.99$ vs.\ $17.2$ for \texttt{SiT-XL/2} \cite{ma2024sit}, noting the protocol differences in the caption). Removing all additive biases, LayerNorm shifts, value-branch normalization, and additive positional embeddings keeps \texttt{BiasFree-SiT} (GeGLU) within $1.0$ FID of \texttt{adaLN-Zero} at \texttt{SiT-B/2} ($13.24$ vs.\ $12.26$) and nearly identical at \texttt{SiT-XL/2} ($4.88$ vs.\ $4.84$ under CFG; $17.20$ vs.\ $15.99$ without CFG), while cutting the velocity-network Euler residual $\|b_v\|_2/\|\hat{v}_\theta\|_2$ by over six orders of magnitude, from ${\sim}1$ down to ${\sim}10^{-7}$ (both without and with CFG, confirming Remark~\ref{rem:cfg}). Here residuals are measured directly on $\hat{v}_\theta$ in FP32 to avoid identity-skip attenuation and \texttt{bfloat16} rounding; full protocols, same-seed \texttt{SiT-XL/2} samples (Figure~\ref{fig:supp_same_seed_xl}), and a pixel-space CIFAR-10 EDM ablation (Table~\ref{tab:supp_cifar10_edm}) appear in Appendix, Section~\ref{sec:supp_experiments}.

\begin{figure}[t]
  \centering
  \includegraphics[width=0.86\textwidth]{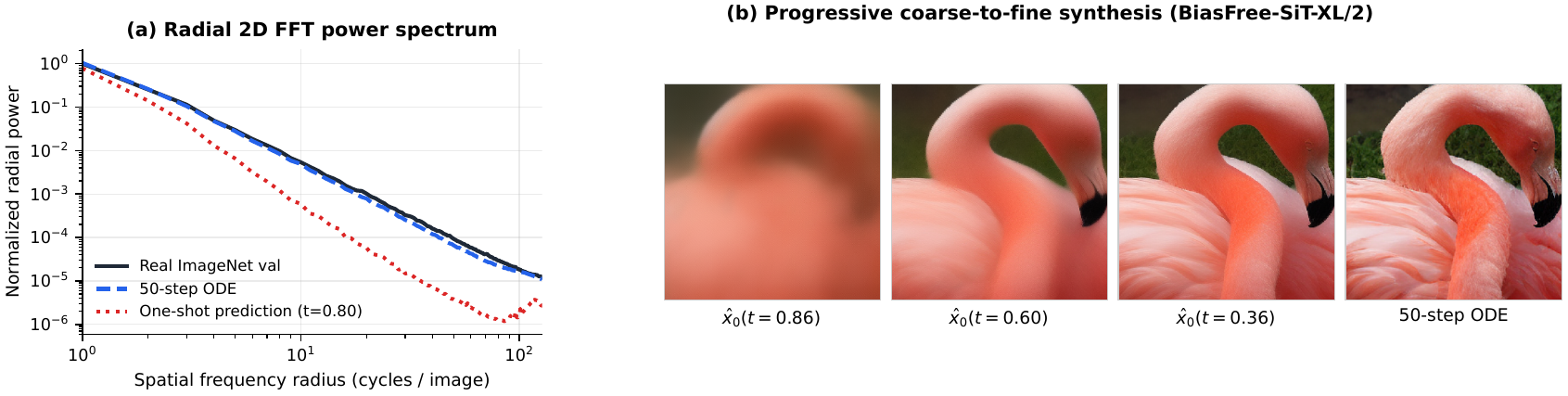}\vspace{-0.3em}
  \caption{One-shot denoising vs.\ multi-step ODE generation on full ImageNet-256 \texttt{BiasFree-SiT-XL/2} (GeGLU, $w=1.5$ CFG, FID-50k $4.88$). \textbf{(a)} Mean radial 2D FFT power spectrum across 256 samples: a single-shot clean estimate $\hat{x}_0(x_{0.80})$ preserves low-frequency structure but heavily attenuates high spatial frequencies (blur), whereas 50 reverse-ODE steps recover the power spectrum of real ImageNet validation images. \textbf{(b)} Clean estimates $\hat{x}_0(t)$ along a single reverse-ODE trajectory ($t=0.86 \to 0.60 \to 0.36$) and the final 50-step sample, showing progressive coarse-to-fine restoration of fine detail.}
  \label{fig:natural_image_validation}
  \vspace{-0.8em}
\end{figure}

Figure~\ref{fig:natural_image_validation} illustrates the paper's core distinction between one-shot denoising and multi-step generation on real images. Because a single-shot MMSE denoiser shrinks weak high-frequency modes in proportion to their variance $c_k$ (reducing their power to $\propto c_k^2$), early predictions retain coarse shape while blurring fine texture. Chaining 50 reverse-ODE steps lifts those mode amplitudes to $\sqrt{c_k}$, recovering the real-image power spectrum ($c_k$) and sharp natural detail.

\textbf{Operator-Level Diagnostics on ImageNet-256.} To test whether the spectral picture of Section~\ref{sec:dit_operators} holds beyond $8 \times 8$ benchmarks---without computing $4{,}096$-pass full Jacobians on \texttt{SiT-B/2} and \texttt{SiT-XL/2}---Figure~\ref{fig:in1k_spectral_diag} evaluates three lightweight diagnostics (details in Appendix, Section~\ref{sec:supp_experiments}). Across all three panels, \texttt{BiasFree-SiT} and \texttt{adaLN-Zero} trace the same curves closely:
\begin{itemize}[leftmargin=1.5em,itemsep=1pt,topsep=1pt]
  \item \textbf{Attention evolution (a):} Attention maps shift fastest near $t = 1$ and then refine steadily toward the final map (${\sim}0.45 \to {\sim}0.90$ at $t = 0.24$), contrasting with Benchmark~B's sharp early plateau.
  \item \textbf{Emergent symmetry (b):} Without any explicit symmetry constraint, $W_{x_0;\theta}$ and $J_v$ maintain $\langle J, J^\top\rangle_F / \|J\|_F^2 \approx 0.90$--$0.99$ away from their identity-dominated endpoints---vs.\ $0$ for a random matrix (over $95\%$ symmetric Frobenius energy, vs.\ $50\%$ at random). \texttt{BiasFree-SiT-XL/2} matches \texttt{adaLN-Zero} within $1$ SE throughout, consistent with the rank-1 radial term of Remark~\ref{rem:homog_symmetry} staying small in Frobenius norm.
  \item \textbf{Effective rank (c):} Out of $4{,}096$ latent coordinates, $\tr(W)$ activates only ${\sim}24$ ($0.6\%$) at $t = 0.90$ and ${\sim}755$ ($18\%$) at $t = 0.50$---far below the $2{,}048$ expected for isotropic $\mathcal{N}(0, I_d)$---before rising to ${\sim}3{,}700$ ($90\%$) at $t = 0.05$. Because \texttt{sd-vae-ft-mse} latents are compressed and posterior-sampled during training, nearly all coordinates retain small positive variance, behaving like Benchmark~A rather than Benchmark~B's exact zero-variance modes and deferring any $1/t$ pole of $W_v$ below $t = 0.05$.
\end{itemize}

\begin{figure}[t]
  \centering
  \includegraphics[width=0.99\textwidth]{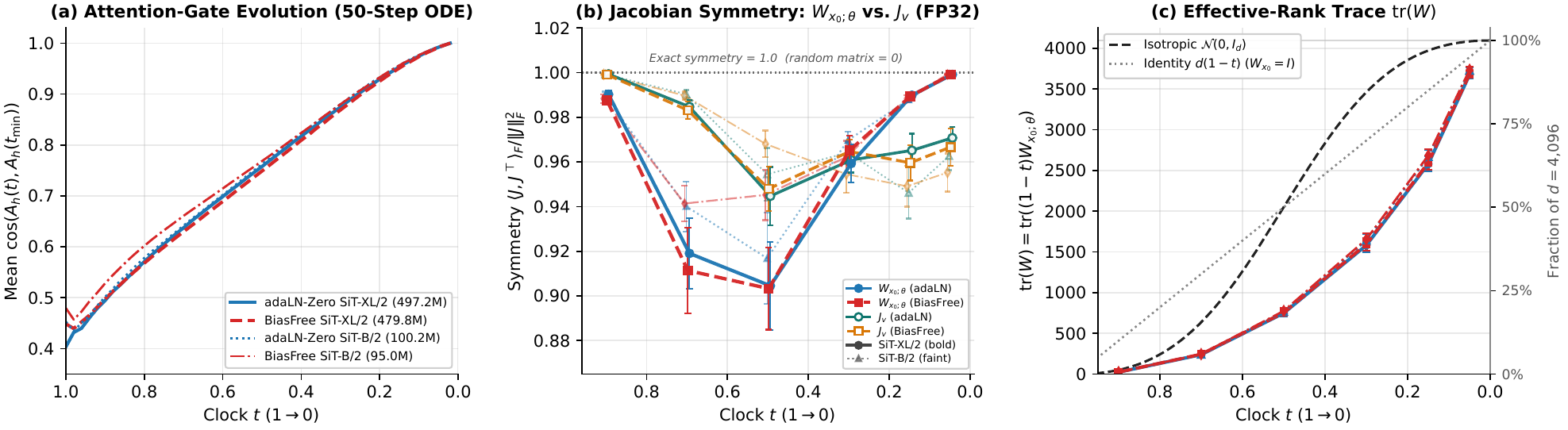}
  \caption{Lightweight operator diagnostics on ImageNet-256 \texttt{SiT-B/2} ($100.2\text{M}$ \texttt{adaLN-Zero} vs.\ $95.0\text{M}$ \texttt{BiasFree} GeGLU) and \texttt{SiT-XL/2} ($497.2\text{M}$ vs.\ $479.8\text{M}$); full protocols in Appendix, Section~\ref{sec:supp_experiments}. \textbf{(a)} Mean attention cosine $\cos(A_h(t), A_h(t_{\min}))$ ($t_{\min} \approx 0.02$) along 50-step CFG ($w = 1.5$) ODE rollouts ($8$ classes). \textbf{(b)} 2-JVP FP32 Jacobian symmetry $\langle J, J^\top\rangle_F / \|J\|_F^2$ ($16$ pairs $\times$ $16$ validation latents, $\pm 1$ jackknife SE, $w = 1.0$) for $W_{x_0;\theta}$ (filled) and $J_v$ (open). \textbf{(c)} Hutchinson trace $\tr(W) = \tr((1 - t)W_{x_0;\theta})$ ($\pm 1$ SE, $16$ latents $\times$ $16$ probes) vs.\ an isotropic $\mathcal{N}(0, I_d)$ prior and the identity shortcut $d(1 - t)$ ($d = 4{,}096$).}
  \label{fig:in1k_spectral_diag}
\end{figure}

\section{A Spectral Perspective on Modern Diffusion Techniques}
\label{sec:literature}

Many practical advances in diffusion modeling (caching, guidance schedules, solvers, correctors, distillation, and weight-tied looping) were developed for different engineering reasons and involve factors beyond local linear spectra. Still, viewing them through our two-part spectral lens---(a) locking and preserving the local tangent basis $U(x_t)$, and (b) lifting mode gains from $c_k$ toward $\sqrt{c_k}$---clarifies how they connect to classical adaptive filtering (Table~\ref{tab:taxonomy}). We do not claim that spectral dynamics are the sole causal driver in large models, only that the operator algebra aligns well with observed empirical behavior.

\begin{table}[!htbp]
  \centering
  \caption{Spectral perspective on six modern diffusion technique families and their classical adaptive-filtering counterparts \cite{milanfar2013}.}
  \label{tab:taxonomy}
  \small
  \setlength{\tabcolsep}{4.5pt}
  \begin{tabularx}{\textwidth}{@{}>{\raggedright\arraybackslash}p{0.23\textwidth} >{\raggedright\arraybackslash}p{0.17\textwidth} >{\raggedright\arraybackslash}X >{\raggedright\arraybackslash}p{0.22\textwidth}@{}}
    \toprule
    \textbf{Method Family} & \textbf{Iteration Domain} & \textbf{Spectral Interpretation on $W_{x_0;\theta}$} & \textbf{2013 Counterpart \cite{milanfar2013}} \\
    \midrule
    Feature Caching \cite{ma2024deepcache,selvaraju2024fora,liu2025teacache} & Adjacent denoising steps & Reuses cached features or residuals (related to slowly varying $U(x_t)$ and gates) & Pilot stability $W(\hat{x}_0^{(0)}) \approx W(x_0)$ \\
    CFG \& Intervals \cite{ho2022cfg,kynkaanniemi2024} & Mid-noise ODE steps & $(1{-}w)W_{\text{uncond}} + w W_{\text{cond}}$ damps directions where conditioning shrinks variance and shifts the mean & Conditional contrast / damping \\
    High-Order \& Interior Solvers \cite{karras2022edm,lu2022dpmsolver,zhao2023unipc} & Clocks $t_n \in (0, 1)$ & Rational/multistep factors $a_n I_d + b_n W_{x_0}(t_n)$ approximate $\sqrt{c_k}$ & Rational filter design \\
    Distillation, Reflow, \& Priming \cite{salimans2022,song2023,boffi2024,yin2024,liu2023,frans2025shortcut,geng2025meanflow,park2026} & Single / few passes & Compresses basis lock and $c_k \to \sqrt{c_k}$ lifting into depth or coupling & Multi-stage filter cascade / whitening \\
    Correctors \& Data-Space Iter.\ \cite{ahn2026,lin2026} & Fixed $t$ or clean pilot & Lifts shrunk modes toward $\sqrt{c_k}$ without re-scrambling locked gates & Tukey's twicing / anchored recursion \\
    Looped Diffusion \& Reasoning \cite{chng2026,movahedi2026,li2026} & Shared depth $\mathcal{B}^N$ at fixed $t$ & Self-modulating attention \cite{chng2026,zhai2026xsa}, damping \cite{movahedi2026}, and gating \cite{li2026} curb collapse and drift & Perron--Frobenius $W^N$ vs.\ damped relaxation \\
    \bottomrule
  \end{tabularx}
\end{table}

\textbf{Feature Caching and Local Gate Stability.} Inference accelerators avoid recomputing slowly varying representations across adjacent denoising steps: DeepCache \cite{ma2024deepcache} reuses deep U-Net up-sampling features, FORA \cite{selvaraju2024fora} reuses DiT attention and MLP outputs, and TeaCache \cite{liu2025teacache} reuses transformer block-stack residuals whenever timestep-modulated inputs change slowly, while always evaluating the first and last steps. Rather than freezing only the 0-homogeneous routing gates $(A_h, g)$, these methods cache full intermediate activations---typically periodically or at intermediate steps where consecutive changes are smallest \cite{liu2025teacache}. Our oriented manifold benchmark (Figure~\ref{fig:manifold_rotation_rank}, right) illustrates a closely related phenomenon inside a single tangent basin ($t \le 0.25$), where both the leading eigenbasis $U(x_t)$ and internal routing gates vary slowly while the ODE continues telescoping scalar gains toward $\sqrt{c_k(x_0)}$.

\subsection{Looped Diffusion Transformers at Fixed Clock}
\label{sec:looped_dit}

Instead of advancing clock $t$, \textit{Looped Diffusion Transformers} (\emph{Looped-DiT} \cite{chng2026}) iterate a weight-tied block or shared block group $\mathcal{B}$ across $n = 1, \dots, N$ loops on state $x_t^{(n)}$ at fixed $t$, starting from $x_t^{(0)} = x_t$. By Proposition~\ref{prop:pseudolinear}, an unanchored bias-free block acts as $\mathcal{B}(x_t^{(n-1)}; x_t) = W_{\mathcal{B}}(x_t^{(n-1)}; x_t)x_t^{(n-1)}$, becoming pseudo-affine in $x_t^{(n-1)}$ when an additive input anchor $x_t$ is re-injected (Appendix, Section~\ref{sec:supp_prop4}). Feeding outputs directly back into $\mathcal{B}$ multiplies $W_{\mathcal{B}}^N$---the neural counterpart of undamped classical diffusion $W^N$ (\cite{milanfar2013}, Eq.\ 21)---which over-smooths modes with $|\lambda_k^{(\mathcal{B})}| < 1$ and diverges on modes with $|\lambda_k^{(\mathcal{B})}| > 1$. This block-level instability is distinct from the Perron--Frobenius rank-1 collapse $\nu_{k \ge 2}^N \to 0$ proved for \emph{pure} self-attention $A_h^N$ without skip connections or MLPs \cite{dong2021}.

A clean mathematical remedy is to replace carry-last iteration $W_{\mathcal{B}}^N$ with the same damped affine relaxation form that stabilizes our reverse diffusion ODE in \eqref{eq:euler_relaxation}:
\begin{equation}
  x_t^{(n)} = (1 - \eta_n)x_t^{(n-1)} + \eta_n \mathcal{B}(x_t^{(n-1)}; x_t) = \underbrace{\Big[(1 - \eta_n)I_d + \eta_n W_{\mathcal{B}}(x_t^{(n-1)}; x_t)\Big]}_{M_n(x_t^{(n-1)}; x_t)}\, x_t^{(n-1)},
  \label{eq:unified_loop_relaxation}
\end{equation}
with step eigenvalue $\mu_{n,k}(\eta_n) = 1 - \eta_n(1 - \lambda_k^{(\mathcal{B})})$. The second equality holds for an unanchored 1-homogeneous block; when an additive input anchor $x_t$ is present, $M_n$ acts on perturbations $\delta x^{(n)} = x_t^{(n)} - x^*$ around a fixed point $x^*$. In image diffusion, \emph{Looped-DiT} \cite{chng2026} curbs the erosion of local information across loops---the analogue of repeated-attention contraction in our spectral view---using gated attention or, preferably, exclusive self-attention \cite{zhai2026xsa}. Structurally similar damped recurrences appear in fixed-clock reasoning models: \emph{FPRM} \cite{movahedi2026} applies constant damping $\eta \in (0, 1]$ to pull complex eigenvalues inside the unit disk, whereas \emph{InfiLoop} \cite{li2026} uses adaptive depth-attention gating $\gamma_n$ to damp or freeze $M_n \to I_d$ (Proposition~\ref{prop:supp_looped_stability}(b)). Although discrete reasoning operates in a very different regime where continuous ``manifold locking'' is only a loose metaphor, this shared contraction algebra can be tested directly on continuous denoising. In Figure~\ref{fig:contraction_vs_looped} (right), we compare carry-last, fixed-damping, and decaying-gate updates on a weight-tied Looped DiT at $t = 0.50$ under matched $n \in \{4, 8\}$ supervision over $1{,}024$ held-out samples. Fixed damping ($\eta = 0.4$) lowers the local spectral radius from $1.25$ to $1.13$ and stays tighter through $n \approx 20$, yet \emph{both} fixed-step rules still satisfy $\rho_{\text{spec}} > 1$ and diverge past the supervised window, reaching MSE $47.3$ for FPRM and $28.5$ for carry-last at $n = 24$. Only decaying-gate attention residuals remain at the Bayes floor ($0.222$ vs.\ $0.218$) through $n = 24$.\footnote{See Appendix, Section~\ref{sec:supp_prop4} (Proposition~\ref{prop:supp_looped_stability}), for the complex unit-disk contraction bound on fixed-point perturbations and the depth-attention equivalence proof.}

\subsection{Guidance, Inference-Time Correctors, and Clean-Manifold Iteration}
\label{sec:correctors_dataspace}

Three inference-time techniques illustrate how basis preservation and $\sqrt{c_k}$ spectral lifting interact in practice:
\begin{itemize}[leftmargin=1.5em,itemsep=3pt,topsep=2pt]
  \item \textbf{Classifier-Free Guidance and Guidance Intervals \cite{ho2022cfg,kynkaanniemi2024}:} By Eq.~\eqref{eq:cfg_homog}, CFG shifts the predicted mean to $\hat{x}_{0,c} + (w - 1)(\hat{x}_{0,c} - \hat{x}_{0,\emptyset})$ and replaces $W_{x_0}$ with $W_{x_0}^{\text{CFG}} = W_{\text{cond}} + (w - 1)(W_{\text{cond}} - W_{\text{uncond}})$. Notice the sign in Tweedie's identity $W_{x_0} = \frac{1-t}{t^2}\Cov(x_0 \mid x_t)$: \emph{sharpening} the posterior means \emph{reducing} posterior variance, so along inter-class secant and off-class unit directions $u$ where conditioning removes uncertainty, $u^\top(W_{\text{cond}} - W_{\text{uncond}})u < 0$. Setting $w > 1$ therefore \emph{decreases} $\lambda_k^{(x_0)}$---even driving $W_{x_0}^{\text{CFG}}$ indefinite at large $w$---and increases $\lambda_k^{(v)} = (1 - \lambda_k^{(x_0)})/t$, damping those modes relative to $w = 1$. This gives a direct spectral reason why strong CFG contracts variance and narrows diversity. Conversely, CFG raises $\lambda_k^{(x_0)}$ only along within-class tangent directions whose conditional variance exceeds the unconditional average (e.g., horizontal-edge modes for a horizontal class). This also explains why restricting CFG to a mid-noise interval \cite{kynkaanniemi2024} helps: near $t \to 1$ guidance skews the global basis and overly contracts diversity, while near $t \to 0$ the trajectory is already committed to one class ($W_{\text{cond}} \approx W_{\text{uncond}}$) so extra guidance mainly amplifies estimation mismatch.
  \item \textbf{Iterative Prediction-Correction as Local Twicing \cite{ahn2026}:} Ahn et al.\ pair a base denoiser $\hat{x}_0^{(0)} = W_{x_0}(x_t, t)x_t$ with $N$ steps of a clean-space corrector $\hat{x}_0^{(n)} = C_\phi(\hat{x}_0^{(n-1)}, t)$ at fixed $t$. Extrapolating beyond the supervised step count ($N > N_{\text{train}}$) leaves reconstruction error above the base-denoiser baseline while still lowering FID, until large $N$ degrades quality and can introduce overly coherent, regular grid-like artifacts. From a filtering viewpoint, training $C_\phi$ to restore sharp $x_0$ from already-shrunk $\hat{x}_0^{(0)}$ turns $W_C$ into a local boosting filter ($\lambda_k^{(C)}(t) > 1$), analogous to the boosting factor $(2I_d - W)$ inside Tukey's twicing $(2I_d - W)W$ (\cite{milanfar2013}, Eq.\ 42, $k = 1$, and following): lifting gains from $c_k$ toward $\sqrt{c_k}$ trades pointwise distortion for perceptual variance \cite{blau2018,milanfar2025}, while iterating too far overshoots $\sqrt{c_k}$ into ringing.
  \item \textbf{Data-Space Iteration vs.\ Stochastic Sampling \cite{lin2026,karras2022edm,xu2023restart}:} At very small step counts $N$, re-noising a clean estimate with fresh isotropic noise $\varepsilon'$ can perturb $\hat{x}_0^{(n-1)}$ off-manifold and disturb its locked routing gates. Data-space iteration \cite{lin2026} avoids this by anchoring on fixed initial noise $\varepsilon$ and iterating $\hat{x}_0^{(n)} = G_\theta(\hat{x}_0^{(n-1)}, \varepsilon, n)$ with distribution matching \cite{yin2024}, similar to classical input-anchored residual recursion (\cite{milanfar2013}, Eq.\ 44). At larger $N$, by contrast, stochastic sampling ($S_{\text{churn}}$ \cite{karras2022edm}) and Restart \cite{xu2023restart} remain effective because subsequent steps have enough budget to re-lock the basis while contracting discretization error.
\end{itemize}

\subsection{High-Order Solvers and Few-Step / One-Step Generators}
\label{sec:one_step}

Few-step and one-step generators aim to reach the target amplitude $\Lambda_k^* = \sqrt{c_k(x_0)}$ without a long uniform-Euler cascade. Three well-known strategies compress this product directly:
\begin{itemize}[leftmargin=1.5em,itemsep=3pt,topsep=2pt]
  \item \textbf{High-Order and Interior-Pole Solvers \cite{karras2022edm,lu2022dpmsolver,zhao2023unipc}:} Multistep and Heun integrators build higher-order rational combinations of $W_{x_0}(x_{t_n}, t_n)$ that approximate $\sqrt{c_k}$ far more accurately per function evaluation than uniform Euler steps. On Benchmark~A with known $c_k$, an oracle spectral fit with a single interior pole $t_1 \in (0, 1)$ already matches ${\sim}16$ uniform Euler steps, and two poles match ${\sim}32$ (Table~\ref{tab:supp_one_step}).
  \item \textbf{Distillation and Flow-Map Matching \cite{salimans2022,song2023,boffi2024,yin2024,frans2025shortcut,geng2025meanflow}:} Whether trained via teacher distillation---such as progressive step halving \cite{salimans2022} and distribution-matching distillation with paired ODE regression \cite{yin2024}---or from-scratch consistency, flow-map, and average-velocity objectives \cite{song2023,boffi2024,frans2025shortcut,geng2025meanflow}, few-step models compress both basis rotation $U(x_1) \to U(x_0)$ and spectral telescoping $\prod M_n \to \sqrt{c_k(x_0)}$ into the network's internal layer depth.
  \item \textbf{Reflow and Two-Stage Priming \cite{liu2023,park2026}:} Reflow \cite{liu2023} straightens noise-to-data couplings so that a single Euler step matches $\sqrt{c_k(x_0)}$. Two-stage Priming Models \cite{park2026} follow our two-task decomposition even more directly: Stage~1 trains with a denoising loss at an intermediate noise level ($t_{\text{prime}} = 0.8$) to establish semantic basins and a symmetric PSD operator structure (Property~2), and Stage~2 post-trains from pure noise ($t = 1$) using entropic optimal transport (Sinkhorn divergence) in frozen pretrained feature spaces to match the data distribution, which in our spectral view lifts the already-aligned basis from $c_k$ toward $\sqrt{c_k}$.\footnote{See Appendix, Section~\ref{sec:supp_prop4} (Table~\ref{tab:supp_one_step} and Figure~\ref{fig:supp_few_step_spectrum}), for quantitative 1-step and 2-step spectral comparisons on the 2D DCT benchmark.}
\end{itemize}

\section{Conclusion}
\label{sec:conclusion}

Classical adaptive filtering \cite{milanfar2013}, ideal energy-based denoisers \cite{milanfar2025}, and modern diffusion on curved image manifolds share a common mathematical structure. Removing additive biases turns a Diffusion Transformer into an exact 1-homogeneous pseudo-linear operator $f_\theta(x_t, t) = W_{x_0;\theta}(x_t, t)x_t = (\nabla_{x_t} f_\theta)x_t$ on any manifold $\mathcal{M} \subset \R^d$ (while standard off-the-shelf DiTs obey the exact same local Wiener Jacobian spectrum up to an affine mean offset $b_\theta$). Separating locally contractive Wiener shrinkage $W = (1-t)W_{x_0}$ from the non-contractive operators $W_{x_0} = \frac{1}{1-t}W$ and $W_v = \frac{I_d - W_{x_0}}{t}$ clarifies why naive filter cascades collapse or diverge whereas affine relaxation steps $M_n = (1-\eta_n)I_d + \eta_n W_{x_0}$ telescope stepwise denoisers to $\sqrt{c_k(x_0)}$. Throughout, our closed-form spectra rely on a locally Gaussian, stationary basin approximation---on multimodal trajectories, variance drift, basis rotation, and Remark~\ref{rem:homog_symmetry}'s rank-1 radial term add finite corrections (Appendix, Sections~\ref{sec:supp_prop1} and~\ref{sec:supp_prop3})---while dense-Jacobian checks live on $d = 64$ synthetic benchmarks (complemented by matrix-free probes at ImageNet-256 and CIFAR-10 scale), and Section~\ref{sec:literature} is offered as an interpretive lens rather than a proof of sole causal mechanism. Within this scope, across reverse time and fixed-clock looped depth alike, iterative diffusion samplers can be viewed through two coupled spectral tasks: locking the eigenbasis $U(x_t)$ from global training-corpus harmonics onto $T_{x_0}\mathcal{M}$, and lifting mode gains from $L_2$ shrinkage $c_k$ to manifold transport $\sqrt{c_k}$.

\clearpage
{\small\setlength{\parskip}{2pt plus 1pt}%
\let\oldbib\thebibliography
\renewcommand\thebibliography[1]{\oldbib{#1}\setlength{\itemsep}{1pt}}%
\bibliographystyle{unsrt}
\bibliography{references}}

\begin{thebibliography}{10}

\bibitem{song2021}
Y.~Song, J.~Sohl-Dickstein, D.~P. Kingma, A.~Kumar, S.~Ermon, and B.~Poole.
\newblock Score-based generative modeling through stochastic differential
  equations.
\newblock In {\em International Conference on Learning Representations (ICLR)},
  2021.

\bibitem{peebles2023}
W.~Peebles and S.~Xie.
\newblock Scalable diffusion models with transformers.
\newblock In {\em Proceedings of the IEEE/CVF International Conference on
  Computer Vision (ICCV)}, pages 4195--4205, 2023.

\bibitem{lipman2023}
Y.~Lipman, R.~T.~Q. Chen, H.~Ben-Hamu, M.~Nickel, and M.~Le.
\newblock Flow matching for generative modeling.
\newblock In {\em International Conference on Learning Representations (ICLR)},
  2023.

\bibitem{liu2023}
X.~Liu, C.~Gong, and Q.~Liu.
\newblock Flow straight and fast: Learning to generate and transfer data with
  rectified flow.
\newblock In {\em International Conference on Learning Representations (ICLR)},
  2023.

\bibitem{chng2026}
Y.~X. Chng, T.~Chen, W.~Tong, H.~Diao, Z.~Cai, L.~Yang, Z.~Liu, L.~Lu, D.~Lin,
  and G.~Huang.
\newblock Looped diffusion transformer.
\newblock {\em arXiv preprint arXiv:2609.40305}, September 2026.

\bibitem{ahn2026}
D.~Ahn, R.~Wang, A.~A. Efros, T.~Park, and Y.~Belhe.
\newblock Correction training for diffusion models.
\newblock {\em arXiv preprint arXiv:2610.14136}, October 2026.

\bibitem{lin2026}
S.~Lin, Y.~Peng, F.-Y. Wang, and H.~Fan.
\newblock Few-step generation via data-space iteration.
\newblock {\em arXiv preprint arXiv:2610.12102}, October 2026.

\bibitem{park2026}
W.~Park, J.~Kim, Y.~Du, S.~Chen, and B.~Han.
\newblock Are we overthinking one-step generation?
\newblock {\em arXiv preprint arXiv:2610.20331}, October 2026.

\bibitem{movahedi2026}
S.~Movahedi, V.~Milovanovi{\'c}, S.~L. Feigin, A.~Theus, T.~Hofmann, V.~Boeva,
  T.~K. Rusch, and A.~Orvieto.
\newblock Fixed-point reasoners: Stable and adaptive deep looped transformers.
\newblock In {\em Advances in Neural Information Processing Systems (NeurIPS)},
  2026.

\bibitem{li2026}
P.~Li, D.~Muhtar, D.~He, G.~Su, L.~Yin, and S.~Liu.
\newblock Scaling to tens of thousands of test-time iterations with loop-native
  attention residuals.
\newblock {\em arXiv preprint arXiv:2610.11570}, October 2026.

\bibitem{milanfar2013}
P.~Milanfar.
\newblock A tour of modern image filtering: New insights and methods, both
  practical and theoretical.
\newblock {\em IEEE Signal Processing Magazine}, 30(1):106--128, January 2013.

\bibitem{delbracio2023}
M.~Delbracio and P.~Milanfar.
\newblock Inversion by direct iteration: An alternative to denoising diffusion
  for image restoration.
\newblock {\em Transactions on Machine Learning Research (TMLR)}, 2023.

\bibitem{milanfar2025}
P.~Milanfar and M.~Delbracio.
\newblock Denoising: a powerful building block for imaging, inverse problems
  and machine learning.
\newblock {\em Philosophical Transactions of the Royal Society A},
  383(2299):20240326, 2025.

\bibitem{mohan2020}
S.~Mohan, Z.~Kadkhodaie, E.~P. Simoncelli, and C.~Fernandez-Granda.
\newblock Robust and interpretable blind image denoising via bias-free
  convolutional neural networks.
\newblock In {\em International Conference on Learning Representations (ICLR)},
  2020.

\bibitem{kadkhodaie2024}
Z.~Kadkhodaie, F.~Guth, E.~P. Simoncelli, and S.~Mallat.
\newblock Generalization in diffusion models arises from geometry-adaptive
  harmonic representations.
\newblock In {\em International Conference on Learning Representations (ICLR)},
  2024.

\bibitem{efron2011}
B.~Efron.
\newblock Tweedie's formula and selection bias.
\newblock {\em Journal of the American Statistical Association (JASA)},
  106(496):1602--1614, 2011.

\bibitem{miyasawa1961}
K.~Miyasawa.
\newblock An empirical {Bayes} estimator of the mean of a normal population.
\newblock {\em Bulletin of the International Statistical Institute},
  38(4):181--188, 1961.

\bibitem{raphan2011}
M.~Raphan and E.~P. Simoncelli.
\newblock Least squares estimation without priors or supervision.
\newblock {\em Neural Computation}, 23(2):374--420, 2011.

\bibitem{kadkhodaie2021}
Z.~Kadkhodaie and E.~P. Simoncelli.
\newblock Stochastic solutions for linear inverse problems using the prior
  implicit in a denoiser.
\newblock In {\em Advances in Neural Information Processing Systems (NeurIPS)},
  volume~34, pages 13242--13254, 2021.

\bibitem{pidstrigach2022}
J.~Pidstrigach.
\newblock Score-based generative models detect manifolds.
\newblock In {\em Advances in Neural Information Processing Systems (NeurIPS)},
  volume~35, pages 35852--35865, 2022.

\bibitem{stanczuk2024}
J.~P. Stanczuk, G.~Batzolis, T.~Deveney, and C.-B. Sch{\"o}nlieb.
\newblock Diffusion models encode the intrinsic dimension of data manifolds.
\newblock In {\em Proceedings of the International Conference on Machine
  Learning (ICML)}, pages 46412--46440, 2024.

\bibitem{karras2024}
T.~Karras, M.~Aittala, J.~Lehtinen, J.~Hellsten, T.~Aila, and S.~Laine.
\newblock Analyzing and improving the training dynamics of diffusion models.
\newblock In {\em Proceedings of the IEEE/CVF Conference on Computer Vision and
  Pattern Recognition (CVPR)}, pages 24174--24184, 2024.

\bibitem{bfl2024flux}
{Black Forest Labs}.
\newblock {FLUX}.
\newblock \url{https://github.com/black-forest-labs/flux}, August 2024.

\bibitem{esser2024sd3}
P.~Esser, S.~Kulal, A.~Blattmann, R.~Entezari, J.~M{\"u}ller, H.~Saini,
  Y.~Levi, D.~Lorenz, A.~Sauer, F.~Boesel, D.~Podell, T.~Dockhorn, Z.~English,
  K.~Lacey, A.~Goodwin, Y.~Marek, and R.~Rombach.
\newblock Scaling rectified flow transformers for high-resolution image
  synthesis.
\newblock In {\em Proceedings of the International Conference on Machine
  Learning (ICML)}, pages 12606--12633, 2024.

\bibitem{ho2022cfg}
J.~Ho and T.~Salimans.
\newblock Classifier-free diffusion guidance.
\newblock {\em arXiv preprint arXiv:2207.12598}, July 2022.

\bibitem{meng2021}
C.~Meng, Y.~Song, W.~Li, and S.~Ermon.
\newblock Estimating high order gradients of the data distribution by
  denoising.
\newblock In {\em Advances in Neural Information Processing Systems (NeurIPS)},
  volume~34, pages 25359--25369, 2021.

\bibitem{boys2024}
B.~Boys, M.~Girolami, J.~Pidstrigach, S.~Reich, A.~Mosca, and {\"O}.~D.
  Aky{\i}ld{\i}z.
\newblock Tweedie moment projected diffusions for inverse problems.
\newblock {\em Transactions on Machine Learning Research (TMLR)}, 2024.

\bibitem{biroli2024}
G.~Biroli, T.~Bonnaire, V.~De Bortoli, and M.~M{\'e}zard.
\newblock Dynamical regimes of diffusion models.
\newblock {\em Nature Communications}, 15:9957, 2024.

\bibitem{raya2023}
G.~Raya and L.~Ambrogioni.
\newblock Spontaneous symmetry breaking in generative diffusion models.
\newblock In {\em Advances in Neural Information Processing Systems (NeurIPS)},
  volume~36, pages 66377--66389, 2023.

\bibitem{guth2022}
F.~Guth, S.~Coste, V.~De Bortoli, and S.~Mallat.
\newblock Wavelet score-based generative modeling.
\newblock In {\em Advances in Neural Information Processing Systems (NeurIPS)},
  volume~35, pages 478--491, 2022.

\bibitem{salimans2022}
T.~Salimans and J.~Ho.
\newblock Progressive distillation for fast sampling of diffusion models.
\newblock In {\em International Conference on Learning Representations (ICLR)},
  2022.

\bibitem{ma2024sit}
N.~Ma, M.~Goldstein, M.~S. Albergo, N.~M. Boffi, E.~Vanden-Eijnden, and S.~Xie.
\newblock {SiT}: Exploring flow and diffusion-based generative models with
  scalable interpolant transformers.
\newblock In {\em Proceedings of the European Conference on Computer Vision
  (ECCV)}, pages 23--40, 2024.

\bibitem{pierret2025}
{\'E}.~Pierret and B.~Galerne.
\newblock Diffusion models for {Gaussian} distributions: Exact solutions and
  {Wasserstein} errors.
\newblock In {\em Proceedings of the International Conference on Machine
  Learning (ICML)}, pages 49355--49381, 2025.

\bibitem{wang2024gaussian}
B.~Wang and J.~J. Vastola.
\newblock The unreasonable effectiveness of {Gaussian} score approximation for
  diffusion models and its applications.
\newblock {\em Transactions on Machine Learning Research (TMLR)}, 2024.

\bibitem{rissanen2023}
S.~Rissanen, M.~Heinonen, and A.~Solin.
\newblock Generative modelling with inverse heat dissipation.
\newblock In {\em International Conference on Learning Representations (ICLR)},
  2023.

\bibitem{dieleman2024}
S.~Dieleman.
\newblock Diffusion is spectral autoregression.
\newblock Blog post,
  \url{https://sander.ai/2024/09/02/spectral-autoregression.html}, September
  2024.

\bibitem{karras2022edm}
T.~Karras, M.~Aittala, T.~Aila, and S.~Laine.
\newblock Elucidating the design space of diffusion-based generative models.
\newblock In {\em Advances in Neural Information Processing Systems (NeurIPS)},
  volume~35, pages 26565--26577, 2022.

\bibitem{xu2023restart}
Y.~Xu, M.~Deng, X.~Cheng, Y.~Tian, Z.~Liu, and T.~Jaakkola.
\newblock Restart sampling for improving generative processes.
\newblock In {\em Advances in Neural Information Processing Systems (NeurIPS)},
  volume~36, pages 76806--76838, 2023.

\bibitem{rombach2022ldm}
R.~Rombach, A.~Blattmann, D.~Lorenz, P.~Esser, and B.~Ommer.
\newblock High-resolution image synthesis with latent diffusion models.
\newblock In {\em Proceedings of the IEEE/CVF Conference on Computer Vision and
  Pattern Recognition (CVPR)}, pages 10684--10695, 2022.

\bibitem{ma2024deepcache}
X.~Ma, G.~Fang, and X.~Wang.
\newblock {DeepCache}: Accelerating diffusion models for free.
\newblock In {\em Proceedings of the IEEE/CVF Conference on Computer Vision and
  Pattern Recognition (CVPR)}, pages 15762--15772, 2024.

\bibitem{selvaraju2024fora}
P.~Selvaraju, T.~Ding, T.~Chen, I.~Zharkov, and L.~Liang.
\newblock {FORA}: Fast-forward caching in diffusion transformer acceleration.
\newblock {\em arXiv preprint arXiv:2407.01425}, July 2024.

\bibitem{liu2025teacache}
F.~Liu, S.~Zhang, X.~Wang, Y.~Wei, H.~Qiu, Y.~Zhao, Y.~Zhang, Q.~Ye, and
  F.~Wan.
\newblock Timestep embedding tells: It's time to cache for video diffusion
  model.
\newblock In {\em Proceedings of the IEEE/CVF Conference on Computer Vision and
  Pattern Recognition (CVPR)}, pages 7353--7363, 2025.

\bibitem{kynkaanniemi2024}
T.~Kynk{\"a}{\"a}nniemi, M.~Aittala, T.~Karras, S.~Laine, T.~Aila, and
  J.~Lehtinen.
\newblock Applying guidance in a limited interval improves sample and
  distribution quality in diffusion models.
\newblock In {\em Advances in Neural Information Processing Systems (NeurIPS)},
  volume~37, pages 122458--122483, 2024.

\bibitem{lu2022dpmsolver}
C.~Lu, Y.~Zhou, F.~Bao, J.~Chen, C.~Li, and J.~Zhu.
\newblock {DPM-Solver}: A fast {ODE} solver for diffusion probabilistic model
  sampling in around 10 steps.
\newblock In {\em Advances in Neural Information Processing Systems (NeurIPS)},
  volume~35, pages 5775--5787, 2022.

\bibitem{zhao2023unipc}
W.~Zhao, L.~Bai, Y.~Rao, J.~Zhou, and J.~Lu.
\newblock {UniPC}: A unified predictor-corrector framework for fast sampling of
  diffusion models.
\newblock In {\em Advances in Neural Information Processing Systems (NeurIPS)},
  volume~36, pages 49842--49869, 2023.

\bibitem{song2023}
Y.~Song, P.~Dhariwal, M.~Chen, and I.~Sutskever.
\newblock Consistency models.
\newblock In {\em Proceedings of the International Conference on Machine
  Learning (ICML)}, pages 32211--32252, 2023.

\bibitem{boffi2024}
N.~M. Boffi, M.~S. Albergo, and E.~Vanden-Eijnden.
\newblock Flow map matching with stochastic interpolants: A mathematical
  framework for consistency models.
\newblock {\em Transactions on Machine Learning Research (TMLR)}, 2025.

\bibitem{yin2024}
T.~Yin, M.~Gharbi, R.~Zhang, E.~Shechtman, F.~Durand, W.~T. Freeman, and
  T.~Park.
\newblock One-step diffusion with distribution matching distillation.
\newblock In {\em Proceedings of the IEEE/CVF Conference on Computer Vision and
  Pattern Recognition (CVPR)}, pages 6613--6623, 2024.

\bibitem{frans2025shortcut}
K.~Frans, D.~Hafner, S.~Levine, and P.~Abbeel.
\newblock One step diffusion via shortcut models.
\newblock In {\em International Conference on Learning Representations (ICLR)},
  2025.

\bibitem{geng2025meanflow}
Z.~Geng, M.~Deng, X.~Bai, J.~Z. Kolter, and K.~He.
\newblock Mean flows for one-step generative modeling.
\newblock In {\em Advances in Neural Information Processing Systems (NeurIPS)},
  volume~38, 2025.

\bibitem{zhai2026xsa}
S.~Zhai.
\newblock Exclusive self attention.
\newblock {\em arXiv preprint arXiv:2603.09078}, March 2026.

\bibitem{dong2021}
Y.~Dong, J.-B. Cordonnier, and A.~Loukas.
\newblock Attention is not all you need: Pure attention loses rank doubly
  exponentially with depth.
\newblock In {\em Proceedings of the International Conference on Machine
  Learning (ICML)}, pages 2793--2803, 2021.

\bibitem{blau2018}
Y.~Blau and T.~Michaeli.
\newblock The perception-distortion tradeoff.
\newblock In {\em Proceedings of the IEEE/CVF Conference on Computer Vision and
  Pattern Recognition (CVPR)}, pages 6228--6237, 2018.

\bibitem{bao2023uvit}
F.~Bao, S.~Nie, K.~Xue, Y.~Cao, C.~Li, H.~Su, and J.~Zhu.
\newblock All are worth words: A {ViT} backbone for diffusion models.
\newblock In {\em Proceedings of the IEEE/CVF Conference on Computer Vision and
  Pattern Recognition (CVPR)}, pages 22669--22679, 2023.

\end{thebibliography}

\clearpage
\appendix
\setcounter{section}{-1}
\setcounter{equation}{0}
\setcounter{figure}{0}
\setcounter{table}{0}
\setcounter{proposition}{0}
\renewcommand{\thesection}{S\arabic{section}}
\renewcommand{\theequation}{S\arabic{equation}}
\renewcommand{\thefigure}{S\arabic{figure}}
\renewcommand{\thetable}{S\arabic{table}}
\renewcommand{\theproposition}{S\arabic{proposition}}
\renewcommand{\theHsection}{S\arabic{section}}
\renewcommand{\theHequation}{S\arabic{equation}}
\renewcommand{\theHfigure}{S\arabic{figure}}
\renewcommand{\theHtable}{S\arabic{table}}
\renewcommand{\theHproposition}{S\arabic{proposition}}

\begin{center}
  {\LARGE\bfseries Appendix}
\end{center}
\vspace{0.5em}
\noindent
This appendix provides (i) an extended symbol glossary (Section~\ref{sec:supp_notation}), (ii) complete proofs of Propositions~\ref{prop:pseudolinear}--\ref{prop:log_variance} from the main primer alongside additional spectral visualizations (Sections~\ref{sec:supp_prop1}--\ref{sec:supp_prop3}), (iii) formal stability analysis for damped looped transformers (Proposition~\ref{prop:supp_looped_stability}) and quantitative one-step / few-step comparisons (Section~\ref{sec:supp_prop4}), and (iv) complete experimental protocols, the Standard vs.\ Bias-Free DiT ablation verifying Remark~\ref{rem:standard_dit}, full-rank Gaussian diagnostics, and the ImageNet-256 and CIFAR-10 ablations (Section~\ref{sec:supp_experiments}). 

\section{Extended Notation Reference}
\label{sec:supp_notation}

Table~\ref{tab:supp_notation} lists secondary and proof-level symbols omitted from Table~\ref{tab:notation} of the main primer to keep the main notation table concise.

\begin{table}[!htbp]
  \centering
  \caption{Extended notation used in the supplementary derivations and architectural ablations.}
  \label{tab:supp_notation}
  \small
  \begin{tabularx}{\textwidth}{@{}l >{\raggedright\arraybackslash}X@{}}
    \toprule
    \textbf{Symbol} & \textbf{Meaning} \\
    \midrule
    $K, D, \widetilde{W} = D^{-1/2}KD^{-1/2}$ & Classical PSD affinity kernel $K$, degree diagonal $D = \diag(K\mathbf{1}_d)$, and symmetric similarity form $\widetilde{W}$ of $W = D^{-1}K$ \\
    $\mathcal{E}_0(x_t, t), \mathcal{E}(x_t, t)$ & Ideal denoiser scalar potential $\mathcal{E}_0$ ($\hat{x}_0 = \nabla_{x_t}\mathcal{E}_0$) and log-marginal energy $\mathcal{E} = -\log p_t(x_t)$ \\
    $W_{\text{gate}}(x_t, t)$ & Explicit $L$-layer linear operator obtained by freezing all 0-homogeneous attention and MLP gates at $(x_t, t)$ \\
    $b_\theta(x_t, t)$ & Local affine offset $f_\theta(x_t, t) - (\nabla_{x_t} f_\theta(x_t, t))x_t$ for standard DiTs with additive shifts or normalized value branches \\
    $\pi_m(x_t, t), \mu_{0,m}(x_t), W_{\text{within}}, \Sigma_{\text{chord}}$ & Basin-$m$ posterior responsibility, within-basin posterior mean, within-basin average Jacobian $\sum_m \pi_m W_{x_0,m}$, and between-basin secant-chord covariance in a $B$-basin mixture \\
    $\Omega(t) = U(t)^\top \dot{U}(t)$, $\delta_{kj}(t)$ & Skew-symmetric basis connection matrix along a curved trajectory and pairwise eigenvalue gap $|\lambda_k^{(x_0)}(t) - \lambda_j^{(x_0)}(t)|$ \\
    $\Delta_k^{\text{drift}}(t)$ & Non-stationary variance drift term $\frac{(1-t)^2 \dot{c}_k(t)}{2\sigma_k^2(t)}$ entering $\frac{d}{dt}\ln\sigma_k(t)$ \\
    $\rho, Z_n, s_n, e_n, \gamma_n$ & InfiLoop decay $\rho \in (0, 1]$, running normalizer $Z_n$, 0-homogeneous score $s_n$, weight $e_n = \exp(s_n)$, and step weight $\gamma_n = e_n / (\rho Z_{n-1} + e_n)$ \\
    \bottomrule
  \end{tabularx}
\end{table}

\section{Proof of Proposition~\ref{prop:pseudolinear} (Exact Pseudo-Linearity and Jacobian Identity)}
\label{sec:supp_prop1}

\textbf{Part 1: Block-by-Block 1-Homogeneity Induction.} Let $x_t \in \R^d$ be reshaped into $N_p$ spatial patch tokens, and let $X^{(0)} = E x_t \in \R^{N_p \times d_m}$ be the bias-free linear patch embedding, which satisfies $X^{(0)}(\kappa x_t) = \kappa X^{(0)}(x_t)$ for all $\kappa > 0$. Assume by induction that the input $X^{(\ell-1)} \in \R^{N_p \times d_m}$ to DiT block $\ell \in \{1, \dots, L\}$ is positively 1-homogeneous in $x_t$, i.e., $X^{(\ell-1)}(\kappa x_t, t) = \kappa X^{(\ell-1)}(x_t, t)$ for all $\kappa > 0$ (with non-constant token rows $P\mathbf{x}_i^{(\ell-1)} \neq 0$).

For each token $i \in \{1, \dots, N_p\}$, centered bias-free LayerNorm (with zero epsilon) is defined by
\begin{equation}
  \operatorname{LN}(\mathbf{x}_i) = \gamma_{\text{LN}} \odot \frac{P \mathbf{x}_i}{\frac{1}{\sqrt{d_m}}\|P \mathbf{x}_i\|_2}, \qquad P = I_{d_m} - \frac{1}{d_m}\mathbf{1}_{d_m}\mathbf{1}_{d_m}^\top.
  \label{eq:supp_ln}
\end{equation}
For any scalar $\kappa > 0$, substituting $\mathbf{x}_i \mapsto \kappa \mathbf{x}_i$ gives $\operatorname{LN}(\kappa \mathbf{x}_i) = \gamma_{\text{LN}} \odot \frac{\kappa P \mathbf{x}_i}{\kappa \frac{1}{\sqrt{d_m}}\|P \mathbf{x}_i\|_2} = \operatorname{LN}(\mathbf{x}_i)$. Thus $\operatorname{LN}(\cdot)$ (and likewise bias-free global $\operatorname{RMSNorm}$) is strictly \textit{0-homogeneous}. Under multiplicative \texttt{adaLN-Zero} conditioning at clock $t$ (with time-dependent scale vectors $s_{\text{attn}}^{(\ell)}(t),\allowbreak s_V^{(\ell)}(t),\allowbreak g_{\text{attn}}^{(\ell)}(t),\allowbreak s_{\text{mlp}}^{(\ell)}(t),\allowbreak g_{\text{mlp}}^{(\ell)}(t)$ and zero additive shift biases), the block computes:
\begin{itemize}[leftmargin=1.5em,itemsep=2pt,topsep=2pt]
  \item \emph{Queries and Keys (0-homogeneous):} $Q_h^{(\ell)}(x_t, t) = \widetilde{X}^{(\ell-1)}(x_t, t) W_{Q,h}^{(\ell)}$, $K_h^{(\ell)}(x_t, t) = \widetilde{X}^{(\ell-1)}(x_t, t) W_{K,h}^{(\ell)}$, where $\widetilde{X}^{(\ell-1)} = \operatorname{LN}(X^{(\ell-1)}) \odot s_{\text{attn}}^{(\ell)}(t)$ is 0-homogeneous in $x_t$ (and 2D RoPE applies a linear orthogonal rotation to $Q_h^{(\ell)}, K_h^{(\ell)}$ preserving 0-homogeneity). Consequently, the row-stochastic attention matrix
  \begin{equation}
    A_h^{(\ell)}(x_t, t) = \operatorname{softmax}\!\left(\frac{Q_h^{(\ell)}(x_t, t) K_h^{(\ell)}(x_t, t)^\top}{\sqrt{d_h}}\right)
    \label{eq:supp_attn_homog}
  \end{equation}
  satisfies $A_h^{(\ell)}(\kappa x_t, t) = A_h^{(\ell)}(x_t, t)$ for all $\kappa > 0$.
  \item \emph{Values and Residual Stream (1-homogeneous):} Because the value path $V_h^{(\ell)}(x_t, t) = \big(X^{(\ell-1)}(x_t, t) \odot s_V^{(\ell)}(t)\big) W_{V,h}^{(\ell)}$ is strictly linear in $X^{(\ell-1)}$, the post-attention state
  \begin{equation}
    \widehat{X}^{(\ell)}(x_t, t) = X^{(\ell-1)}(x_t, t) + g_{\text{attn}}^{(\ell)}(t) \odot \sum_{h=1}^H A_h^{(\ell)}(x_t, t) V_h^{(\ell)}(x_t, t) W_{O,h}^{(\ell)}
    \label{eq:supp_post_attn}
  \end{equation}
  satisfies $\widehat{X}^{(\ell)}(\kappa x_t, t) = \kappa \widehat{X}^{(\ell)}(x_t, t)$.
  \item \emph{Bias-Free Gated or 1-Homogeneous MLP (1-homogeneous):} Applying a pointwise gate (Gaussian CDF $\Phi(\cdot)$ or GeGLU $\operatorname{GELU}(\cdot)$) to the 0-homogeneous normalized branch $\big(\operatorname{Norm}(\widehat{X}^{(\ell)}) \odot s_{\text{mlp}}^{(\ell)}(t)\big) W_g^{(\ell)}$ while keeping the linear value branch $(\widehat{X}^{(\ell)} \odot s_{\text{mlp}}^{(\ell)}(t)) W_{\text{up}}^{(\ell)}$ strictly 1-homogeneous yields a 0-homogeneous diagonal activation gate $G_{\text{mlp}}^{(\ell)}(x_t, t)$ in $x_t$ (followed by $W_{\text{down}}^{(\ell)}$ and multiplicative output gate $g_{\text{mlp}}^{(\ell)}(t)$), so $X^{(\ell)} = \widehat{X}^{(\ell)} + g_{\text{mlp}}^{(\ell)}(t) \odot \text{MLP}(\widehat{X}^{(\ell)})$ satisfies $X^{(\ell)}(\kappa x_t, t) = \kappa X^{(\ell)}(x_t, t)$. Replacing the gated MLP with a positively 1-homogeneous pointwise activation such as $\operatorname{LeakyReLU}(\cdot)$ (used in Tables~\ref{tab:imagenet1k_sit_b2} and~\ref{tab:supp_cifar10_edm}) preserves 1-homogeneity identically away from its zero-preactivation hyperplanes.
\end{itemize}
By induction across $\ell = 1, \dots, L$ and the bias-free linear unpatchify projection $P_{\text{out}}$, the output satisfies $f_\theta(\kappa x_t, t) = \kappa f_\theta(x_t, t)$ for all $\kappa > 0$.

\textbf{Part 2: Euler's Theorem and Relation Between $W_{\text{gate}}$ and $\nabla_{x_t} f_\theta$.} Differentiating $f_\theta(\kappa x_t, t) = \kappa f_\theta(x_t, t)$ with respect to $\kappa$ at $\kappa = 1$ on any differentiable region gives
\begin{equation}
  \left.\frac{d}{d\kappa} f_\theta(\kappa x_t, t)\right|_{\kappa=1} = \big(\nabla_{x_t} f_\theta(x_t, t)\big)\, x_t = f_\theta(x_t, t),
  \label{eq:supp_euler}
\end{equation}
establishing $f_\theta(x_t, t) = W_{x_0;\theta}(x_t, t)x_t$ with $W_{x_0;\theta}(x_t, t) = \nabla_{x_t} f_\theta(x_t, t)$. Differentiating $f_\theta(\kappa x_t, t) = \kappa f_\theta(x_t, t)$ with respect to $x_t$ gives $\kappa \nabla_{x_t} f_\theta(\kappa x_t, t) = \kappa \nabla_{x_t} f_\theta(x_t, t)$, so $W_{x_0;\theta}(\kappa x_t, t) = W_{x_0;\theta}(x_t, t)$ (0-homogeneity).

Let $W_{\text{gate}}(x_t, t) = P_{\text{out}} B^{(L)}(x_t, t) \cdots B^{(1)}(x_t, t) E$ denote the explicit matrix product obtained by freezing all 0-homogeneous gates $\{A_h^{(\ell)}(x_t, t), G_{\text{mlp}}^{(\ell)}(x_t, t)\}_{\ell=1}^L$ at $(x_t, t)$, so $f_\theta(x_t, t) = W_{\text{gate}}(x_t, t)x_t$ holds identically. Because $W_{\text{gate}}(\kappa x_t, t) = W_{\text{gate}}(x_t, t)$ is 0-homogeneous, its directional derivative along $x_t$ vanishes identically:
\begin{equation}
  \sum_{j=1}^d x_{t,j}\frac{\partial W_{\text{gate}}(x_t, t)}{\partial x_{t,j}} = \left.\frac{d}{d\kappa} W_{\text{gate}}(\kappa x_t, t)\right|_{\kappa=1} = 0.
  \label{eq:supp_radial_zero}
\end{equation}
By the product rule, the $(i, j)$ entry of the Jacobian is
\[
  [\nabla_{x_t} f_\theta(x_t, t)]_{ij} = [W_{\text{gate}}(x_t, t)]_{ij} + \sum_{k=1}^d \frac{\partial [W_{\text{gate}}(x_t, t)]_{ik}}{\partial x_{t,j}}\,x_{t,k}.
\]
Post-multiplying by $x_{t,j}$ and summing over $j$ annihilates the second term via \eqref{eq:supp_radial_zero} (since each $(i, k)$ entry satisfies $\sum_{j=1}^d x_{t,j}\,\allowbreak\frac{\partial [W_{\text{gate}}]_{ik}}{\partial x_{t,j}} = 0$), proving $\big(\nabla_{x_t} f_\theta(x_t, t)\big)x_t = W_{\text{gate}}(x_t, t)x_t$. Note that on a multimodal manifold, the gate-derivative term $G_{\text{deriv}, ij} := \sum_k \frac{\partial [W_{\text{gate}}]_{ik}}{\partial x_{t,j}} x_{t,k}$ captures basin-responsibility switching (related to the secant-chord term $\frac{1-t}{t^2}\Sigma_{\text{chord}}$ in Section~\ref{sec:supp_prop2}); because \eqref{eq:supp_radial_zero} forces $G_{\text{deriv}} x_t = 0$, it can supply only the \emph{sphere-tangential} component (orthogonal to $x_t$, i.e., $\Sigma_{\text{chord}}(I_d - \hat{x}_t\hat{x}_t^\top)$) of $\Sigma_{\text{chord}}$ (cf.\ Remark~\ref{rem:homog_symmetry}). Moreover, $W_{\text{gate}}(x_t, t)$ and $\nabla_{x_t} f_\theta(x_t, t)$ coincide entrywise only where the full \emph{spatial} gradient $\nabla_{x_t} W_{\text{gate}}$ vanishes (including off-manifold directions), which is strictly stronger than temporal gate stability along a trajectory $\dot{x}_t$ (Figure~\ref{fig:manifold_rotation_rank}, right). Directly measuring this gap on Benchmark~B ($64$ held-out samples) confirms the distinction: $\|W_{\text{gate}} - \nabla_{x_t} f_\theta\|_F / \|\nabla_{x_t} f_\theta\|_F$ peaks at $41.4\%$ at $t = 0.50$ (during multimodal basin switching, $29.3\%$ at $t = 0.70$, $27.8\%$ at $t = 0.25$) and still sits at $19.3\%$ at $t = 0.10$ even though temporal attention-gate cosine reaches $99.7\%$---so $W_{\text{gate}}$ and $\nabla_{x_t} f_\theta$ remain distinct spatially even inside a single basin (consistent with non-zero gate sensitivity along off-manifold perturbations). Meanwhile, the relative Jacobian asymmetry $\|(W_{x_0;\theta} - W_{x_0;\theta}^\top)/2\|_F / \|W_{x_0;\theta}\|_F$ is $11.3\%$ at $t = 0.10$ and $15.7\%$ at $t = 0.50$ (reflecting both finite-sample error and the rank-1 radial trade-off of Remark~\ref{rem:homog_symmetry}). \hfill $\square$

\section{Proof of Proposition~\ref{prop:wiener_spectrum} (Tweedie Covariance, Wiener Spectrum, and Multimodal Secant Chords)}
\label{sec:supp_prop2}

\textbf{Step 1: Non-Gaussian Derivation of Tweedie's Second-Order Identity.} Under $x_t = (1-t)x_0 + t\varepsilon$ with $\varepsilon \sim \mathcal{N}(0, I_d)$ independent of $x_0 \sim p_{\text{data}}$ (an arbitrary distribution on $\mathcal{M} \subset \R^d$ with $\E[\|x_0\|_2^2] < \infty$), the forward transition density for $t \in (0, 1]$ is
\begin{equation}
  \begin{aligned}
    p(x_t \mid x_0) &= (2\pi t^2)^{-d/2}\exp\!\left(-\frac{\|x_t - (1-t)x_0\|_2^2}{2t^2}\right), \\
    \nabla_{x_t} p(x_t \mid x_0) &= p(x_t \mid x_0)\,\frac{(1-t)x_0 - x_t}{t^2}.
  \end{aligned}
  \label{eq:supp_forward_kernel}
\end{equation}
Let $p_t(x_t) = \int p(x_t \mid x_0)\,dp_{\text{data}}(x_0)$ be the marginal density. Differentiating the Bayes MMSE mean $\hat{x}_0(x_t, t) = \E[x_0 \mid x_t] = \frac{1}{p_t(x_t)}\int x_0 p(x_t \mid x_0)\,dp_{\text{data}}(x_0)$ via the quotient rule and substituting \eqref{eq:supp_forward_kernel} yields
\begin{align}
  W_{x_0}(x_t, t) := \nabla_{x_t}\E[x_0 \mid x_t]
  &= \frac{1}{p_t(x_t)}\int x_0 \big(\nabla_{x_t} p(x_t \mid x_0)\big)^\top dp_{\text{data}}(x_0) \nonumber \\
  &\quad - \E[x_0 \mid x_t]\,\frac{\big(\nabla_{x_t} p_t(x_t)\big)^\top}{p_t(x_t)} \nonumber \\
  &= \E\!\left[x_0 \left(\frac{(1-t)x_0 - x_t}{t^2}\right)^{\!\top} \;\middle|\; x_t\right] \nonumber \\
  &\quad - \E[x_0 \mid x_t]\,\E\!\left[\left(\frac{(1-t)x_0 - x_t}{t^2}\right)^{\!\top} \;\middle|\; x_t\right] \nonumber \\
  &= \frac{1-t}{t^2}\big(\E[x_0 x_0^\top \mid x_t] - \E[x_0 \mid x_t]\E[x_0 \mid x_t]^\top\big) \nonumber \\
  &= \frac{1-t}{t^2}\Cov(x_0 \mid x_t) \succeq 0.
  \label{eq:supp_tweedie_proof}
\end{align}

\textbf{Step 2: Local Second-Order Approximation and Rank-Deficient Normal Modes.} Rescaling \eqref{eq:supp_forward_kernel} as $\frac{x_t}{1-t} = x_0 + r_{\text{eff}}(t)\varepsilon$ with $r_{\text{eff}}(t) = \frac{t}{1-t}$ shows that $p(x_0 \mid x_t) \propto p_{\text{data}}(x_0)\exp\!\big(-\frac{\|x_0 - x_t/(1-t)\|_2^2}{2r_{\text{eff}}(t)^2}\big)$ weights $\mathcal{M}$ inside an isotropic Gaussian window of radius $r_{\text{eff}}(t)$. Approximating the localized prior inside this aperture by a unimodal Gaussian $\mathcal{N}(\mu_0(x_t), \Sigma_0(x_t))$ with $\Sigma_0(x_t) = U(x_t)\diag(c_1(x_t),\allowbreak \dots, c_d(x_t))U(x_t)^\top$ ($c_k(x_t) \ge 0$, allowing exact zeros $c_k(x_t) = 0$ on off-manifold normal modes $N_{x_0}\mathcal{M}$), the joint covariance satisfies $\Cov(x_0, x_t) = (1-t)\Sigma_0(x_t)$ and $\Cov(x_t) = (1-t)^2\Sigma_0(x_t) + t^2 I_d$. By the Schur-complement covariance identity (valid for any $\Sigma_0(x_t) \succeq 0$ whenever $t > 0$),
\begin{align}
  \Cov(x_0 \mid x_t)
  &= \Sigma_0(x_t) - (1-t)^2 \Sigma_0(x_t)\Big((1-t)^2\Sigma_0(x_t) + t^2 I_d\Big)^{-1}\Sigma_0(x_t) \nonumber \\
  &= t^2 \Sigma_0(x_t)\Big((1-t)^2\Sigma_0(x_t) + t^2 I_d\Big)^{-1} \nonumber \\
  &= U(x_t)\diag\!\left(\frac{t^2 c_k(x_t)}{(1-t)^2 c_k(x_t) + t^2}\right)U(x_t)^\top.
  \label{eq:supp_schur_cov}
\end{align}
Multiplying \eqref{eq:supp_schur_cov} by $\frac{1-t}{t^2}$ cancels $t^2$ and yields
\begin{equation}
  \lambda_k^{(x_0)}(x_t, t) = \frac{(1-t)\,c_k(x_t)}{(1-t)^2 c_k(x_t) + t^2} = \frac{1}{1-t}\cdot\frac{1}{1 + \snr_k(x_t, t)^{-1}},
  \label{eq:supp_wiener_final}
\end{equation}
with $\lambda_k^{(x_0)}(x_t, t) = 0$ identically on any normal mode ($c_k(x_t) = 0$). Separating the Wiener shrinkage operator $W(x_t, t) := (1-t)W_{x_0}(x_t, t)$ gives eigenvalues $\lambda_k(W) = \frac{(1-t)^2 c_k(x_t)}{(1-t)^2 c_k(x_t) + t^2} \in [0, 1)$ for all $t \in (0, 1]$ under this unimodal local Gaussian prior, whereas $\lambda_k^{(x_0)} = \frac{1}{1-t}\lambda_k(W)$ exceeds $1$ whenever $t \in (0, 1)$ and $c_k(x_t) > \frac{t}{1-t}$, peaking at $\frac{\sqrt{c_k + 1} + 1}{2} > 1$ at $t_k^* = 1 - \frac{1}{\sqrt{c_k + 1}}$ (for $c_k > 0$ locally constant).

\begin{figure}[t]
  \centering
  \includegraphics[width=0.82\textwidth]{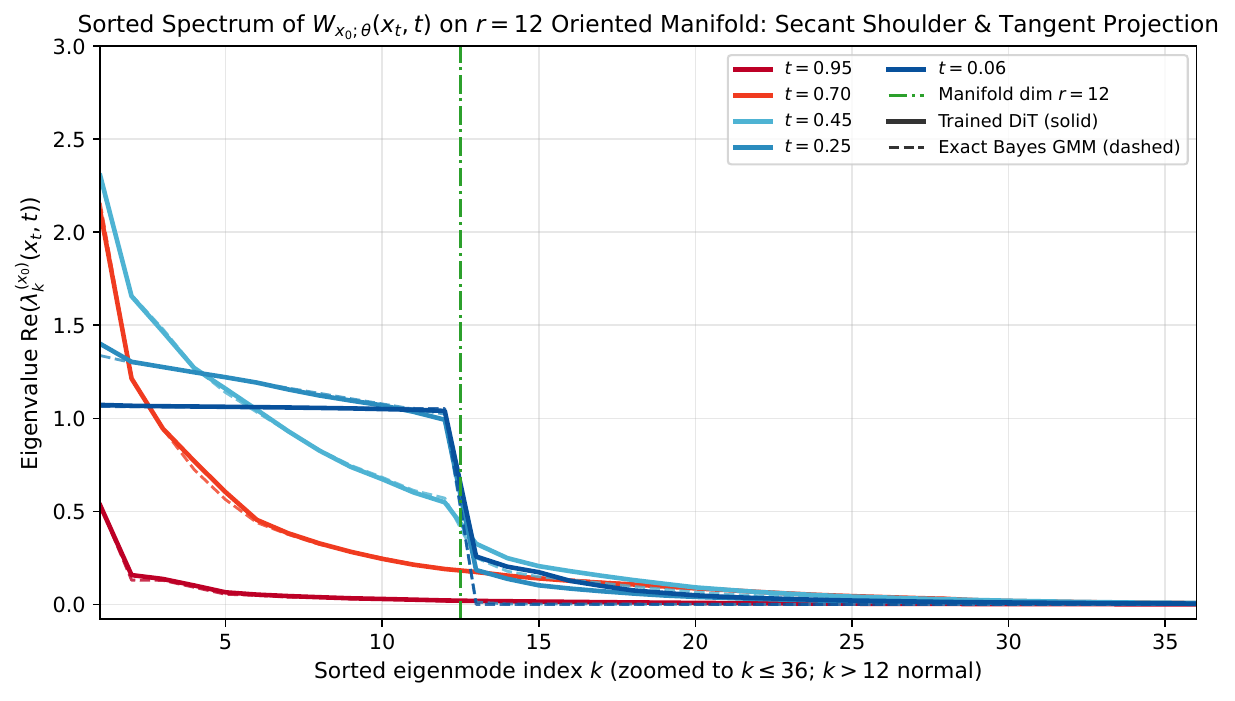}
  \caption{Sorted single-step eigenvalues of $W_{x_0;\theta}(x_t, t) = \nabla_{x_t} f_\theta(x_t, t)$ on the low-rank oriented manifold ($r = 12 \ll d = 64$, $B = 4$ basins) at clock snapshots $t \in \{0.95, 0.70, 0.45, 0.25, 0.06\}$ (linearly interpolated across the 25-point clock grid, exact at $t = 0.06$), overlaying trained DiT (solid) against exact closed-form Bayes GMM ground truth from Eq.~\eqref{eq:supp_multimodal_jacobian} (dashed). Coarse tangent modes activate early and peak above $1$; at intermediate clocks ($t = 0.70, 0.45$) cross-basin secant chords elevate modes beyond $k = 12$; as $t \to 0$, both exact Bayes and the trained DiT converge to the $r = 12$ tangent projection ($\lambda_{1..12} \to 1$, $\lambda_{>12} \to 0$).}
  \label{fig:supp_spectrum_snapshots}
\end{figure}

\textbf{Step 3: Multimodal Mixture Posterior and Secant-Chord Rank Inflation.} When the aperture $r_{\text{eff}}(t)$ straddles $B \ge 2$ manifold basins with mixture prior $\hat{p}_{\text{local}}(x_0) = \sum_{m=1}^B w_m \mathcal{N}(\mu_m, \Sigma_m)$, the posterior $p(x_0 \mid x_t) = \sum_{m=1}^B \pi_m(x_t, t)\,\mathcal{N}\big(x_0; \mu_{0,m}(x_t), \Cov_m(x_0 \mid x_t)\big)$ has responsibilities $\pi_m(x_t, t) \propto w_m \mathcal{N}\big(x_t; (1-t)\mu_m, (1-t)^2\Sigma_m + t^2 I_d\big)$, within-basin means $\mu_{0,m}(x_t) = \mu_m + (1-t)\Sigma_m((1-t)^2\Sigma_m + t^2 I_d)^{-1}(x_t - (1-t)\mu_m)$, and within-basin covariances $\Cov_m(x_0 \mid x_t) = t^2\Sigma_m((1-t)^2\Sigma_m + t^2 I_d)^{-1}$ (so $W_{x_0,m}(t) = \frac{1-t}{t^2}\Cov_m(x_0 \mid x_t)$ depends only on $t$). Applying the Law of Total Covariance to \eqref{eq:supp_tweedie_proof} gives the exact multimodal Jacobian decomposition
\begin{align}
  W_{x_0}(x_t, t)
  &= \underbrace{\sum_{m=1}^B \pi_m(x_t, t)\,W_{x_0,m}(t)}_{W_{\text{within}}(x_t, t)} \nonumber \\
  &\quad + \underbrace{\frac{1-t}{t^2}\sum_{m=1}^B \pi_m(x_t, t)\big(\mu_{0,m}(x_t) - \hat{x}_0(x_t, t)\big)\big(\mu_{0,m}(x_t) - \hat{x}_0(x_t, t)\big)^\top}_{\frac{1-t}{t^2}\Sigma_{\text{chord}}(x_t, t)},
  \label{eq:supp_multimodal_jacobian}
\end{align}
where $\hat{x}_0(x_t, t) = \sum_{m=1}^B \pi_m(x_t, t)\mu_{0,m}(x_t)$. Each $W_{x_0,m}$ has rank at most $r_m = \operatorname{rank}(\Sigma_m) \le r$, whereas the second sum spans up to $B - 1$ secant-chord directions across competing basins (even when $\mu_m = 0$, because distinct subspace projections produce distinct $\mu_{0,m}(x_t) = W_{x_0,m}x_t$). This inflates off-tangent spectral energy at intermediate clocks $t \approx 0.4$--$0.7$ before vanishing as $\pi_{m^*}(x_t, t) \to 1$ when $t \to 0$. Equation~\eqref{eq:supp_multimodal_jacobian} provides the exact closed-form Bayes ground truth for our $r = 12 \ll d = 64$ oriented-manifold benchmark, whose sorted eigenvalue snapshots across clocks are shown in Figure~\ref{fig:supp_spectrum_snapshots}. \hfill $\square$

\section{Discretization Error and Non-Stationary Analysis for Proposition~\ref{prop:log_variance}}
\label{sec:supp_prop3}

\begin{figure}[t]
  \centering
  \includegraphics[width=0.96\textwidth]{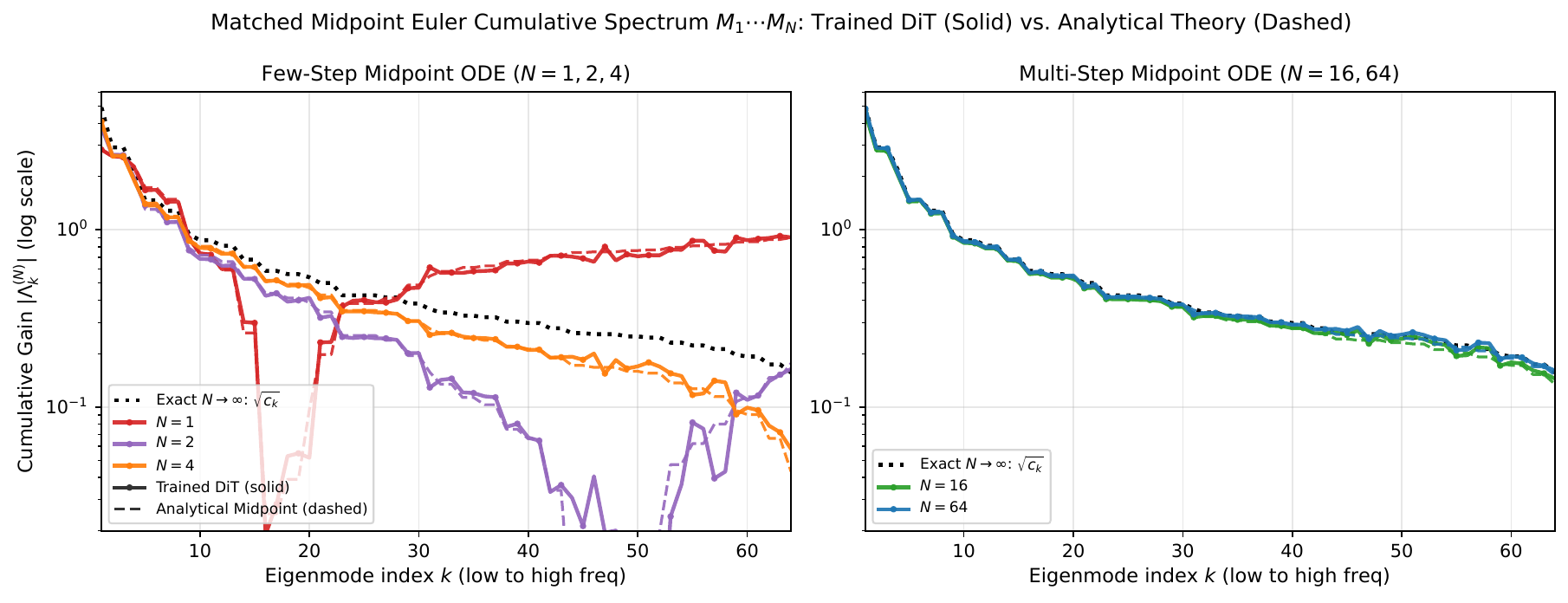}
  \caption{Superimposed Midpoint Euler cumulative $N$-step operator magnitudes $|\Lambda_k^{(N)}|$ on Benchmark~A comparing trained bias-free DiT full-Jacobian products $M_1 \cdots M_N$ (solid) directly against exact analytical Midpoint Euler (dashed) for few-step ($N = 1, 2, 4$, left) and multi-step ($N = 16, 64$, right) schedules. Plotting $|\Lambda_k^{(N)}|$ on a log scale highlights the finite-step zero-crossing notches at $N = 1, 2$; for larger $N$, the trained DiT overlays analytical theory closely and converges onto $\sqrt{c_k}$ (dotted black) across all $64$ modes.}
  \label{fig:supp_n_step_cumulative}
\end{figure}

\textbf{Forward-Euler Quadrature Error.} On an $N$-step reverse partition $1 = t_N > t_{N-1} > \dots > t_0 = 0$ with $\Delta t_n = t_n - t_{n-1} > 0$, when $U(x_t) \equiv U(x_0)$ and $c_k(x_t) \equiv c_k$ are locally constant, integrating $\frac{d}{dt}(x_{t,k}/\sigma_k(t)) = 0$ over $[t_{n-1}, t_n]$ yields $\mu_{n,k}^{\text{exact}} = \frac{\sigma_k(t_{n-1})}{\sigma_k(t_n)}$. Under first-order forward Euler $x_{t_{n-1}} = M_n(x_{t_n}, t_n)x_{t_n}$ with $M_n = I_d - \Delta t_n W_v = (1 - \frac{\Delta t_n}{t_n})I_d + \frac{\Delta t_n}{t_n}W_{x_0}$, Taylor-expanding $\sigma_k(t_{n-1}) = \sigma_k(t_n - \Delta t_n)$ using $\sigma_k'(t_n) = \sigma_k(t_n)\lambda_k^{(v)}(t_n)$ gives
\begin{equation}
  \mu_{n,k}^{\text{Euler}} = 1 - \Delta t_n \lambda_k^{(v)}(t_n) = \left(1 - \frac{\Delta t_n}{t_n}\right) + \frac{\Delta t_n}{t_n}\lambda_k^{(x_0)}(t_n) = \frac{\sigma_k(t_{n-1})}{\sigma_k(t_n)} + \mathcal{O}(\Delta t_n^2),
  \label{eq:supp_euler_error}
\end{equation}
so the cumulative product on a uniform grid satisfies $\Lambda_k^{(N)} = \prod_{n=1}^N \mu_{n,k}^{\text{Euler}} = \sqrt{c_k} + \mathcal{O}(N^{-1})$ for $c_k > 0$ (for $c_k = 0$, right-endpoint Euler gives $\Lambda_k^{(N)} = 0$ identically). In our numerical benchmarks (Figures~\ref{fig:contraction_vs_looped}, \ref{fig:n_step_convergence}, and~\ref{fig:supp_n_step_cumulative}), we use single-stage midpoint-evaluated Euler $M_n^{\text{mid}} = I_d - \Delta t_n W_v(x_{t_n}, t_{n-1/2})$ with $t_{n-1/2} = \frac{1}{2}(t_{n-1} + t_n)$: this avoids the degenerate $t_1 = 1$ step and cancels the $\frac{1}{2}\Delta t_n^2(\lambda_k^{(v)})'$ term, though the linear multiplier $1 - \Delta t_n \lambda_k^{(v)}(t_{n-1/2})$ retains a $-\frac{1}{2}\Delta t_n^2(\lambda_k^{(v)}(t_{n-1/2}))^2$ local error and $\mathcal{O}(N^{-1})$ global error (reaching $\mathcal{O}(\Delta t_n^3)$ local error requires exponential-midpoint, implicit-midpoint, or two-stage RK2 midpoint integration; note also that on the final uniform step $\eta_1 = \Delta t_1 / t_{1/2} = 2$, so $M_1^{\text{mid}} = 2W_{x_0} - I_d$ is not a convex combination and creates the zero-crossing notches at $N = 1, 2$ in Figure~\ref{fig:supp_n_step_cumulative}).

\textbf{Time-Varying Local Variance Drift $\dot{c}_k(x_t)$.} When $c_k(t) := c_k(x_t) \in C^1([0, 1])$ with $c_k(0) > 0$ varies smoothly along a fixed-basis zero-mean (or variational) trajectory in the unimodal regime $\lambda_k(W) < 1$, differentiating $\sigma_k^2(t) = (1-t)^2 c_k(t) + t^2$ gives
\begin{equation}
  \frac{d}{dt}\ln\sigma_k(t) = \frac{t - (1-t)c_k(t)}{(1-t)^2 c_k(t) + t^2} + \underbrace{\frac{(1-t)^2 \dot{c}_k(t)}{2\sigma_k^2(t)}}_{\Delta_k^{\text{drift}}(t)} = \lambda_k^{(v)}(x_t, t) + \Delta_k^{\text{drift}}(t).
  \label{eq:supp_drift_identity}
\end{equation}
Integrating $-\lambda_k^{(v)}(x_t, t) = -\frac{d}{dt}\ln\sigma_k(t) + \Delta_k^{\text{drift}}(t)$ from $t = 0$ ($\sigma_k(0) = \sqrt{c_k(x_0)}$) to $t = 1$ ($\sigma_k(1) = 1$) yields the exact drift-corrected cumulative gain
\begin{equation}
  \Lambda_k^{(\infty)} = \exp\!\left(-\int_0^1 \lambda_k^{(v)}(x_t, t)\,dt\right) = \sqrt{c_k(x_0)}\,\exp\!\left(\int_0^1 \frac{(1-t)^2 \dot{c}_k(t)}{2\big((1-t)^2 c_k(t) + t^2\big)}\,dt\right).
  \label{eq:supp_ode_drift}
\end{equation}
(For identically vanishing normal modes $c_k(t) \equiv 0$ near $t = 0$, one directly has $\Lambda_k^{(\infty)} = 0$). Equation~\eqref{eq:supp_ode_drift} explains why $\sqrt{c_k(x_0)}$ remains an accurate benchmark on curved manifolds: the drift kernel $\frac{(1-t)^2}{2\sigma_k^2(t)}$ vanishes as $(1-t)^2 \to 0$ near $t = 1$ (where coarse multimodal basin selection occurs), while $\dot{c}_k(t) \to 0$ once the trajectory enters the local tangent basin ($t \le 0.25$) where the kernel weight is concentrated.

\textbf{Co-Moving Basis Rotation Bound and Mode-Crossing Subspace Invariance.} Where the symmetric ideal Tweedie operator $W_{x_0}(t)$ satisfies $M_n(x_{t_n}, t_n) = U_n \Upsilon_n U_n^\top$ with $U_n = U(x_{t_n})$ and $\Upsilon_n = \diag(\mu_{n,1}, \dots, \mu_{n,d})$, the $N$-step operator product factors as
\begin{equation}
  M_1 M_2 \cdots M_N = U_1 \Big(\Upsilon_1 \big(U_1^\top U_2\big) \Upsilon_2 \big(U_2^\top U_3\big) \cdots \big(U_{N-1}^\top U_N\big) \Upsilon_N\Big) U_N^\top.
  \label{eq:supp_comoving_product}
\end{equation}
Where the pairwise eigengap $\delta_{kj}(t) = |\lambda_k^{(x_0)}(t) - \lambda_j^{(x_0)}(t)| \ge \delta > 0$ stays open (stated on $[0, 1 - \delta']$, or equivalently via distinct eigenvalues of $\Cov(x_0 \mid x_t)$ at $t = 1$ where the $1-t$ factor cancels in \eqref{eq:supp_connection_omega}), differentiating $W_{x_0}(t)u_k(t) = \lambda_k^{(x_0)}(t)u_k(t)$ defines the skew-symmetric connection matrix $\Omega(t) = U(t)^\top \dot{U}(t)$ ($\diag(\Omega(t)) = 0$) with off-diagonal entries
\begin{equation}
  (\Omega(t))_{jk} = u_j(t)^\top \dot{u}_k(t) = \frac{u_j(t)^\top \dot{W}_{x_0}(t)u_k(t)}{\lambda_k^{(x_0)}(t) - \lambda_j^{(x_0)}(t)} \qquad (j \neq k),
  \label{eq:supp_connection_omega}
\end{equation}
so $U_n^\top U_{n+1} = \exp(\Delta t_{n+1} \Omega_n + \mathcal{O}(\Delta t_{n+1}^2)) = I_d + \Delta t_{n+1} \Omega_n + \mathcal{O}(\Delta t_{n+1}^2)$ (since $t_{n+1} - t_n = \Delta t_{n+1}$). Note that whenever the basis rotates ($U_1 \neq U_N$), the composite matrix $M_{1:N} = M_1 \cdots M_N = U_1 C U_N^\top$ in \eqref{eq:supp_comoving_product} is no longer symmetric, so its covariance pushforward $M_{1:N} M_{1:N}^\top$ is governed by its singular values and left singular vectors $U_1 V_L$ (where $C = V_L S V_R^\top$; reducing to $U_1 \approx U(x_0)$ when the basis is stationary, and deviating by $\mathcal{O}(\Theta)$ otherwise) rather than eigenvalues. Because $\diag(\Omega_n) = 0$, the first-order rotation term vanishes on the diagonal of $C$, leaving an $\mathcal{O}(\Theta^2)$ error as $\Theta \to 0$ on the diagonal entries of $U_1^\top M_{1:N} U_N$ and on \emph{distinct} singular values, where $\Theta := \lim_{N\to\infty}\sum_{n=1}^{N-1} \Delta t_{n+1} \|\Omega_n\|_2 = \int_0^1 \|\Omega(t)\|_2\,dt$ is the total rotation angle---which stays $\mathcal{O}(1)$ as $\Delta t_n \to 0$ when rotating from global harmonics to local tangents (not $\mathcal{O}(\Delta t_n^2)$); off-diagonal entries, left singular vectors, and degenerate singular values can shift at $\mathcal{O}(\Theta)$.

If two Lipschitz modes $k, j$ reorder during the global-to-local transition so that $c_k(t_c) = c_j(t_c) > 0$ at a crossing clock $t_c \in [t_{n-1}, t_n]$ ($\delta_{kj}(t_c) \to 0$) while remaining separated from all other modes by $\delta_{\text{ext}} > 0$, the block Davis--Kahan theorem guarantees that the 2D subspace $\mathcal{V}_{kj}(t) = \operatorname{span}\{u_k(t), u_j(t)\}$ evolves smoothly even if individual eigenvectors rotate by an $\mathcal{O}(1)$ orthogonal matrix $O_{kj} \in \mathrm{O}(2)$ inside $\mathcal{V}_{kj}$. Writing $\bar{\mu}_n = \frac{1}{2}(\mu_{n,k} + \mu_{n,j})$ and $\Delta\mu_{n,kj} = \frac{1}{2}(\mu_{n,k} - \mu_{n,j}) = \mathcal{O}(\Delta t_n^2)$ near the crossing, the $2 \times 2$ multiplier block $\Upsilon_{n,\{k,j\}} = \bar{\mu}_n I_2 + \Delta\mu_{n,kj}\diag(1, -1)$ commutes with $O_{kj}$ to second order:
\begin{equation}
  \Upsilon_{n,\{k,j\}} O_{kj} = \bar{\mu}_n O_{kj} + \mathcal{O}(\Delta t_n^2) = O_{kj}\Upsilon_{n,\{k,j\}} + \mathcal{O}(\Delta t_n^2),
  \label{eq:supp_crossing_commute}
\end{equation}
so the single-step crossing commutator is $\mathcal{O}(\Delta t_n^2)$. In the full product, however, $O_{kj}$ remains sandwiched between $\prod_{m<n}\Upsilon_{m,\{k,j\}}$ and $\prod_{m>n}\Upsilon_{m,\{k,j\}}$: a pure signed-permutation swap at a transverse crossing merely relabels sorted indices to follow the continuous eigenbranches, whereas a genuine non-permutation rotation $O_{kj} \in \mathrm{O}(2)$ (e.g., at a flat degeneracy or across a narrow avoided crossing) introduces $\mathcal{O}(1)$ mixing between the two modes. \hfill $\square$

\section{Looped-Transformer Stability (Proposition~\ref{prop:supp_looped_stability}) and One-Step Spectral Comparisons}
\label{sec:supp_prop4}

\begin{proposition}[Spectral Stability and Attention-Residual Equivalence of Damped Looped Transformers]
\label{prop:supp_looped_stability}
Let $\mathcal{B}(z; x_t)$ be a weight-tied looped block at fixed conditioning input $x_t$, and let $W_{\mathcal{B}}(z; x_t) := \nabla_z \mathcal{B}(z; x_t)$ denote its Jacobian with respect to the iterated state $z$ (where differentiable).
\begin{enumerate}[leftmargin=1.5em,itemsep=2pt,topsep=2pt,label=(\alph*)]
  \item \textbf{Complex Unit-Disk Contraction (\emph{FPRM} \cite{movahedi2026}):} Under damped relaxation $x_t^{(n)} = (1-\eta_n)x_t^{(n-1)} + \eta_n \mathcal{B}(x_t^{(n-1)}; x_t)$ ($\eta_n > 0$), let $x^* = \mathcal{B}(x^*; x_t)$ be a fixed point where $\mathcal{B}(\cdot; x_t)$ is differentiable, and let $W_{\mathcal{B}} := W_{\mathcal{B}}(x^*; x_t)$ have eigenvalues $\lambda_k^{(\mathcal{B})} \in \mathbb{C}$ ($k = 1, \dots, d$). Linearizing around $x^*$ gives the first-order perturbation update $\delta x^{(n)} = M_n \delta x^{(n-1)} + o(\|\delta x^{(n-1)}\|)$ with $\delta x^{(n)} := x_t^{(n)} - x^*$ and $M_n = (1-\eta_n)I_d + \eta_n W_{\mathcal{B}}$. (When $x_t$ is re-injected as an additive anchor, $\mathcal{B}$ is pseudo-affine in $z$---jointly 1-homogeneous in $(z, x_t)$---and linearizes to an affine map at $x^*$, permitting $x^* \neq 0$; for a differentiable unanchored 1-homogeneous map, $\mathcal{B}(x^*) = x^* \neq 0$ forces $\lambda = 1$ as an eigenvalue, so strict contraction on all modes occurs only at $x^* = 0$.) Local spectral contraction $\rho_{\text{spec}}(M_n) = \max_k |\mu_{n,k}(\eta_n)| < 1$ holds (implying asymptotic decay of $\delta x^{(n)}$ for constant $\eta_n = \eta$) if and only if $\operatorname{Re}(\lambda_k^{(\mathcal{B})}) < 1$ and
  \begin{equation}
    0 < \eta_n < \min_{1 \le k \le d} \frac{2\big(1 - \operatorname{Re}(\lambda_k^{(\mathcal{B})})\big)}{\big|\lambda_k^{(\mathcal{B})} - 1\big|^2}.
    \label{eq:supp_fprm_eta_bound}
  \end{equation}
  \item \textbf{Self-Verifying Attention-Residual Reduction (\emph{InfiLoop} \cite{li2026}):} With base cases $\tilde{x}_t^{(0)} = x_t^{(0)}$ and $Z_0 = e_0$, the exponentially decayed depth-attention recurrence $x_t^{(n)} = \sum_{j=0}^n \frac{\rho^{n-j} e_j}{Z_n} \tilde{x}_t^{(j)}$ ($n \ge 1$) with $\tilde{x}_t^{(n)} = \mathcal{B}(x_t^{(n-1)}; x_t) \neq 0$, zero-$\epsilon$ 0-homogeneous score $s_n = q^\top\operatorname{RMSNorm}(\tilde{x}_t^{(n)})$, $e_n = \exp(s_n)$ (in practice, InfiLoop clips $s_n$ to $[-8, 8]$ before exponentiating), decay $\rho \in (0, 1]$, and $Z_n = \rho Z_{n-1} + e_n$ reduces identically for any $\mathcal{B}$ to $x_t^{(n)} = (1 - \gamma_n)x_t^{(n-1)} + \gamma_n \tilde{x}_t^{(n)}$ with
  \begin{equation}
    \gamma_n = \frac{e_n}{\rho Z_{n-1} + e_n} \in (0, 1).
    \label{eq:supp_infiloop_gamma}
  \end{equation}
  When $\mathcal{B}(\cdot; x_t)$ is additionally unanchored and positively 1-homogeneous in $x_t^{(n-1)}$ (Proposition~\ref{prop:pseudolinear}, matching our unanchored InfiLoop variant on Benchmark~A), this further writes as $x_t^{(n)} = [(1 - \gamma_n)I_d + \gamma_n W_{\mathcal{B}}(x_t^{(n-1)}; x_t)]x_t^{(n-1)}$ (and analogously on perturbations $\delta x^{(n)}$ around $x^*$ if anchored). Once the trajectory reaches $\mathcal{M}$ with high score $s_{\mathcal{M}}$, a transient off-manifold candidate with $e_n \ll \rho Z_{n-1}$ gives $\gamma_n \ll 1$ (holding $x_t^{(n)} \approx x_t^{(n-1)}$), while un-decayed memory ($\rho = 1$) drives asymptotic freezing $\gamma_n \to 0$.
\end{enumerate}
\end{proposition}

\textbf{Proof of Part (a): Complex Unit-Disk Contraction.} For any eigenvalue $\lambda_k^{(\mathcal{B})} \in \mathbb{C}$ of $W_{\mathcal{B}}$ and step size $\eta_n > 0$, expanding the squared modulus of $\mu_{n,k}(\eta_n) = 1 - \eta_n(1 - \lambda_k^{(\mathcal{B})})$ gives
\begin{equation}
  |\mu_{n,k}(\eta_n)|^2 = 1 - 2\eta_n\big(1 - \operatorname{Re}(\lambda_k^{(\mathcal{B})})\big) + \eta_n^2 \big|\lambda_k^{(\mathcal{B})} - 1\big|^2.
  \label{eq:supp_modulus}
\end{equation}
Thus $|\mu_{n,k}(\eta_n)| < 1$ holds if and only if $\operatorname{Re}(\lambda_k^{(\mathcal{B})}) < 1$ and $0 < \eta_n < \frac{2(1 - \operatorname{Re}(\lambda_k^{(\mathcal{B})}))}{|\lambda_k^{(\mathcal{B})} - 1|^2}$; minimizing over $k = 1, \dots, d$ yields \eqref{eq:supp_fprm_eta_bound}.

\textbf{Proof of Part (b): InfiLoop Rank-1 Attention-Residual Reduction and Finite-$\rho$ Freezing Margin.} Let $\tilde{x}_t^{(0)} = x_t^{(0)}$ and $\tilde{x}_t^{(n)} = \mathcal{B}(x_t^{(n-1)}; x_t)$ for $n \ge 1$, with $e_j = \exp(s_j) = \exp(q^\top\operatorname{RMSNorm}(\tilde{x}_t^{(j)})) > 0$ and $Z_n = \sum_{j=0}^n \rho^{n-j} e_j$ ($\rho \in (0, 1]$, $Z_0 = e_0$). Separating the $j = n$ term gives $Z_n = \rho Z_{n-1} + e_n$ and
\begin{equation}
  Z_n x_t^{(n)} = \rho\sum_{j=0}^{n-1} \rho^{n-1-j} e_j \tilde{x}_t^{(j)} + e_n \tilde{x}_t^{(n)} = \rho Z_{n-1} x_t^{(n-1)} + e_n \tilde{x}_t^{(n)}.
  \label{eq:supp_infiloop_rec}
\end{equation}
Dividing by $Z_n$ with $\gamma_n = \frac{e_n}{\rho Z_{n-1} + e_n} \in (0, 1)$ gives the exact two-state convex relaxation $x_t^{(n)} = (1-\gamma_n)x_t^{(n-1)} + \gamma_n \tilde{x}_t^{(n)}$ for any $\mathcal{B}$ (and when $\mathcal{B}(\cdot; x_t)$ is unanchored and positively 1-homogeneous in $x_t^{(n-1)}$, substituting $\tilde{x}_t^{(n)} = W_{\mathcal{B}}(x_t^{(n-1)}; x_t)\allowbreak x_t^{(n-1)}$ by Proposition~\ref{prop:pseudolinear} gives $x_t^{(n)} = M_n x_t^{(n-1)}$ with $M_n = (1-\gamma_n)I_d + \allowbreak \gamma_n W_{\mathcal{B}}(x_t^{(n-1)}; x_t)$). For freezing behavior:
\begin{enumerate}[leftmargin=1.5em,itemsep=2pt,topsep=2pt,label=(\roman*)]
  \item \emph{Un-decayed memory ($\rho = 1$):} If $e_j \ge e_{\min} > 0$ for $j \ge n^*$, then $Z_{n-1} \ge (n - n^*)e_{\min} \to \infty$, forcing $\gamma_n = \mathcal{O}(n^{-1}) \to 0$ unconditionally for any bounded score $e_n$.
  \item \emph{Exponentially decayed memory ($\rho \in (0, 1)$):} Steady on-manifold residency with $s_j \equiv s_{\mathcal{M}}$ saturates $Z_{n-1} \to \frac{e_{\mathcal{M}}}{1-\rho}$. Suppressing a subsequent off-manifold candidate with score $s_n$ ($\gamma_n = (1 + \frac{\rho Z_{n-1}}{e_n})^{-1} \ll 1$) therefore requires the exponential score-margin condition
  \begin{equation}
    \exp(s_{\mathcal{M}} - s_n) = \frac{e_{\mathcal{M}}}{e_n} \gg \frac{1 - \rho}{\rho}
    \label{eq:supp_infiloop_margin}
  \end{equation}
  (or $\exp(s_{\mathcal{M}} - s_n) \gg \rho^{-(n-n^*)}$ after a single spike at loop $n^*$), giving a transient step weight $\gamma_n \ll 1$ and $M_n \approx I_d$ (note that for $\rho \in (0, 1)$ and bounded scores, $\gamma_n$ remains strictly positive, and a persistent sequence of equal-score candidates at $s_{\text{low}}$ returns $Z_{n-1} \to e_{\text{low}}/(1 - \rho)$ and $\gamma_n \to 1 - \rho > 0$; true asymptotic $\gamma_n \to 0$ requires $\rho = 1$). \hfill $\square$
\end{enumerate}

\subsection*{Quantitative 1-Step and Few-Step Spectral Comparisons (Section~\ref{sec:one_step})}

\begin{figure}[t]
  \centering
  \includegraphics[width=0.94\textwidth]{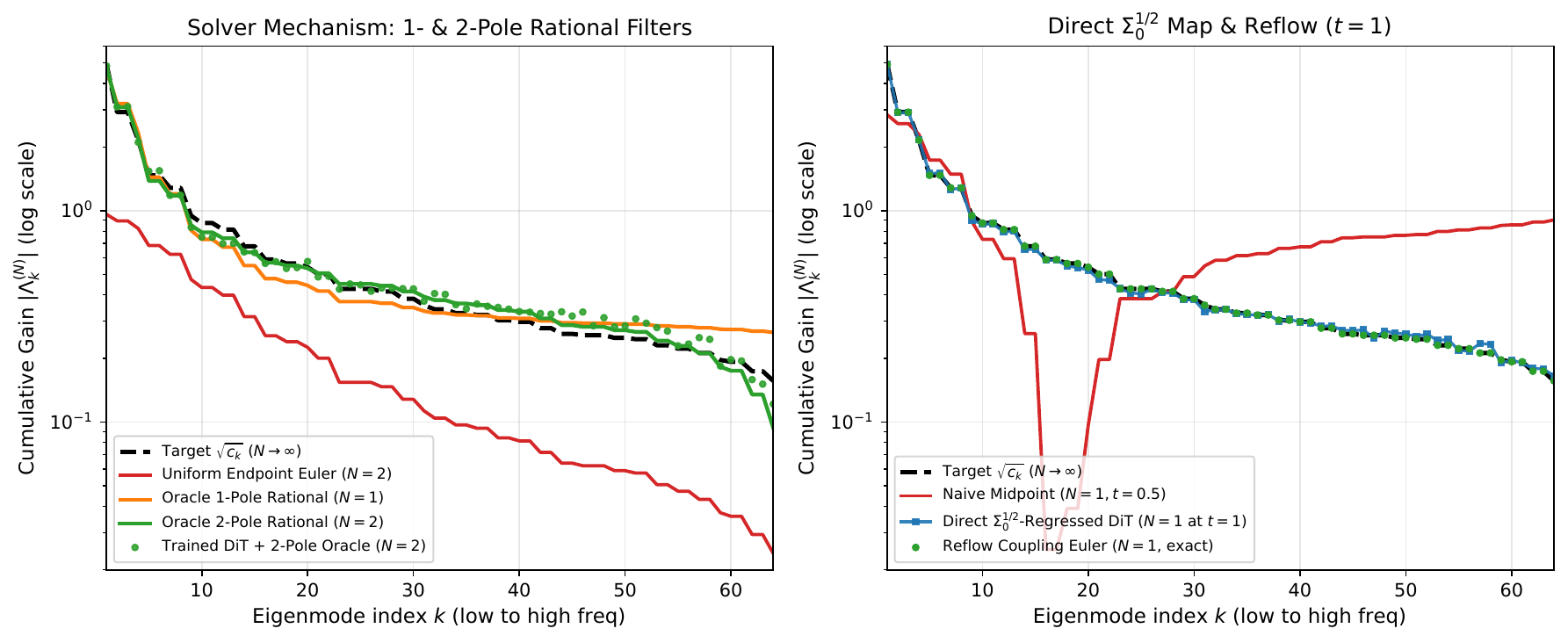}
  \caption{Magnitude $|\Lambda_k^{(N)}|$ (log scale) of 1- and 2-step spectral approximations on Benchmark~A. Left: Oracle 1-step ($t_1 = 0.746$) and 2-step ($t_1 = 0.785, t_2 = 0.135$) interior rational poles (fitted to $c_k$, evaluated on $x_1$) vs.\ uniform Euler. Right: 1-step DiT directly regressed onto $\Sigma_0^{1/2} x_1$ and exact Reflow coupling at $t = 1$ compared against $\sqrt{c_k}$.}
  \label{fig:supp_few_step_spectrum}
\end{figure}

Table~\ref{tab:supp_one_step} and Figure~\ref{fig:supp_few_step_spectrum} quantify the 1-step and 2-step spectral approximations to $\sqrt{c_k}$ discussed in Section~\ref{sec:one_step} of the main primer on Benchmark~A (alongside the Priming results of \cite{park2026}). Note that the 1- and 2-pole rational filters are \emph{oracle} spectral approximations fitted directly against the known Gaussian eigenvalues $c_k$ and evaluated on pure noise $x_1$ at interior clocks (not drop-in solvers for unknown curved manifolds); placing $1$ pole at $t_1 = 0.746$ with fitted weights $(a_1, b_1) = (0.249, 1.512)$ matches ${\sim}16$ uniform endpoint Euler steps (${\sim}8$ midpoint-clock steps), or $2$ poles at $(t_1, t_2) = (0.785, 0.135)$ with $(a_1, b_1) = (0.329, 1.026)$ and $(a_2, b_2) = (-0.860, 1.966)$ (an over-relaxation / unsharp-mask step on fine modes), matches ${\sim}32$ endpoint (${\sim}16$ midpoint-clock) steps without retraining, while a 1-step DiT trained by direct regression onto the closed-form Gaussian square root $\Sigma_0^{1/2} x_1$ (protocol in Section~\ref{sec:supp_experiments}) achieves $1.5\%$ full-Jacobian error across all $64$ spatial frequencies (fitted rational weights minimize relative $L_2$ error plus $0.05\times$ relative log-error; empirical DiT curves average full-Jacobian projections over $8$ held-out samples).

\begin{table}[!htbp]
  \centering
  \caption{Comparison of 1-step and 2-step spectral approximations to $\sqrt{c_k}$ on the 2D DCT benchmark (alongside the qualitative two-stage Priming Model summary from \cite{park2026}).}
  \label{tab:supp_one_step}
  \small
  \setlength{\tabcolsep}{5pt}
  \begin{tabularx}{\textwidth}{@{}>{\raggedright\arraybackslash}p{0.31\textwidth} c >{\raggedright\arraybackslash}X >{\raggedright\arraybackslash}p{0.26\textwidth}@{}}
    \toprule
    \textbf{1-Step / Few-Step Strategy} & \textbf{Steps $N$} & \textbf{Spectral Form $\Lambda_k^{(N)}$} & \textbf{Error vs.\ $\sqrt{c_k}$ (or Reported FID)} \\
    \midrule
    Naive Endpoint Euler ($t_1 = 1$) & $1$ & $1 - \lambda_k^{(v)}(1) = 0$ & $100\%$ \\
    Oracle 1-Pole Rational ($t_1 = 0.746$) & $1$ & $a_1 + b_1 \lambda_k^{(x_0)}(t_1)$ & $9.7\%$ (DiT: $10.4\%$) \\
    Oracle 2-Pole Rational ($t_1 = 0.785, t_2 = 0.135$) & $2$ & $\prod_{n=1}^2 \big(a_n + b_n \lambda_k^{(x_0)}(t_n)\big)$ & $5.3\%$ (DiT: $6.2\%$) \\
    Direct $\Sigma_0^{1/2}$-Regressed DiT ($t_1 = 1$) & $1$ & $L$-layer product $\approx \sqrt{c_k}$ & $1.5\%$ \\
    Reflow Euler ($t_1 = 1$) & $1$ & $1 - \lambda_k^{(v, \text{reflow})}(1) = \sqrt{c_k}$ & Exact ($0\%$) \\
    Priming Stage~1 ($t_{\text{prime}} = 0.8$) \cite{park2026} & $1$ & Locks PSD basis $U$; $\Lambda_k^{(1)} \propto c_k$ & Blurry mean, aligned $U$ \\
    Priming Stage~2 (Feature-space Sinkhorn OT, $t = 1$) \cite{park2026} & $1$ & Lifts $c_k \to \sqrt{c_k}$ in locked PSD basis $U$ & ImageNet-256 pixel-space FID $1.19$ (Priming-L, 1 NFE, no CFG) \\
    \bottomrule
  \end{tabularx}
\end{table}

\clearpage
\section{Experimental Protocols and Additional Ablations}
\label{sec:supp_experiments}

All synthetic empirical curves are generated in JAX on two $8 \times 8$ single-channel benchmarks ($d = 64$); Table~\ref{tab:supp_synth_hparams} summarizes all synthetic model architectures and training recipes, followed by dataset definitions, evaluation grids, and the ImageNet-256 and CIFAR-10 ablations.

\begin{table}[!htbp]
  \centering
  \caption{Architectures and training hyperparameters (AdamW, 2D RoPE) for all $8 \times 8$ synthetic experiments ($d = 64$, $u \sim \operatorname{Uniform}(0, 1)$).}
  \label{tab:supp_synth_hparams}
  \scriptsize
  \setlength{\tabcolsep}{3.5pt}
  \begin{tabular}{@{}lcccccc@{}}
    \toprule
    \textbf{Setting} & \textbf{Bench.\ A} & \textbf{Bench.\ B} & \textbf{BF (Fig.~\ref{fig:supp_std_vs_bf})} & \textbf{Std (Fig.~\ref{fig:supp_std_vs_bf})} & \textbf{Looped DiT} & \textbf{1-Step $\Sigma_0^{1/2}$} \\
    \midrule
    $(L, H, d_m)$, MLP ratio & $(4,4,96)$, $3$ & $(6,4,128)$, $4$ & $(4,4,64)$, $2$ & $(4,4,64)$, $2$ & $(1,4,96)$, $3$ & $(4,4,96)$, $3$ \\
    MLP gate & $\Phi$-gated & GeGLU & $\Phi$-gated & $\Phi$-gated & $\Phi$-gated & $\Phi$-gated \\
    Patch ($N_p$) & $2{\times}2$ ($16$) & $4{\times}4$ ($4$) & $2{\times}2$ ($16$) & $2{\times}2$ ($16$) & $2{\times}2$ ($16$) & $2{\times}2$ ($16$) \\
    Norm ($\epsilon$) & Gate LN ($10^{-12}$) & Global RMS ($10^{-12}$) & Gate LN ($10^{-12}$) & Full LN ($10^{-6}$) & Gate LN ($10^{-12}$) & Gate LN ($10^{-12}$) \\
    Steps / Batch & $10\text{k}$ / $128$ & $18\text{k}$ / $128$ & $10\text{k}$ / $128$ & $3.5\text{k}$ / $128$ & $2\text{k}$ / $128$ & $2.5\text{k}$ / $128$ \\
    Peak lr (warmup) & $3{\times}10^{-3}$ ($400$) & $2.5{\times}10^{-3}$ ($400$) & $3{\times}10^{-3}$ ($400$) & $3{\times}10^{-3}$ ($200$) & $3{\times}10^{-3}$ ($150$) & $3{\times}10^{-3}$ ($150$) \\
    WD / Clip / EMA & $10^{-5}$ / $5$ / $0.996$ & $0$ / $5$ / $0.997$ & $10^{-5}$ / $5$ / $0.996$ & $10^{-4}$ / --- / --- & $10^{-4}$ / --- / --- & $10^{-4}$ / --- / --- \\
    Loss weight & $(t^2{+}10^{-3})^{-1}$ & $t^{-2}$ & $(t^2{+}10^{-3})^{-1}$ & $(t^2{+}0.01)^{-1}$ & $\frac{1}{2}(\text{MSE}_4{+}\text{MSE}_8)$ & $(c_k^{1/2}{+}0.1)^{-0.35}$ \\
    Clock $t$ & $0.01{+}0.99 u^{1.3}$ & $0.04{+}0.96 u^{1.4}$ & $0.01{+}0.99 u^{1.3}$ & $U(0, 1)$ & Fixed $0.50$ & Fixed $1.0$ \\
    \bottomrule
  \end{tabular}
\end{table}

\begin{enumerate}[leftmargin=1.5em,itemsep=2pt,topsep=2pt]
  \item \textbf{Benchmark~A --- Full-Rank 2D DCT Gaussian ($r = d = 64$):} Clean patches follow $x_0 \sim \mathcal{N}(0, \Sigma_0)$ with $\Sigma_0 = U\diag(c_1, \dots, c_{64})U^\top$, where $U$ is the orthonormal 2D DCT-II basis ordered by $\omega_k^2 = k_x^2 + k_y^2$ ($k_x, k_y \in \{0, \dots, 7\}$) and
  \begin{equation}
    c_k = \frac{d\,(1 + k_x^2 + k_y^2)^{-1.5}}{\sum_{j=1}^d (1 + k_{x,j}^2 + k_{y,j}^2)^{-1.5}},
    \label{eq:supp_power_law}
  \end{equation}
  normalized to $\frac{1}{d}\tr(\Sigma_0) = 1$ ($c_1 = 24.15$ down to $c_{64} = 0.0245$). The bias-free DiT uses centered zero-bias, gain-free LN on $Q, K$, and MLP gates, tied multiplicative conditioning $s_{\text{attn}} = s_V = 1 + \gamma_1$, $(1 + \alpha)$ residual gates initialized at $1$, $1/L$-scaled output projections, and cosine lr decay. Across $25$ clocks and $16$ held-out samples, Euler's identity holds to $\max_t \operatorname{mean}_b$ relative error $\le 8.77 \times 10^{-7}$ with $1.42\%$ mean imaginary-to-real eigenvalue ratio. Multi-step midpoint Euler products and $N = 32$ emergence curves (final snapshot at $t = 10^{-3}$) average exact full Jacobians over $32$ trajectories. In Figure~\ref{fig:contraction_vs_looped} (left), the $N = 16$ midpoint curves average $|u_k^\top (\prod \cdot) u_k|$ over $8$ trajectories: at $(k = 1, 50)$, $\prod W$ gives $(8.62 \times 10^{-4}, 5.5 \times 10^{-9})$, ODE $\prod M_n$ gives $(4.54, 0.244)$ vs.\ target $\sqrt{c_k} = (4.91, 0.250)$, and raw $\prod W_{x_0}$ gives $(5{,}432, 0.0346)$---clipped above $3 \times 10^3$ at $k = 1$ and oscillating near $10^{-2}$--$10^{-1}$ at high $k$ (vs.\ ${\sim}6.9 \times 10^{-17}$ analytically at $k = 50$) from tiny off-diagonal leakage. For the overview in Figure~\ref{fig:teaser}, panel~(a) displays the 50-step sample and $t = 0.86$ estimate from the same latent-space \texttt{BiasFree-SiT-XL/2} trajectory as Figure~\ref{fig:natural_image_validation}(b) (with schematic noise input and cascade collapse), while panel~(b) plots exact Benchmark~A analytical gains for $\sqrt{c_k}$, the $N = 16$ midpoint ODE, 1-shot $W_{x_0}$ ($t = 0.80$), and the $N = 4$ Wiener cascade ($t \in \{0.2, 0.4, 0.6, 0.8\}$; the $N = 16$ midpoint cascade of Figure~\ref{fig:contraction_vs_looped}, left, falls below $10^{-3}$ everywhere).

  \item \textbf{Benchmark~B --- Low-Rank Oriented Manifold ($r = 12 \ll d = 64$, $B = 4$ Basins):} Clean patches are drawn uniformly from $B = 4$ zero-mean subspaces $\mathcal{S}_m = \operatorname{col}(U_m)$ at orientations $\theta_m \in \{0^\circ, 45^\circ, 90^\circ, 135^\circ\}$, where each $U_m \in \R^{64 \times 12}$ spans the top-$12$ eigenvectors of an anisotropic kernel $\exp\!\big(-\frac{\Delta u^2}{2\ell_\parallel^2} - \frac{\Delta v^2}{2\ell_\perp^2}\big)$ ($\ell_\parallel = 6.5, \ell_\perp = 1.15$), paired with $c_k \propto k^{-1.35}$ ($\sum_{k=1}^{12} c_k = 24.0$) and $52$ exact normal modes ($c_\perp = 0$). Exact Bayes ground truth comes from Eq.~\eqref{eq:supp_multimodal_jacobian}. The trained GeGLU DiT achieves Euler error $\le 3.68 \times 10^{-7}$ ($\max_t \operatorname{mean}_b$), $2.60\%$ imaginary-to-real ratio, and validation weighted MSE $0.367$ vs.\ exact Bayes $0.357$ ($256$-sample batch); exact Bayes Euler residuals cited in Remark~\ref{rem:homog_symmetry} are $27.5\%$, $31.9\%$, and $24.4\%$ at $t = 0.50, 0.60, 0.70$. Full Jacobians are extracted over $128$ held-out trajectories on a $25$-point grid in $[0.06, 0.98]$ and aggregated per clock via a $5\%$ symmetric trimmed mean (zero cross-$t$ smoothing; Figure~\ref{fig:supp_spectrum_snapshots} and $t = 0.10$ gate cosines linearly interpolate adjacent grid points). Figure~\ref{fig:eigenvector_visual} uses ${\sim}32$ horizontal-basin samples at nearest grid clocks $t \in \{0.942, 0.635, 0.405, 0.213\}$ (labeled $0.96, 0.65, 0.40, 0.20$), greedily column-matched to $U_{\text{global}}$ ($t \ge 0.60$) or the horizontal tangent basis ($t < 0.60$). In Figure~\ref{fig:manifold_rotation_rank}, nearest-clock overlaps are $85.4\%$ vs.\ $98.0\%$ (DiT vs.\ Bayes onto $U_{\text{global}}$ at $t = 0.942$), $99.1\%$ onto $T_{x_0}\mathcal{M}$ at $t = 0.252$, and $99.3\%$ vs.\ $100\%$ at $t_{\min} = 0.06$; off-tangent rank $\tr(P_\perp W)$ peaks at $t = 0.52$ ($1.80$ vs.\ $1.59$; pure secant-chord term at $t = 0.48$) and settles to $1.03$ ($\bar{\lambda}_\perp = 0.021$; total rank $12.97$ vs.\ $11.94$) at $t_{\min}$; gate cosines relative to $(x_0, t_{\min})$ are $90.7\%$ / $98.8\%$ (MLP GeGLU) and $97.8\%$ / $99.7\%$ (attention) at $t = 0.25$ / $0.10$.

  \item \textbf{Fixed-Clock Looped DiT (Figure~\ref{fig:contraction_vs_looped}, Right):} Three single-seed runs (seeds $21, 22, 23$) share matched $\frac{1}{2}(\MSE_{n=4} + \MSE_{n=8})$ supervision on Benchmark~A at $t = 0.50$: naive carry-last, FPRM damping ($\eta = 0.4$ with an additive learned-projection input anchor; unanchored for the other two), and InfiLoop attention residuals ($\rho = 0.92$, learned token-averaged RMSNorm scorer $q$ with $\epsilon = 10^{-8}$, $s_n$ clipped to $[-10, 10]$). Extrapolating to $n = 1, \dots, 24$ on $1{,}024$ held-out samples (Bayes floor $0.218$; $\rho_{\text{spec}}$ from the $1{,}536 \times 1{,}536$ latent Jacobian of the first sample at $n = 4$) gives MSE checkpoints: carry-last $0.222, 0.220, 0.476, 28.5$ ($n = 4, 8, 16, 24$); FPRM $0.233, 0.300, 2.04, 47.3$ ($n = 12, 16, 20, 24$); InfiLoop $0.221$ ($n = 4$) and $0.222$ ($n = 24$), with $\gamma_n = 0.47, 0.68, 0.014$ ($n = 1, 4, 24$).

  \item \textbf{Direct 1-Step $\Sigma_0^{1/2}$-Regressed DiT (Table~\ref{tab:supp_one_step} \& Figure~\ref{fig:supp_few_step_spectrum}):} Regressed directly from pure noise $x_1 \sim \mathcal{N}(0, I_{64})$ onto the exact closed-form Gaussian map $\Sigma_0^{1/2} x_1$ (not teacher-ODE distillation), with cosine decay to $1.5 \times 10^{-4}$ (Table~\ref{tab:supp_synth_hparams}).
\end{enumerate}

\subsection*{Standard Off-the-Shelf DiT vs.\ Bias-Free DiT Ablation (Verifying Remark~\ref{rem:standard_dit})}

To verify Remark~\ref{rem:standard_dit}, we pair a compact \textit{bias-free DiT} trained on zero-mean Benchmark~A ($\mu_0 = 0$) against an identically sized \textit{standard DiT} with all symmetry-breaking terms restored---additive \texttt{adaLN-Zero} shifts $+\beta(t)$, Pre-Norm LN ($\epsilon = 10^{-6}$) on value branches $V_h$ and MLP trunks, and learnable linear biases---trained on Benchmark~A shifted to $\mu_0 = 2.0\,u_1 + 1.0\,u_2$ ($\|\mu_0\|_2 = \sqrt{5} \approx 2.24$). (A bias-free DiT trained on $\mu_0 \neq 0$ cannot represent a non-zero mean near $t \to 1$ without the rank-1 radial distortion of Remark~\ref{rem:homog_symmetry}; full hyperparameter and recipe differences appear in Table~\ref{tab:supp_synth_hparams}.) Both models are evaluated via full Jacobians across $128$ held-out trajectories with a $5\%$ symmetric trimmed mean.

\begin{figure}[t]
  \centering
  \includegraphics[width=0.96\textwidth]{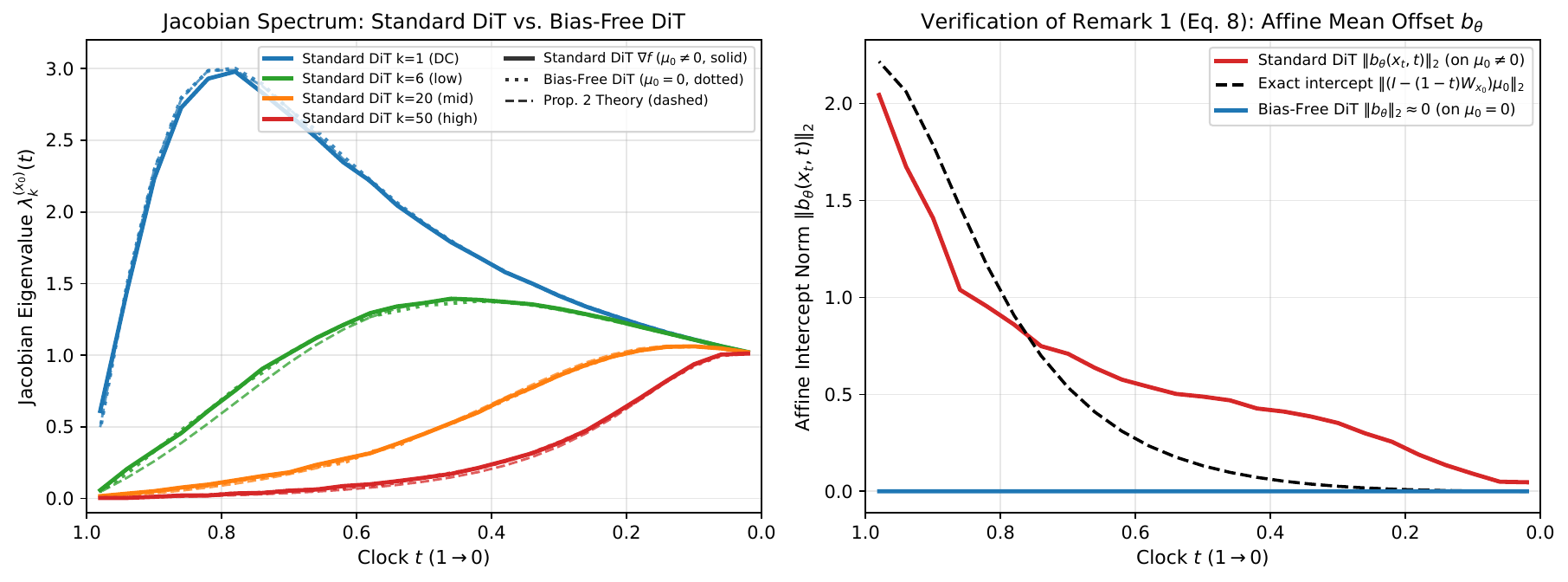}
  \caption{Verification of Remark~\ref{rem:standard_dit} on Benchmark~A, comparing the standard DiT trained on the shifted distribution ($\mu_0 = 2.0\,u_1 + 1.0\,u_2$) against the bias-free DiT trained at zero mean ($\mu_0 = 0$; full setup in text). Left: 2D DCT Rayleigh quotients of the standard DiT (solid) overlay the bias-free DiT (dotted) and Proposition~\ref{prop:wiener_spectrum} (dashed). Right: The standard DiT absorbs $\mu_0$ into $\|b_\theta(x_t, t)\|_2 \approx \|(I_d - (1-t)W_{x_0}(t))\mu_0\|_2$, whereas the bias-free DiT stays at zero intercept ($\le 1.2 \times 10^{-6}$).}
  \label{fig:supp_std_vs_bf}
\end{figure}

Figure~\ref{fig:supp_std_vs_bf} confirms both halves of Remark~\ref{rem:standard_dit} (Eq.~\eqref{eq:affine_dit_remark}):
\begin{itemize}[leftmargin=1.5em,itemsep=2pt,topsep=2pt]
  \item \textbf{Identical Local Wiener Jacobian Spectrum (Left):} The standard DiT Jacobian $\nabla_{x_t} f_{\text{std}}(x_t, t)$ matches Proposition~\ref{prop:wiener_spectrum}'s analytical eigenvalues with mean absolute error $0.0181$ across all $64$ modes and clocks (comparable to $0.0201$ for the bias-free DiT), and exhibits the same nearly real conservative spectrum ($2.04\%$ mean imaginary-to-real ratio vs.\ $1.18\%$ for bias-free, $5\%$ trimmed mean per clock).
  \item \textbf{Exact Affine Intercept Absorption (Right):} Whereas the bias-free DiT obeys $\|f_\theta - (\nabla_{x_t} f_\theta)x_t\|_2 \le 1.21 \times 10^{-6}$ identically, the standard DiT's affine residual $b_\theta(x_t, t) = f_{\text{std}}(x_t, t) - (\nabla_{x_t} f_{\text{std}})x_t$ tracks the exact analytical mean offset $\|(I_d - (1-t)W_{x_0}(t))\mu_0\|_2$ (i.e., $\|b_\theta(x_t, t)\|_2$, MAE $0.244$; while the $1.21 \times 10^{-6}$ bound is $\max_t \operatorname{mean}_b \|b_\theta\|_2$).
\end{itemize}

\subsection*{Full-Rank Gaussian Diagnostics: Why Low-Rank Manifolds Separate Tangent Locking}

\begin{figure}[!htbp]
  \centering
  \includegraphics[width=0.94\textwidth]{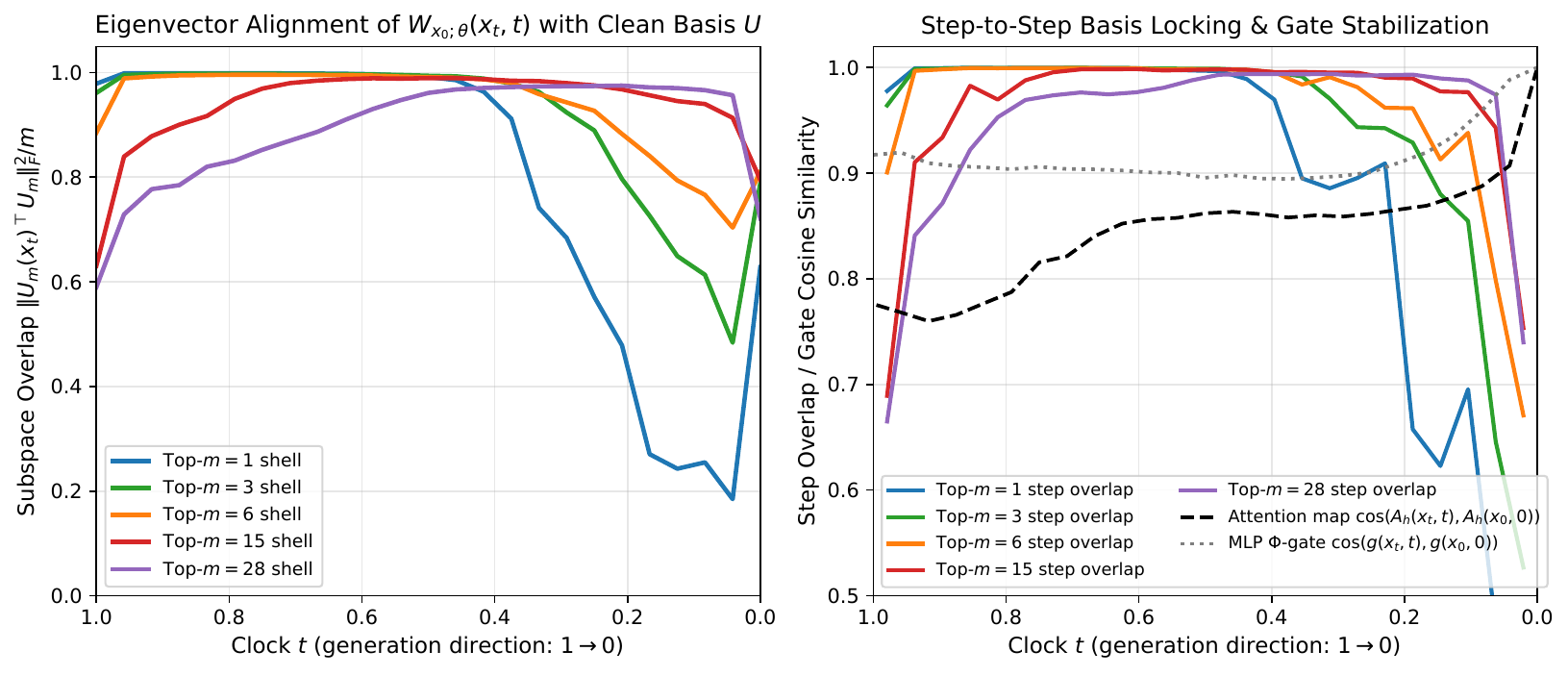}
  \caption{Full-rank stationary Gaussian (Benchmark~A, $r = d = 64$) diagnostics using full Jacobians $W_{x_0;\theta} = \nabla_{x_t} f_\theta$. Left: Top-$m$ frequency-shell overlaps peak at $97.5\%$--$99.9\%$ for $t \in [0.21, 0.83]$ before plunging near $t \to 0$ as $W_{x_0} \to I_{64}$ becomes isotropic. Right: Without instance-specific geometry, self-attention and MLP $\Phi$-gate cosines lock more weakly than on Benchmark~B (Figure~\ref{fig:manifold_rotation_rank}, right; exact values in text above).}
  \label{fig:supp_gaussian_diag}
\end{figure}

Figure~\ref{fig:supp_gaussian_diag} documents two instructive artifacts of evaluating eigenvector alignment and gate freezing on a \textit{full-rank, stationary} Gaussian distribution (Benchmark~A, $r = d = 64$, fixed 2D DCT basis $U$):
\begin{enumerate}[leftmargin=1.5em,itemsep=2pt,topsep=2pt]
  \item \textbf{Full-Rank Eigenvalue Degeneracy as $t \to 0$ (Left):} Because all $64$ modes have strictly positive variance ($c_k > 0$), every single eigenvalue $\lambda_k^{(x_0)}(t) \to 1$ as $t \to 0$. As the eigengap between frequency shells closes near $t \to 0$, $W_{x_0;\theta}(x_t, t) \to I_{64}$ becomes isotropic and individual top-$m$ eigenvectors rotate freely inside $\R^{64}$, causing the apparent subspace overlap with $U_m$ to drop toward zero near $t = 0$. On a low-rank manifold ($r \ll d$, Figure~\ref{fig:manifold_rotation_rank}), the tangent-vs.-normal gap stays open all the way to $t \to 0$ and no collapse occurs.
  \item \textbf{Stationary-Gaussian vs.\ Manifold Attention Routing (Right):} Because a unimodal stationary Gaussian has the same covariance at every point $x_t$ (requiring no instance-dependent spatial routing), self-attention maps on Benchmark~A show $86.2\%$ cosine similarity to $t = 0$ at $t = 0.25$ (MLP $\Phi$-gates $90.1\%$). By contrast, on the oriented manifold mixture (Benchmark~B, Figure~\ref{fig:manifold_rotation_rank}, right) where attention must route along instance-specific contours, attention maps lock even more tightly ($97.8\%$ at $t = 0.25$ and $99.7\%$ at $t = 0.10$) alongside $99.9\%$ step-to-step subspace stability.
\end{enumerate}

\newpage
\subsection*{ImageNet-256 Training, Evaluation, and Spectral Diagnostic Protocols}

This subsection records the full training, evaluation, and matrix-free diagnostic details for Section~\ref{sec:natural_images} (Table~\ref{tab:imagenet1k_sit_b2}, Figure~\ref{fig:natural_image_validation}, and Figure~\ref{fig:in1k_spectral_diag}):
\begin{itemize}[leftmargin=1.5em,itemsep=2pt,topsep=2pt]
  \item \textbf{Architecture \& Training:} All models operate on frozen \texttt{sd-vae-ft-mse} latents ($32\times 32\times 4$, scale factor $0.18215$, encoded via posterior sampling during training) on ImageNet-2012 (\texttt{ResizeSmall(256)}, \texttt{RandomCrop(256)}, random horizontal flip, scaled to $[-1, 1]$) with patch size $2$. \texttt{SiT-B/2} uses $12$ layers, width $768$, and $12$ heads; \texttt{SiT-XL/2} uses $28$ layers, width $1152$, and $16$ heads. Following our shared conditioning interface, both use conditioning embedding width $256$ (rather than $768$/$1152$ in the canonical $130\text{M}$/$675\text{M}$ SiT \cite{ma2024sit}), yielding $100.2\text{M}$/$497.2\text{M}$ parameters for \texttt{adaLN-Zero} and $95.0\text{M}$/$479.8\text{M}$ for \texttt{BiasFree}. All runs train for $400\text{k}$ steps with batch size $256$, Adam ($\beta_1 = 0.9, \beta_2 = 0.999, \epsilon = 10^{-8}$, no weight decay), learning rate $10^{-4}$ ($1\text{k}$-step linear warmup then constant), gradient clip $1.0$, dropout $0.0$, seed $42$, velocity prediction with logit-normal time sampling \cite{esser2024sd3} ($\operatorname{LogitNormal}(0, 1)$ clipped to $[10^{-4}, 1 - 10^{-4}]$), EMA decay $0.9999$, and $10\%$ label dropout for CFG. \texttt{adaLN-Zero} uses 2D RoPE plus learnable additive positional embeddings, no QK-norm, and GELU (MLP ratio $4.0$); \texttt{BiasFree} uses 2D RoPE only, QK RMSNorm ($\epsilon = 10^{-12}$), and GeGLU (MLP ratio $8/3$) or LeakyReLU (slope $0.01$, MLP ratio $4.0$).
  \item \textbf{FID-50k, Euler Residuals (Table~\ref{tab:imagenet1k_sit_b2}), and Radial FFT (Figure~\ref{fig:natural_image_validation}):} FID-50k evaluates $50{,}000$ generated samples (balanced $50$/class, 50-step Euler ODE from $t = 1 - 10^{-4}$ to $10^{-4}$) against all $50{,}000$ ImageNet-2012 validation images (\texttt{ResizeSmall(256)}, \texttt{CenterCrop(256)}) via \texttt{kauldron.\allowbreak metrics.\allowbreak fid.\allowbreak Fid} (rather than ADM training-set reference statistics used by the canonical \cite{ma2024sit} baselines). Relative Euler residuals $\|b_v\|_2/\|\hat{v}_\theta\|_2$ report the mean of per-sample ratios via one exact JVP across the first $32$ unshuffled real validation latents (deterministic posterior mode $\times\, 0.18215$, vs.\ posterior sampling during training) corrupted as $x_t = (1 - t)x_0 + t\varepsilon$, using FP32 (\texttt{highest}) matmul precision. Converting to $\hat{x}_0 = x_t - t\hat{v}_\theta$ scales the intercept as $b_{x_0} = -t b_v$ while retaining the $x_t$ skip in the denominator, shrinking \texttt{adaLN-Zero}'s residual by ${\sim}20\times$ at $t = 0.05$ ($0.776 \to 0.039$ for \texttt{SiT-B/2}, $0.857 \to 0.043$ for \texttt{SiT-XL/2}, vs.\ $\|b_{x_0}\|_2/\|\hat{x}_0\|_2 = 1.23$--$1.29$ at $t = 0.50$). At $w = 1.5$, residuals at $t \in \{0.05, 0.80\}$ follow the same pattern (\texttt{BiasFree}: $1.24$--$2.97 \times 10^{-7}$; \texttt{adaLN-Zero}: $0.779/0.653$ for B/2 and $0.862/0.666$ for XL/2). Under JAX's default TPU \texttt{bfloat16} matmuls, \texttt{BiasFree} sits at $4.5 \times 10^{-4}$--$3.3 \times 10^{-3}$ (dropping ${\sim}10^4\times$ under FP32). In Figure~\ref{fig:natural_image_validation}(a), the radial 2D FFT averages VAE-decoded, DC-subtracted luminance normalized by the lowest-frequency real-image bin, and $\hat{x}_0(x_{0.80})$ is taken at step $10$ ($t \approx 0.80$) along the 50-step CFG rollout.
  \item \textbf{Figure~\ref{fig:in1k_spectral_diag}(a) --- Attention Evolution:} Captures conditional-pass attention maps under default TPU \texttt{bfloat16} matmul precision along 50-step CFG ($w = 1.5$) ODE rollouts and averages per-head Frobenius cosine similarity $\cos(A_h(t), A_h(t_{\min}))$ ($t_{\min} = 0.0201$) across layers, heads, and $8$ fixed-seed classes (vs.\ the concatenated attention vector on Benchmark~B). Cosine rises from $0.40$--$0.48$ near $t = 1$ to $0.90$--$0.91$ at $t = 0.24$ and $0.995$--$0.996$ at $t = 0.04$, while step-to-step cosine jumps from $0.91$--$0.98$ on the first step to $0.995$--$0.999$ for $t \le 0.76$ (note that a constant-speed 49-step rotation from $\cos = 0.44$ to $1.0$ already yields $\cos(\arccos(0.44)/49) = 0.9997$, so high step-to-step cosine reflects fine $\Delta t = 0.02$ spacing rather than an early locking plateau).
  \item \textbf{Figure~\ref{fig:in1k_spectral_diag}(b) --- Jacobian Symmetry:} Estimates the pooled ratio $\big(\sum_i \langle J_i, J_i^\top \rangle_F\big) / \big(\sum_i \|J_i\|_F^2\big)$ via 2-JVP isotropic Gaussian probes ($v_1^\top J v_2$ vs.\ $v_2^\top J v_1$, $16$ pairs $\times$ $16$ real validation latents, delete-1 jackknife SE across images, slightly jittered horizontally, FP32, $w = 1.0$), recovering both $W_{x_0;\theta} = I - t J_v$ and $J_v = \nabla_{x_t}\hat{v}_\theta$ from the same two JVPs. Note that the symmetric Frobenius energy fraction is $\|J_{\text{sym}}\|_F^2 / \|J\|_F^2 = \frac{1}{2}(1 + \langle J, J^\top\rangle_F / \|J\|_F^2)$, so a value of $0$ corresponds to a random matrix ($50\%$) and $0.903$ corresponds to $95.2\%$. For $W_{x_0;\theta}$, symmetry is $0.988$--$0.990$ at $t = 0.90$ (SE $\approx 0.002$, $\tr(W_{x_0;\theta}) \approx 240 \ll 4{,}096$) and $0.903$--$0.945$ at $t \in [0.50, 0.70]$ ($\|(J - J^\top)/2\|_F / \|J\|_F \approx 0.17$--$0.22$); for $J_v$ (which removes the identity skip at small $t$), $0.955$--$0.971$ at $t = 0.05$ corresponds to relative skew norm $0.12$--$0.15$ (comparable to Benchmark~B's $11.3\%$ at $t = 0.10$). Pairwise \texttt{BiasFree-SiT-XL/2} vs.\ \texttt{adaLN-Zero SiT-XL/2} values overlap within $1$ SE at all six clocks (e.g., $0.903{\pm}0.018$ vs.\ $0.905{\pm}0.020$ for $W_{x_0;\theta}$ at $t = 0.50$, and $0.967{\pm}0.008$ vs.\ $0.971{\pm}0.005$ for $J_v$ at $t = 0.05$). Analytically, for $u = (g - (\nabla g)x_t)/\|x_t\|_2$ satisfying $\|u\|_2 = \mathcal{O}(\|J\|_{\text{op}})$ and stable rank $d_{\text{eff}} := \|J\|_F^2 / \|J\|_{\text{op}}^2$, Remark~\ref{rem:homog_symmetry}'s rank-1 term shifts $\|(J - J^\top)/2\|_F / \|J\|_F$ by at most $\mathcal{O}(\|u\|_2 / \|J\|_F) = \mathcal{O}(1/\sqrt{d_{\text{eff}}})$ and shifts the cosine drop $1 - \langle J, J^\top\rangle_F / \|J\|_F^2$ by only $\mathcal{O}(1/d_{\text{eff}})$ (even around an asymmetric baseline, since the rank-1 cross term scales with $\|J\|_{\text{op}}$ rather than $\|J\|_F$; note this $\mathcal{O}(10^{-3})$ shift sits below the ${\sim}0.02$ mid-noise SE), while remaining $\mathcal{O}(\|u\|_2)$ in operator norm along the single radial direction $\hat{x}_t = x_t/\|x_t\|_2$.
  \item \textbf{Figure~\ref{fig:in1k_spectral_diag}(c) --- Effective-Rank Trace:} Uses $16$ forward-only Rademacher JVPs per image on the same $16$ real latents, giving $\tr((1 - t)W_{x_0;\theta}) \approx 24$ ($t = 0.90$, vs.\ $50$ for isotropic $\mathcal{N}(0, I_d)$ with $\lambda_k = (1-t)^2/((1-t)^2 + t^2)$), $748$--$775$ ($t = 0.50$, vs.\ $2{,}048$), $1{,}581$--$1{,}654$ ($t = 0.30$, vs.\ $3{,}460$), and $3{,}675$--$3{,}735$ ($t = 0.05$, vs.\ $4{,}085$ isotropic and $3{,}891$ for the identity shortcut $W_{x_0} = I$, $d = 4{,}096$). Because $\operatorname{LogitNormal}(0, 1)$ allocates only ${\sim}0.16\%$ of training steps to $t < 0.05$ and models train on posterior-sampled latents, the $t = 0.05$ value reflects both compressed/noisy latent support and mild proximity to the identity shortcut at tiny $t$.
\end{itemize}

\newpage
\subsection*{Same-Seed Qualitative Comparison on ImageNet-256 (\texttt{SiT-XL/2})}

\begin{figure}[!htbp]
  \centering
  \includegraphics[width=0.99\textwidth]{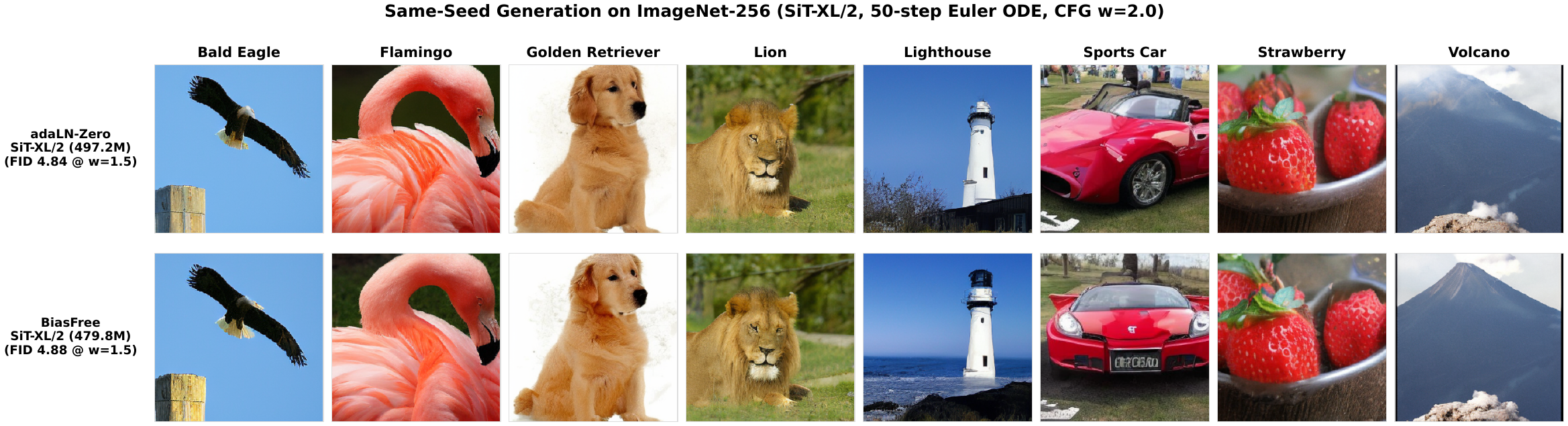}
  \caption{Same-seed generation on ImageNet-256 comparing \texttt{adaLN-Zero SiT-XL/2} (top, $497.2\text{M}$ parameters, FID-50k $4.84$ at $w = 1.5$) and strictly 1-homogeneous \texttt{BiasFree-SiT-XL/2} (bottom, GeGLU, $479.8\text{M}$ parameters, FID-50k $4.88$ at $w = 1.5$) from identical initial noise $x_1$ (50-step Euler ODE, CFG $w=2.0$).}
  \label{fig:supp_same_seed_xl}
\end{figure}

Figure~\ref{fig:supp_same_seed_xl} compares class-conditional samples from the independently trained \texttt{adaLN-Zero} \texttt{SiT-XL/2} ($497.2\text{M}$, FID-50k $4.84$ at $w = 1.5$) and strictly bias-free \texttt{BiasFree-SiT-XL/2} (GeGLU, $479.8\text{M}$, FID-50k $4.88$ at $w = 1.5$) from Table~\ref{tab:imagenet1k_sit_b2} starting from identical initial noise seeds $x_1$ (50-step Euler ODE, CFG $w=2.0$). Across diverse natural categories, both models produce nearly identical global compositions, poses, and textures, confirming visually that removing all additive biases, LayerNorm shifts, and positional offsets preserves the same underlying probability-flow transport map at high capacity.

\subsection*{Pixel-Space EDM Ablation and 1-Homogeneous Normalization (CIFAR-10)}

In latent-space Flow Matching (Table~\ref{tab:imagenet1k_sit_b2}), plain \texttt{BiasFree-SiT} without residual-stream normalization already matches \texttt{adaLN-Zero} to within $0.04$ FID at \texttt{SiT-XL/2} scale. To test the opposite regime (raw pixel-space diffusion under the wide-dynamic-range variance-exploding EDM formulation, $\sigma \in [0.002, 80]$, $\sigma_{\text{data}} = 0.5$, $\ln\sigma \sim \mathcal{N}(P_{\text{mean}}, P_{\text{std}}^2)$ with $P_{\text{mean}} = -1.2, P_{\text{std}} = 1.2$, $\lambda(\sigma)$-weighted loss \cite{karras2022edm}), we train unconditional \texttt{U-ViT-S/2} models \cite{bao2023uvit} (13 layers, width 512, 8 heads, patch size 2, 6 long skip connections, final $3\times 3$ convolution, conditioning embedding width $256$ with per-block \texttt{adaLN-Zero} or multiplicative time conditioning---giving $54.9\text{M}$ parameters for \texttt{adaLN-Zero}, $51.2\text{M}$ for shift-free \texttt{BiasFree}, and $54.7\text{M}$ with the radial shift, vs.\ $44\text{M}$ for the original in-context-token \texttt{U-ViT-S/2}) on CIFAR-10 ($32\times 32$, scaled to $[-1, 1]$, random horizontal flips) for $400\text{k}$ steps (batch size $256$, Adam $\beta_1 = 0.9, \beta_2 = 0.99, \epsilon = 10^{-8}$, lr $2 \times 10^{-4}$ with $5\text{k}$-step warmup then constant, grad clip $1.0$, dropout $0.10$, EMA $0.9999$, seed $42$) and evaluate FID-50k against all $50{,}000$ CIFAR-10 training images with 2nd-order EDM Heun integration ($\rho_{\text{edm}} = 7$).

Table~\ref{tab:supp_cifar10_edm} reports all seven trained sweep runs (including both LeakyReLU, slope $0.01$, and GeGLU, MLP ratio $8/3$, for the plain and 1-homogeneous RMSNorm variants). Dropping residual-stream normalization inside a skip-heavy pixel-space EDM backbone opens a substantial optimization gap ($12.91$ LeakyReLU / $14.45$ GeGLU vs.\ $5.00$ for \texttt{adaLN-Zero} at 35 NFE, whose affine intercept accounts for $58.0\%$ of the denoiser norm $D_\theta$ and $79.2\%$ of the raw backbone norm $F_\theta$ at $\sigma = 0.5$). However, standard normalization and smooth nonlinearities can be restored \emph{without} violating exact 1-homogeneity ($b_\theta \equiv 0$) by rescaling against the global RMS of the preconditioned input $u = c_{\text{in}}(\sigma)\,x_\sigma$ (where $x_\sigma = x_0 + \sigma\varepsilon$, $D_\theta(x_\sigma; \sigma) = c_{\text{skip}}(\sigma)x_\sigma + c_{\text{out}}(\sigma)F_\theta(c_{\text{in}}(\sigma)x_\sigma; c_{\text{noise}}(\sigma))$, $c_{\text{in}} = (\sigma^2 + \sigma_{\text{data}}^2)^{-1/2}$, $c_{\text{skip}} = \sigma_{\text{data}}^2/(\sigma^2 + \sigma_{\text{data}}^2)$, $c_{\text{out}} = \sigma\sigma_{\text{data}}(\sigma^2 + \sigma_{\text{data}}^2)^{-1/2}$, and $c_{\text{noise}} = \frac{1}{4}\ln\sigma$):
\begin{align}
  \operatorname{LN}_{1\text{-hom}}(h; u) &= \frac{h - \mu_{\text{tok}}(h)}{\sigma_{\text{tok}}(h)}\,\operatorname{RMS}(u), &
  \phi_{1\text{-hom}}(z; u) &= \operatorname{GELU}\!\left(\frac{z}{\operatorname{RMS}(u)}\right)\operatorname{RMS}(u).
  \label{eq:supp_1hom_norm}
\end{align}
Because both $h \mapsto (h - \mu_{\text{tok}}(h))/\sigma_{\text{tok}}(h)$ and $z/\operatorname{RMS}(u)$ are 0-homogeneous, while $\operatorname{RMS}(u)$ is 1-homogeneous in $x_\sigma$, they preserve $f_\theta(\kappa x_\sigma) = \kappa f_\theta(x_\sigma)$ identically (for $\sigma_{\text{tok}}(h) > 0$, $\operatorname{RMS}(u) > 0$, and $\epsilon = 0$; in practice $\epsilon = 10^{-12}$) while pinning per-token and cross-depth scales near unit variance.

Adding 1-homogeneous RMSNorm ($h/\operatorname{RMS}_{\text{tok}}(h)\cdot\operatorname{RMS}(u)$) jointly with $1/\sqrt{2}$ skip scaling cuts 35-NFE FID from $12.91$ to $8.09$ (LeakyReLU; $14.45 \to 8.81$ for GeGLU). Jointly upgrading RMSNorm to centered 1-homogeneous LayerNorm and LeakyReLU to 1-homogeneous GELU (still with $1/\sqrt{2}$ skip scaling) reaches $5.88$ FID at 35 NFE (closing $89\%$ of the LeakyReLU gap to \texttt{adaLN-Zero}) and $5.83$ at 71 NFE (closing $91\%$) with zero shift and zero bias---this shift-free model is the genuinely non-trivial architectural gain of the ablation (note the normalization and skip/activation changes are coupled across adjacent rows). Finally, multiplying the noise-conditioning shift by $\operatorname{RMS}(u)$ (adding $+\beta(\sigma)\operatorname{RMS}(u)$) stays strictly 1-homogeneous ($b_\theta \equiv 0$) and reaches $5.06$ at 35 NFE ($4.90$ at 71 NFE), though as noted in Remark~\ref{rem:homog_symmetry}, rescaling shifts by $\operatorname{RMS}(u)$ is a general way to make any affine layer trivially 1-homogeneous by absorbing its bias into $W_{x_0;\theta}$ as an asymmetric rank-1 radial term (Eq.~\eqref{eq:radial_extension_jac}). Under FP32 (\texttt{highest}) matmul precision, every \texttt{BiasFree} variant reaches float32 homogeneity ($3.66 \times 10^{-8}$--$1.72 \times 10^{-7}$ on $D_\theta$ and $1.19 \times 10^{-7}$--$3.69 \times 10^{-7}$ on $F_\theta$), dropping ${\sim}10^4\times$ below JAX's default TPU \texttt{bfloat16} matmuls (where residuals sit at $0.18\%$--$0.24\%$ at $\sigma = 0.5$ and $0.06\%$--$0.07\%$ at $\sigma = 0.1$ on $D_\theta$, reflecting the EDM output prefactor ratio $c_{\text{out}}(0.5)/c_{\text{out}}(0.1) \approx 3.6$, vs.\ $0.23\%$--$0.37\%$ on $F_\theta$).

\begin{table}[!htbp]
  \centering
  \caption{Unconditional CIFAR-10 ($32\times 32$) pixel-space EDM ablation on \texttt{U-ViT-S/2} (400k steps, all seven runs). FID-50k uses 2nd-order Heun at 18 steps (35 NFE) and 36 steps (71 NFE). Relative Euler residuals (mean per-sample ratio over the first $64$ test images, FP32) are shown on both $D_\theta$ and the raw backbone $F_\theta$, removing the $c_{\text{skip}}(0.1) \approx 0.962$ attenuation that shrinks \texttt{adaLN-Zero} from $1.068$ to $0.192$.}
  \label{tab:supp_cifar10_edm}
  \scriptsize
  \setlength{\tabcolsep}{3.5pt}
  \begin{tabular}{@{}lccccccc@{}}
    \toprule
    & & \multicolumn{2}{c}{\textbf{FID-50k} ($\downarrow$)} & \multicolumn{2}{c}{\textbf{$\|b_D\|_2 / \|D_\theta\|_2$}} & \multicolumn{2}{c}{\textbf{$\|b_F\|_2 / \|F_\theta\|_2$}} \\
    \cline{3-4} \cline{5-6} \cline{7-8}
    \textbf{Model (\texttt{U-ViT-S/2} EDM, 400k)} & \textbf{Params} & 35 NFE & 71 NFE & $\sigma{=}0.5$ & $\sigma{=}0.1$ & $\sigma{=}0.5$ & $\sigma{=}0.1$ \\
    \midrule
    \texttt{adaLN-Zero} (GELU, standard affine) & $54.9\text{M}$ & $5.00$ & $5.16$ & $0.580$ & $0.192$ & $0.792$ & $1.068$ \\
    \midrule
    \texttt{BiasFree} (LeakyReLU, no res.\ norm) & $51.2\text{M}$ & $12.91$ & $12.26$ & $8.87{\times}10^{-8}$ & $3.66{\times}10^{-8}$ & $1.21{\times}10^{-7}$ & $1.95{\times}10^{-7}$ \\
    \texttt{BiasFree} (GeGLU, no res.\ norm) & $51.2\text{M}$ & $14.45$ & $13.74$ & $8.76{\times}10^{-8}$ & $3.71{\times}10^{-8}$ & $1.19{\times}10^{-7}$ & $1.99{\times}10^{-7}$ \\
    \quad $+$ 1-Homog.\ RMSNorm (LeakyReLU, $1/\sqrt{2}$) & $51.2\text{M}$ & $8.09$ & $7.73$ & $1.72{\times}10^{-7}$ & $7.18{\times}10^{-8}$ & $2.29{\times}10^{-7}$ & $3.69{\times}10^{-7}$ \\
    \quad $+$ 1-Homog.\ RMSNorm (GeGLU, $1/\sqrt{2}$) & $51.2\text{M}$ & $8.81$ & $8.37$ & $1.62{\times}10^{-7}$ & $6.25{\times}10^{-8}$ & $2.14{\times}10^{-7}$ & $3.13{\times}10^{-7}$ \\
    \quad $+$ 1-Homog.\ LN $+$ GELU ($1/\sqrt{2}$, shift-free) & $51.2\text{M}$ & $5.88$ & $5.83$ & $1.48{\times}10^{-7}$ & $6.42{\times}10^{-8}$ & $1.95{\times}10^{-7}$ & $3.24{\times}10^{-7}$ \\
    \quad $+$ Radial shift $\beta(\sigma)\operatorname{RMS}(u)$ ($1/\sqrt{2}$) & $54.7\text{M}$ & $5.06$ & $4.90$ & $1.44{\times}10^{-7}$ & $5.74{\times}10^{-8}$ & $1.92{\times}10^{-7}$ & $2.90{\times}10^{-7}$ \\
    \bottomrule
  \end{tabular}
\end{table}

\end{document}